%% file: iclr2027_conference.tex
\documentclass{article}
\pdfoutput=1
\usepackage{iclr2027_conference,times}

\input{math_commands.tex}

\input{results/result_values.tex}

\usepackage{amsmath}
\usepackage{amssymb}
\usepackage{array}
\usepackage{algorithm}
\usepackage{algpseudocode}
\usepackage{booktabs}
\usepackage{longtable}
\usepackage{graphicx}
\usepackage{subcaption}
\usepackage{hyperref}
\makeatletter
\ifdefined\pdfrunninglinkoff
  \expandafter\protected\expandafter\def\csname pdfannot_link_off:\endcsname{\pdfrunninglinkoff}%
  \expandafter\protected\expandafter\def\csname pdfannot_link_on:\endcsname{\pdfrunninglinkon}%
  \ifdefined\@fancyhead
    \let\ew@orig@fancyhead\@fancyhead
    \def\@fancyhead#1#2#3#4#5{\pdfrunninglinkoff\ew@orig@fancyhead{#1}{#2}{#3}{#4}{#5}\pdfrunninglinkon}%
  \fi
  \ifdefined\@fancyfoot
    \let\ew@orig@fancyfoot\@fancyfoot
    \def\@fancyfoot#1#2#3#4#5{\pdfrunninglinkoff\ew@orig@fancyfoot{#1}{#2}{#3}{#4}{#5}\pdfrunninglinkon}%
  \fi
  \ifdefined\@outputbox@appendfootnotes
    \let\ew@orig@appendfootnotes\@outputbox@appendfootnotes
    \def\@outputbox@appendfootnotes{%
      \ifvoid\footins\else
        \@outputbox@append{\pdfrunninglinkoff}%
        \ew@orig@appendfootnotes
        \@outputbox@append{\pdfrunninglinkon}%
      \fi
    }%
  \else
    \ifdefined\patchcmd
      \patchcmd{\@makecol}{\footnoterule}{\pdfrunninglinkoff\footnoterule}{}{}%
      \patchcmd{\@makecol}{\unvbox\footins}{\unvbox\footins\pdfrunninglinkon}{}{}%
    \fi
  \fi
  \ifdefined\AddToHook
    \AddToHook{shipout/background}[ew-linkoff]{\pdfrunninglinkoff}%
    \AddToHook{shipout/background}[ew-linkon]{\pdfrunninglinkon}%
    \DeclareHookRule{shipout/background}{ew-linkoff}{before}{eso-pic}%
    \DeclareHookRule{shipout/background}{ew-linkon}{after}{eso-pic}%
    \AddToHook{shipout/foreground}[ew-linkoff]{\pdfrunninglinkoff}%
    \AddToHook{shipout/foreground}[ew-linkon]{\pdfrunninglinkon}%
    \DeclareHookRule{shipout/foreground}{ew-linkoff}{before}{eso-pic}%
    \DeclareHookRule{shipout/foreground}{ew-linkon}{after}{eso-pic}%
  \fi
\fi
\makeatother
\usepackage{multirow}
\usepackage{stmaryrd}
\usepackage{url}
\usepackage{xcolor}
\usepackage{colortbl}

\definecolor{appMuted}{HTML}{5B6E7D}
\definecolor{appHeader}{HTML}{EDF2F5}
\definecolor{appOurs}{HTML}{76549A}
\definecolor{appColHi}{HTML}{F4EFF9}
\definecolor{appTeal}{HTML}{237D73}
\definecolor{appTealBg}{HTML}{ECF6F4}

\title{More Evidence to Build Than to Answer:\\
The Sufficiency-Necessity Gap\\
in Task Synthesis for Multimodal\\
Search Agent Post-Training}

\author{%
\textbf{Zi-Ao Ma\textsuperscript{1}\thanks{Equal contribution (maziaoylwt@gmail.com, liyanliuai0228@gmail.com).}\quad Liyan Liu\textsuperscript{2}\footnotemark[1]\quad Zhijing Wu\textsuperscript{1}\thanks{Co-corresponding authors (zhijingwu@bit.edu.cn, cstchenc@163.com).}\quad Xiaohan Yu\textsuperscript{2}\quad Lang Mei\textsuperscript{2}} \\
\textbf{Chong Chen\textsuperscript{2}\footnotemark[2]\quad Li Huang\textsuperscript{2}\quad Chao Feng\textsuperscript{2}\quad Jinchao Ma\textsuperscript{2}} \\
\textbf{Sichen Kang\textsuperscript{2}\quad Siyu Mo\textsuperscript{2}\quad Eric Tao\textsuperscript{2}\quad Xian-Ling Mao\textsuperscript{1}} \\
\normalfont\textsuperscript{1} Beijing Institute of Technology \quad \textsuperscript{2} Huawei Technologies Ltd. \\
\\
\normalfont\textbf{GitHub:} {\small\url{https://github.com/Academic-Hammer/EvidenceWeave}}
}

\iclrfinalcopy
\begin{document}

\maketitle

\begin{abstract}
Multimodal deep search agents are increasingly post-trained on complex synthetic
tasks designed to demand iterative retrieval and multi-step reasoning across visual and
textual web evidence. Existing synthesis methods typically organize interconnected
evidence into multi-step solution structures, deriving questions via structural
constraints and solver-based filtering to promote task difficulty. However,
evidence sufficient to construct an answerable query is not necessarily required
to solve it: visually grounded facts may be recovered through text alone,
intended premises can be bypassed, and intermediate answers may leak into the
prompt. A task can therefore remain valid yet fail to supervise its intended
capabilities---a mismatch we term the \emph{sufficiency-necessity gap}.
To bridge this gap, we introduce \textbf{EvidenceWeave}, a task synthesis framework
that jointly addresses evidence access, premise dependence, and information
exposure. By composing qualified atomic relations into multi-step dependencies
while keeping intermediate answers implicit, EvidenceWeave ties evidence
acquisition and intermediate reasoning to the information requested by the query.
Extensive experiments show that our queries yield lower direct-answer recovery
rates than the public queries evaluated, depend strongly on online visual
access, and elicit visual evidence acquisition and use in correct teacher
solutions. Fine-tuning Qwen3.5-27B on the resulting trajectories improves
performance across five core benchmarks, outperforms public-query alternatives
under the same backbone, and yields more varied
and connected evidence use. These results support EvidenceWeave as an
approach to narrowing the sufficiency-necessity gap by turning construction
evidence into targeted supervision for the acquisition, interpretation, and use
of multimodal evidence. Our code and data will be publicly available.
\end{abstract}

\input{sections/01_introduction}
\input{sections/02_related_work}
\input{sections/03_problem_formulation}
\input{sections/04_method}
\input{sections/06_experiments}
\input{sections/07_conclusion}
\clearpage
\input{sections/08_statements}

\bibliography{iclr2027_conference}
\bibliographystyle{iclr2027_conference}

\clearpage
\appendix
\input{sections/a_notation}
\input{sections/f_limitations}
\input{sections/a_synthesis_details}
\input{sections/e_formal_details}
\input{sections/b_data_setup}
\input{sections/c_additional_analyses}
\input{sections/d_released_examples}
\input{sections/g_resource_licenses}

\end{document}

%% file: math_commands.tex
\usepackage{amsmath,amsfonts,bm}

\def\eqref#1{equation~\ref{#1}}

\def\1{\bm{1}}

\DeclareMathAlphabet{\mathsfit}{\encodingdefault}{\sfdefault}{m}{sl}
\SetMathAlphabet{\mathsfit}{bold}{\encodingdefault}{\sfdefault}{bx}{n}



%% file: results/result_values.tex
\newcommand{\ResultValue}[1]{\csname resultvalue@#1\endcsname}
\expandafter\def\csname resultvalue@main.base.mmbc\endcsname{31.3}
\expandafter\def\csname resultvalue@main.base.mmsplus\endcsname{37.6}
\expandafter\def\csname resultvalue@main.base.bcv3\endcsname{31.7}
\expandafter\def\csname resultvalue@main.base.visbrowse\endcsname{48.5}
\expandafter\def\csname resultvalue@main.base.mms\endcsname{79.3}
\expandafter\def\csname resultvalue@main.base.simplevqa\endcsname{74.5}
\expandafter\def\csname resultvalue@main.base.livevqa\endcsname{84.5}
\expandafter\def\csname resultvalue@main.base.fvqa\endcsname{75.7}
\expandafter\def\csname resultvalue@main.sft.mmbc\endcsname{38.4}
\expandafter\def\csname resultvalue@main.sft.mmsplus\endcsname{42.8}
\expandafter\def\csname resultvalue@main.sft.bcv3\endcsname{41.0}
\expandafter\def\csname resultvalue@main.sft.visbrowse\endcsname{55.6}
\expandafter\def\csname resultvalue@main.sft.mms\endcsname{78.0}
\expandafter\def\csname resultvalue@main.sft.simplevqa\endcsname{75.6}
\expandafter\def\csname resultvalue@main.sft.livevqa\endcsname{85.7}
\expandafter\def\csname resultvalue@main.sft.fvqa\endcsname{77.2}
\expandafter\def\csname resultvalue@main.sft.gain_min\endcsname{5.2}
\expandafter\def\csname resultvalue@main.sft.gain_max\endcsname{9.3}
\expandafter\def\csname resultvalue@trajectory.queries\endcsname{5,209}
\expandafter\def\csname resultvalue@trajectory.solved\endcsname{3,501}
\expandafter\def\csname resultvalue@trajectory.correct_paths\endcsname{10,797}
\expandafter\def\csname resultvalue@review.queries\endcsname{5,735}
\expandafter\def\csname resultvalue@review.retained\endcsname{2,506}
\expandafter\def\csname resultvalue@review.rejected\endcsname{3,201}
\expandafter\def\csname resultvalue@review.unresolved\endcsname{28}
\expandafter\def\csname resultvalue@review.direct_answer\endcsname{2,304}
\expandafter\def\csname resultvalue@review.text_answer\endcsname{448}
\expandafter\def\csname resultvalue@review.invalid\endcsname{449}
\expandafter\def\csname resultvalue@review.visual_mean\endcsname{2.45}
\expandafter\def\csname resultvalue@review.visual_two\endcsname{62.8}
\expandafter\def\csname resultvalue@review.visual_three\endcsname{29.1}
\expandafter\def\csname resultvalue@review.visual_four\endcsname{8.1}
\expandafter\def\csname resultvalue@review.first_pass\endcsname{2,243}
\expandafter\def\csname resultvalue@review.flagged\endcsname{263}
\expandafter\def\csname resultvalue@review.disagreement\endcsname{63}
\expandafter\def\csname resultvalue@review.agreement\endcsname{76.0}
\expandafter\def\csname resultvalue@review.final_pass\endcsname{2,283}
\expandafter\def\csname resultvalue@review.wording\endcsname{54}
\expandafter\def\csname resultvalue@review.factual\endcsname{169}
\expandafter\def\csname resultvalue@trajectory.without_visual\endcsname{1,198}
\expandafter\def\csname resultvalue@trajectory.without_visual_percent\endcsname{34.2}
\expandafter\def\csname resultvalue@trajectory.mixed\endcsname{496}
\expandafter\def\csname resultvalue@trajectory.shorter_without_visual\endcsname{309}
\expandafter\def\csname resultvalue@trajectory.shorter_without_visual_percent\endcsname{62.3}
\expandafter\def\csname resultvalue@revision.rejected_eligible\endcsname{1,600}
\expandafter\def\csname resultvalue@revision.rejected_assessed\endcsname{41}
\expandafter\def\csname resultvalue@revision.rejected_retained\endcsname{8}
\expandafter\def\csname resultvalue@revision.accepted_assessed\endcsname{33}
\expandafter\def\csname resultvalue@revision.accepted_retained\endcsname{22}
\expandafter\def\csname resultvalue@reuse.eligible\endcsname{1,024}
\expandafter\def\csname resultvalue@reuse.assessed\endcsname{308}
\expandafter\def\csname resultvalue@reuse.retained\endcsname{98}
\expandafter\def\csname resultvalue@reuse.unique\endcsname{92}
\expandafter\def\csname resultvalue@reuse.no_candidate\endcsname{716}
\expandafter\def\csname resultvalue@reuse.rejected\endcsname{120}
\expandafter\def\csname resultvalue@reuse.unresolved\endcsname{90}
\expandafter\def\csname resultvalue@revision.strict_overlap\endcsname{621}
\expandafter\def\csname resultvalue@revision.borderline_overlap\endcsname{143}
\expandafter\def\csname resultvalue@revision.nonoverlap\endcsname{2,437}
\expandafter\def\csname resultvalue@revision.shortcut\endcsname{1,466}
\expandafter\def\csname resultvalue@revision.wording\endcsname{134}
\expandafter\def\csname resultvalue@construction.mixed\endcsname{39.3}
\expandafter\def\csname resultvalue@construction.same_role_mixed\endcsname{34.9}
\expandafter\def\csname resultvalue@construction.identification\endcsname{74.2}
\expandafter\def\csname resultvalue@construction.support\endcsname{20.0}
\expandafter\def\csname resultvalue@construction.visual_outputs_used\endcsname{62.1}
\expandafter\def\csname resultvalue@construction.visual_to_other\endcsname{25.8}
\expandafter\def\csname resultvalue@protocol.student_samples\endcsname{1}
\expandafter\def\csname resultvalue@construction.query_histories\endcsname{16,816}
\expandafter\def\csname resultvalue@construction.wording_flags\endcsname{453}
\expandafter\def\csname resultvalue@construction.accepted_rewordings\endcsname{131}
\expandafter\def\csname resultvalue@teacher_tools.n\endcsname{16,842}
\expandafter\def\csname resultvalue@teacher_tools.correct_n\endcsname{13,093}
\expandafter\def\csname resultvalue@teacher_tools.correct_visual_n\endcsname{12,585}
\expandafter\def\csname resultvalue@teacher_tools.text_image_coverage\endcsname{84.97}
\expandafter\def\csname resultvalue@teacher_tools.text_image_share\endcsname{13.45}
\expandafter\def\csname resultvalue@teacher_tools.public_max_text_image\endcsname{13.50}
\expandafter\def\csname resultvalue@teacher_tools.process_crop_coverage\endcsname{53.33}
\expandafter\def\csname resultvalue@teacher_tools.process_crop_share\endcsname{15.22}
\expandafter\def\csname resultvalue@teacher_tools.public_max_process_crop\endcsname{0.44}
\expandafter\def\csname resultvalue@teacher_tools.process_reverse_coverage\endcsname{11.16}
\expandafter\def\csname resultvalue@teacher_tools.process_reverse_share\endcsname{0.97}
\expandafter\def\csname resultvalue@teacher_tools.public_max_process_reverse\endcsname{0.48}
\expandafter\def\csname resultvalue@teacher_tools.redsearcher_mm_n\endcsname{21,140}
\expandafter\def\csname resultvalue@teacher_tools.opensearch_vl_sft_n\endcsname{17,608}
\expandafter\def\csname resultvalue@teacher_tools.opensearch_vl_rl_n\endcsname{8,816}
\expandafter\def\csname resultvalue@teacher_tools.vdr_demo_n\endcsname{4,096}
\expandafter\def\csname resultvalue@behavior.paired_n\endcsname{7413}
\expandafter\def\csname resultvalue@behavior.declared_n\endcsname{7513}
\expandafter\def\csname resultvalue@behavior.core_n\endcsname{941}
\expandafter\def\csname resultvalue@behavior.bootstrap_resamples\endcsname{4000}
\expandafter\def\csname resultvalue@behavior.mmbc.declared_n\endcsname{224}
\expandafter\def\csname resultvalue@behavior.mmbc.n\endcsname{198}
\expandafter\def\csname resultvalue@behavior.mmbc.base_acc\endcsname{28.8}
\expandafter\def\csname resultvalue@behavior.mmbc.sft_acc\endcsname{40.9}
\expandafter\def\csname resultvalue@behavior.mmbc.gained\endcsname{35}
\expandafter\def\csname resultvalue@behavior.mmbc.lost\endcsname{11}
\expandafter\def\csname resultvalue@behavior.mmbc.abs_delta\endcsname{12.1}
\expandafter\def\csname resultvalue@behavior.mmbc.base_visible_n\endcsname{224}
\expandafter\def\csname resultvalue@behavior.mmbc.base.image_crop_process.mean\endcsname{0.19}
\expandafter\def\csname resultvalue@behavior.mmbc.base.image_crop_process.coverage\endcsname{8.6}
\expandafter\def\csname resultvalue@behavior.mmbc.base.image_search_process.mean\endcsname{0.02}
\expandafter\def\csname resultvalue@behavior.mmbc.base.image_search_process.coverage\endcsname{2.0}
\expandafter\def\csname resultvalue@behavior.mmbc.base.text_image_search.mean\endcsname{1.04}
\expandafter\def\csname resultvalue@behavior.mmbc.base.text_image_search.coverage\endcsname{46.0}
\expandafter\def\csname resultvalue@behavior.mmbc.base.turns.mean\endcsname{29.37}
\expandafter\def\csname resultvalue@behavior.mmbc.base.turns.coverage\endcsname{100.0}
\expandafter\def\csname resultvalue@behavior.mmbc.base.visual_calls.mean\endcsname{1.59}
\expandafter\def\csname resultvalue@behavior.mmbc.base.visual_calls.coverage\endcsname{57.6}
\expandafter\def\csname resultvalue@behavior.mmbc.base.total_calls.mean\endcsname{28.46}
\expandafter\def\csname resultvalue@behavior.mmbc.base.total_calls.coverage\endcsname{100.0}
\expandafter\def\csname resultvalue@behavior.mmbc.sft_visible_n\endcsname{198}
\expandafter\def\csname resultvalue@behavior.mmbc.sft.image_crop_process.mean\endcsname{4.35}
\expandafter\def\csname resultvalue@behavior.mmbc.sft.image_crop_process.coverage\endcsname{31.3}
\expandafter\def\csname resultvalue@behavior.mmbc.sft.image_search_process.mean\endcsname{0.10}
\expandafter\def\csname resultvalue@behavior.mmbc.sft.image_search_process.coverage\endcsname{8.6}
\expandafter\def\csname resultvalue@behavior.mmbc.sft.text_image_search.mean\endcsname{2.20}
\expandafter\def\csname resultvalue@behavior.mmbc.sft.text_image_search.coverage\endcsname{61.1}
\expandafter\def\csname resultvalue@behavior.mmbc.sft.turns.mean\endcsname{33.91}
\expandafter\def\csname resultvalue@behavior.mmbc.sft.turns.coverage\endcsname{100.0}
\expandafter\def\csname resultvalue@behavior.mmbc.sft.visual_calls.mean\endcsname{8.34}
\expandafter\def\csname resultvalue@behavior.mmbc.sft.visual_calls.coverage\endcsname{82.8}
\expandafter\def\csname resultvalue@behavior.mmbc.sft.total_calls.mean\endcsname{45.37}
\expandafter\def\csname resultvalue@behavior.mmbc.sft.total_calls.coverage\endcsname{100.0}
\expandafter\def\csname resultvalue@behavior.mmsearch_plus.declared_n\endcsname{311}
\expandafter\def\csname resultvalue@behavior.mmsearch_plus.n\endcsname{308}
\expandafter\def\csname resultvalue@behavior.mmsearch_plus.base_acc\endcsname{36.7}
\expandafter\def\csname resultvalue@behavior.mmsearch_plus.sft_acc\endcsname{41.6}
\expandafter\def\csname resultvalue@behavior.mmsearch_plus.gained\endcsname{37}
\expandafter\def\csname resultvalue@behavior.mmsearch_plus.lost\endcsname{22}
\expandafter\def\csname resultvalue@behavior.mmsearch_plus.abs_delta\endcsname{4.9}
\expandafter\def\csname resultvalue@behavior.mmsearch_plus.base_visible_n\endcsname{311}
\expandafter\def\csname resultvalue@behavior.mmsearch_plus.base.image_crop_process.mean\endcsname{0.00}
\expandafter\def\csname resultvalue@behavior.mmsearch_plus.base.image_crop_process.coverage\endcsname{0.0}
\expandafter\def\csname resultvalue@behavior.mmsearch_plus.base.image_search_process.mean\endcsname{0.00}
\expandafter\def\csname resultvalue@behavior.mmsearch_plus.base.image_search_process.coverage\endcsname{0.0}
\expandafter\def\csname resultvalue@behavior.mmsearch_plus.base.text_image_search.mean\endcsname{0.12}
\expandafter\def\csname resultvalue@behavior.mmsearch_plus.base.text_image_search.coverage\endcsname{9.7}
\expandafter\def\csname resultvalue@behavior.mmsearch_plus.base.turns.mean\endcsname{8.48}
\expandafter\def\csname resultvalue@behavior.mmsearch_plus.base.turns.coverage\endcsname{100.0}
\expandafter\def\csname resultvalue@behavior.mmsearch_plus.base.visual_calls.mean\endcsname{0.71}
\expandafter\def\csname resultvalue@behavior.mmsearch_plus.base.visual_calls.coverage\endcsname{55.5}
\expandafter\def\csname resultvalue@behavior.mmsearch_plus.base.total_calls.mean\endcsname{8.51}
\expandafter\def\csname resultvalue@behavior.mmsearch_plus.base.total_calls.coverage\endcsname{100.0}
\expandafter\def\csname resultvalue@behavior.mmsearch_plus.sft_visible_n\endcsname{308}
\expandafter\def\csname resultvalue@behavior.mmsearch_plus.sft.image_crop_process.mean\endcsname{0.00}
\expandafter\def\csname resultvalue@behavior.mmsearch_plus.sft.image_crop_process.coverage\endcsname{0.0}
\expandafter\def\csname resultvalue@behavior.mmsearch_plus.sft.image_search_process.mean\endcsname{0.00}
\expandafter\def\csname resultvalue@behavior.mmsearch_plus.sft.image_search_process.coverage\endcsname{0.3}
\expandafter\def\csname resultvalue@behavior.mmsearch_plus.sft.text_image_search.mean\endcsname{0.19}
\expandafter\def\csname resultvalue@behavior.mmsearch_plus.sft.text_image_search.coverage\endcsname{10.4}
\expandafter\def\csname resultvalue@behavior.mmsearch_plus.sft.turns.mean\endcsname{9.83}
\expandafter\def\csname resultvalue@behavior.mmsearch_plus.sft.turns.coverage\endcsname{100.0}
\expandafter\def\csname resultvalue@behavior.mmsearch_plus.sft.visual_calls.mean\endcsname{2.24}
\expandafter\def\csname resultvalue@behavior.mmsearch_plus.sft.visual_calls.coverage\endcsname{93.2}
\expandafter\def\csname resultvalue@behavior.mmsearch_plus.sft.total_calls.mean\endcsname{13.86}
\expandafter\def\csname resultvalue@behavior.mmsearch_plus.sft.total_calls.coverage\endcsname{100.0}
\expandafter\def\csname resultvalue@behavior.browsecomp_v3.declared_n\endcsname{300}
\expandafter\def\csname resultvalue@behavior.browsecomp_v3.n\endcsname{269}
\expandafter\def\csname resultvalue@behavior.browsecomp_v3.base_acc\endcsname{32.7}
\expandafter\def\csname resultvalue@behavior.browsecomp_v3.sft_acc\endcsname{44.6}
\expandafter\def\csname resultvalue@behavior.browsecomp_v3.gained\endcsname{50}
\expandafter\def\csname resultvalue@behavior.browsecomp_v3.lost\endcsname{18}
\expandafter\def\csname resultvalue@behavior.browsecomp_v3.abs_delta\endcsname{11.9}
\expandafter\def\csname resultvalue@behavior.browsecomp_v3.base_visible_n\endcsname{300}
\expandafter\def\csname resultvalue@behavior.browsecomp_v3.base.image_crop_process.mean\endcsname{0.14}
\expandafter\def\csname resultvalue@behavior.browsecomp_v3.base.image_crop_process.coverage\endcsname{6.7}
\expandafter\def\csname resultvalue@behavior.browsecomp_v3.base.image_search_process.mean\endcsname{0.01}
\expandafter\def\csname resultvalue@behavior.browsecomp_v3.base.image_search_process.coverage\endcsname{1.5}
\expandafter\def\csname resultvalue@behavior.browsecomp_v3.base.text_image_search.mean\endcsname{0.49}
\expandafter\def\csname resultvalue@behavior.browsecomp_v3.base.text_image_search.coverage\endcsname{34.6}
\expandafter\def\csname resultvalue@behavior.browsecomp_v3.base.turns.mean\endcsname{13.88}
\expandafter\def\csname resultvalue@behavior.browsecomp_v3.base.turns.coverage\endcsname{100.0}
\expandafter\def\csname resultvalue@behavior.browsecomp_v3.base.visual_calls.mean\endcsname{1.35}
\expandafter\def\csname resultvalue@behavior.browsecomp_v3.base.visual_calls.coverage\endcsname{69.9}
\expandafter\def\csname resultvalue@behavior.browsecomp_v3.base.total_calls.mean\endcsname{13.14}
\expandafter\def\csname resultvalue@behavior.browsecomp_v3.base.total_calls.coverage\endcsname{100.0}
\expandafter\def\csname resultvalue@behavior.browsecomp_v3.sft_visible_n\endcsname{269}
\expandafter\def\csname resultvalue@behavior.browsecomp_v3.sft.image_crop_process.mean\endcsname{1.49}
\expandafter\def\csname resultvalue@behavior.browsecomp_v3.sft.image_crop_process.coverage\endcsname{17.8}
\expandafter\def\csname resultvalue@behavior.browsecomp_v3.sft.image_search_process.mean\endcsname{0.07}
\expandafter\def\csname resultvalue@behavior.browsecomp_v3.sft.image_search_process.coverage\endcsname{4.5}
\expandafter\def\csname resultvalue@behavior.browsecomp_v3.sft.text_image_search.mean\endcsname{0.88}
\expandafter\def\csname resultvalue@behavior.browsecomp_v3.sft.text_image_search.coverage\endcsname{47.2}
\expandafter\def\csname resultvalue@behavior.browsecomp_v3.sft.turns.mean\endcsname{13.20}
\expandafter\def\csname resultvalue@behavior.browsecomp_v3.sft.turns.coverage\endcsname{100.0}
\expandafter\def\csname resultvalue@behavior.browsecomp_v3.sft.visual_calls.mean\endcsname{4.36}
\expandafter\def\csname resultvalue@behavior.browsecomp_v3.sft.visual_calls.coverage\endcsname{95.9}
\expandafter\def\csname resultvalue@behavior.browsecomp_v3.sft.total_calls.mean\endcsname{17.80}
\expandafter\def\csname resultvalue@behavior.browsecomp_v3.sft.total_calls.coverage\endcsname{100.0}
\expandafter\def\csname resultvalue@behavior.VisBrowse.declared_n\endcsname{169}
\expandafter\def\csname resultvalue@behavior.VisBrowse.n\endcsname{166}
\expandafter\def\csname resultvalue@behavior.VisBrowse.base_acc\endcsname{46.4}
\expandafter\def\csname resultvalue@behavior.VisBrowse.sft_acc\endcsname{56.6}
\expandafter\def\csname resultvalue@behavior.VisBrowse.gained\endcsname{32}
\expandafter\def\csname resultvalue@behavior.VisBrowse.lost\endcsname{15}
\expandafter\def\csname resultvalue@behavior.VisBrowse.abs_delta\endcsname{10.2}
\expandafter\def\csname resultvalue@behavior.VisBrowse.base_visible_n\endcsname{166}
\expandafter\def\csname resultvalue@behavior.VisBrowse.base.image_crop_process.mean\endcsname{0.08}
\expandafter\def\csname resultvalue@behavior.VisBrowse.base.image_crop_process.coverage\endcsname{3.6}
\expandafter\def\csname resultvalue@behavior.VisBrowse.base.image_search_process.mean\endcsname{0.00}
\expandafter\def\csname resultvalue@behavior.VisBrowse.base.image_search_process.coverage\endcsname{0.0}
\expandafter\def\csname resultvalue@behavior.VisBrowse.base.text_image_search.mean\endcsname{0.60}
\expandafter\def\csname resultvalue@behavior.VisBrowse.base.text_image_search.coverage\endcsname{54.8}
\expandafter\def\csname resultvalue@behavior.VisBrowse.base.turns.mean\endcsname{10.55}
\expandafter\def\csname resultvalue@behavior.VisBrowse.base.turns.coverage\endcsname{100.0}
\expandafter\def\csname resultvalue@behavior.VisBrowse.base.visual_calls.mean\endcsname{1.04}
\expandafter\def\csname resultvalue@behavior.VisBrowse.base.visual_calls.coverage\endcsname{70.5}
\expandafter\def\csname resultvalue@behavior.VisBrowse.base.total_calls.mean\endcsname{9.59}
\expandafter\def\csname resultvalue@behavior.VisBrowse.base.total_calls.coverage\endcsname{100.0}
\expandafter\def\csname resultvalue@behavior.VisBrowse.sft_visible_n\endcsname{166}
\expandafter\def\csname resultvalue@behavior.VisBrowse.sft.image_crop_process.mean\endcsname{2.13}
\expandafter\def\csname resultvalue@behavior.VisBrowse.sft.image_crop_process.coverage\endcsname{30.1}
\expandafter\def\csname resultvalue@behavior.VisBrowse.sft.image_search_process.mean\endcsname{0.04}
\expandafter\def\csname resultvalue@behavior.VisBrowse.sft.image_search_process.coverage\endcsname{3.0}
\expandafter\def\csname resultvalue@behavior.VisBrowse.sft.text_image_search.mean\endcsname{1.10}
\expandafter\def\csname resultvalue@behavior.VisBrowse.sft.text_image_search.coverage\endcsname{80.1}
\expandafter\def\csname resultvalue@behavior.VisBrowse.sft.turns.mean\endcsname{10.22}
\expandafter\def\csname resultvalue@behavior.VisBrowse.sft.turns.coverage\endcsname{100.0}
\expandafter\def\csname resultvalue@behavior.VisBrowse.sft.visual_calls.mean\endcsname{4.39}
\expandafter\def\csname resultvalue@behavior.VisBrowse.sft.visual_calls.coverage\endcsname{97.0}
\expandafter\def\csname resultvalue@behavior.VisBrowse.sft.total_calls.mean\endcsname{13.71}
\expandafter\def\csname resultvalue@behavior.VisBrowse.sft.total_calls.coverage\endcsname{100.0}
\expandafter\def\csname resultvalue@behavior.SimpleVQA.declared_n\endcsname{2025}
\expandafter\def\csname resultvalue@behavior.SimpleVQA.n\endcsname{2025}
\expandafter\def\csname resultvalue@behavior.SimpleVQA.base_acc\endcsname{74.7}
\expandafter\def\csname resultvalue@behavior.SimpleVQA.sft_acc\endcsname{75.3}
\expandafter\def\csname resultvalue@behavior.SimpleVQA.gained\endcsname{133}
\expandafter\def\csname resultvalue@behavior.SimpleVQA.lost\endcsname{121}
\expandafter\def\csname resultvalue@behavior.SimpleVQA.abs_delta\endcsname{0.6}
\expandafter\def\csname resultvalue@behavior.SimpleVQA.base_visible_n\endcsname{2025}
\expandafter\def\csname resultvalue@behavior.SimpleVQA.base.image_crop_process.mean\endcsname{0.00}
\expandafter\def\csname resultvalue@behavior.SimpleVQA.base.image_crop_process.coverage\endcsname{0.0}
\expandafter\def\csname resultvalue@behavior.SimpleVQA.base.image_search_process.mean\endcsname{0.00}
\expandafter\def\csname resultvalue@behavior.SimpleVQA.base.image_search_process.coverage\endcsname{0.0}
\expandafter\def\csname resultvalue@behavior.SimpleVQA.base.text_image_search.mean\endcsname{0.14}
\expandafter\def\csname resultvalue@behavior.SimpleVQA.base.text_image_search.coverage\endcsname{10.7}
\expandafter\def\csname resultvalue@behavior.SimpleVQA.base.turns.mean\endcsname{4.30}
\expandafter\def\csname resultvalue@behavior.SimpleVQA.base.turns.coverage\endcsname{100.0}
\expandafter\def\csname resultvalue@behavior.SimpleVQA.base.visual_calls.mean\endcsname{0.86}
\expandafter\def\csname resultvalue@behavior.SimpleVQA.base.visual_calls.coverage\endcsname{68.2}
\expandafter\def\csname resultvalue@behavior.SimpleVQA.base.total_calls.mean\endcsname{3.34}
\expandafter\def\csname resultvalue@behavior.SimpleVQA.base.total_calls.coverage\endcsname{87.2}
\expandafter\def\csname resultvalue@behavior.SimpleVQA.sft_visible_n\endcsname{2025}
\expandafter\def\csname resultvalue@behavior.SimpleVQA.sft.image_crop_process.mean\endcsname{0.00}
\expandafter\def\csname resultvalue@behavior.SimpleVQA.sft.image_crop_process.coverage\endcsname{0.1}
\expandafter\def\csname resultvalue@behavior.SimpleVQA.sft.image_search_process.mean\endcsname{0.00}
\expandafter\def\csname resultvalue@behavior.SimpleVQA.sft.image_search_process.coverage\endcsname{0.0}
\expandafter\def\csname resultvalue@behavior.SimpleVQA.sft.text_image_search.mean\endcsname{0.22}
\expandafter\def\csname resultvalue@behavior.SimpleVQA.sft.text_image_search.coverage\endcsname{8.0}
\expandafter\def\csname resultvalue@behavior.SimpleVQA.sft.turns.mean\endcsname{4.37}
\expandafter\def\csname resultvalue@behavior.SimpleVQA.sft.turns.coverage\endcsname{100.0}
\expandafter\def\csname resultvalue@behavior.SimpleVQA.sft.visual_calls.mean\endcsname{1.51}
\expandafter\def\csname resultvalue@behavior.SimpleVQA.sft.visual_calls.coverage\endcsname{80.9}
\expandafter\def\csname resultvalue@behavior.SimpleVQA.sft.total_calls.mean\endcsname{4.76}
\expandafter\def\csname resultvalue@behavior.SimpleVQA.sft.total_calls.coverage\endcsname{90.4}
\expandafter\def\csname resultvalue@behavior.FVQA.declared_n\endcsname{1800}
\expandafter\def\csname resultvalue@behavior.FVQA.n\endcsname{1800}
\expandafter\def\csname resultvalue@behavior.FVQA.base_acc\endcsname{74.4}
\expandafter\def\csname resultvalue@behavior.FVQA.sft_acc\endcsname{77.0}
\expandafter\def\csname resultvalue@behavior.FVQA.gained\endcsname{142}
\expandafter\def\csname resultvalue@behavior.FVQA.lost\endcsname{95}
\expandafter\def\csname resultvalue@behavior.FVQA.abs_delta\endcsname{2.6}
\expandafter\def\csname resultvalue@behavior.FVQA.base_visible_n\endcsname{1800}
\expandafter\def\csname resultvalue@behavior.FVQA.base.image_crop_process.mean\endcsname{0.00}
\expandafter\def\csname resultvalue@behavior.FVQA.base.image_crop_process.coverage\endcsname{0.0}
\expandafter\def\csname resultvalue@behavior.FVQA.base.image_search_process.mean\endcsname{0.00}
\expandafter\def\csname resultvalue@behavior.FVQA.base.image_search_process.coverage\endcsname{0.0}
\expandafter\def\csname resultvalue@behavior.FVQA.base.text_image_search.mean\endcsname{0.08}
\expandafter\def\csname resultvalue@behavior.FVQA.base.text_image_search.coverage\endcsname{6.0}
\expandafter\def\csname resultvalue@behavior.FVQA.base.turns.mean\endcsname{5.58}
\expandafter\def\csname resultvalue@behavior.FVQA.base.turns.coverage\endcsname{100.0}
\expandafter\def\csname resultvalue@behavior.FVQA.base.visual_calls.mean\endcsname{0.64}
\expandafter\def\csname resultvalue@behavior.FVQA.base.visual_calls.coverage\endcsname{56.6}
\expandafter\def\csname resultvalue@behavior.FVQA.base.total_calls.mean\endcsname{4.59}
\expandafter\def\csname resultvalue@behavior.FVQA.base.total_calls.coverage\endcsname{99.6}
\expandafter\def\csname resultvalue@behavior.FVQA.sft_visible_n\endcsname{1800}
\expandafter\def\csname resultvalue@behavior.FVQA.sft.image_crop_process.mean\endcsname{0.00}
\expandafter\def\csname resultvalue@behavior.FVQA.sft.image_crop_process.coverage\endcsname{0.0}
\expandafter\def\csname resultvalue@behavior.FVQA.sft.image_search_process.mean\endcsname{0.00}
\expandafter\def\csname resultvalue@behavior.FVQA.sft.image_search_process.coverage\endcsname{0.1}
\expandafter\def\csname resultvalue@behavior.FVQA.sft.text_image_search.mean\endcsname{0.07}
\expandafter\def\csname resultvalue@behavior.FVQA.sft.text_image_search.coverage\endcsname{3.7}
\expandafter\def\csname resultvalue@behavior.FVQA.sft.turns.mean\endcsname{4.91}
\expandafter\def\csname resultvalue@behavior.FVQA.sft.turns.coverage\endcsname{100.0}
\expandafter\def\csname resultvalue@behavior.FVQA.sft.visual_calls.mean\endcsname{0.97}
\expandafter\def\csname resultvalue@behavior.FVQA.sft.visual_calls.coverage\endcsname{77.6}
\expandafter\def\csname resultvalue@behavior.FVQA.sft.total_calls.mean\endcsname{4.93}
\expandafter\def\csname resultvalue@behavior.FVQA.sft.total_calls.coverage\endcsname{99.7}
\expandafter\def\csname resultvalue@behavior.livevqa-benchmark.declared_n\endcsname{2384}
\expandafter\def\csname resultvalue@behavior.livevqa-benchmark.n\endcsname{2347}
\expandafter\def\csname resultvalue@behavior.livevqa-benchmark.base_acc\endcsname{85.6}
\expandafter\def\csname resultvalue@behavior.livevqa-benchmark.sft_acc\endcsname{86.4}
\expandafter\def\csname resultvalue@behavior.livevqa-benchmark.gained\endcsname{130}
\expandafter\def\csname resultvalue@behavior.livevqa-benchmark.lost\endcsname{112}
\expandafter\def\csname resultvalue@behavior.livevqa-benchmark.abs_delta\endcsname{0.8}
\expandafter\def\csname resultvalue@behavior.livevqa-benchmark.base_visible_n\endcsname{2356}
\expandafter\def\csname resultvalue@behavior.livevqa-benchmark.base.image_crop_process.mean\endcsname{0.00}
\expandafter\def\csname resultvalue@behavior.livevqa-benchmark.base.image_crop_process.coverage\endcsname{0.0}
\expandafter\def\csname resultvalue@behavior.livevqa-benchmark.base.image_search_process.mean\endcsname{0.00}
\expandafter\def\csname resultvalue@behavior.livevqa-benchmark.base.image_search_process.coverage\endcsname{0.0}
\expandafter\def\csname resultvalue@behavior.livevqa-benchmark.base.text_image_search.mean\endcsname{0.11}
\expandafter\def\csname resultvalue@behavior.livevqa-benchmark.base.text_image_search.coverage\endcsname{9.5}
\expandafter\def\csname resultvalue@behavior.livevqa-benchmark.base.turns.mean\endcsname{7.08}
\expandafter\def\csname resultvalue@behavior.livevqa-benchmark.base.turns.coverage\endcsname{100.0}
\expandafter\def\csname resultvalue@behavior.livevqa-benchmark.base.visual_calls.mean\endcsname{0.58}
\expandafter\def\csname resultvalue@behavior.livevqa-benchmark.base.visual_calls.coverage\endcsname{48.9}
\expandafter\def\csname resultvalue@behavior.livevqa-benchmark.base.total_calls.mean\endcsname{6.09}
\expandafter\def\csname resultvalue@behavior.livevqa-benchmark.base.total_calls.coverage\endcsname{99.7}
\expandafter\def\csname resultvalue@behavior.livevqa-benchmark.sft_visible_n\endcsname{2347}
\expandafter\def\csname resultvalue@behavior.livevqa-benchmark.sft.image_crop_process.mean\endcsname{0.00}
\expandafter\def\csname resultvalue@behavior.livevqa-benchmark.sft.image_crop_process.coverage\endcsname{0.0}
\expandafter\def\csname resultvalue@behavior.livevqa-benchmark.sft.image_search_process.mean\endcsname{0.00}
\expandafter\def\csname resultvalue@behavior.livevqa-benchmark.sft.image_search_process.coverage\endcsname{0.0}
\expandafter\def\csname resultvalue@behavior.livevqa-benchmark.sft.text_image_search.mean\endcsname{0.11}
\expandafter\def\csname resultvalue@behavior.livevqa-benchmark.sft.text_image_search.coverage\endcsname{5.4}
\expandafter\def\csname resultvalue@behavior.livevqa-benchmark.sft.turns.mean\endcsname{5.88}
\expandafter\def\csname resultvalue@behavior.livevqa-benchmark.sft.turns.coverage\endcsname{100.0}
\expandafter\def\csname resultvalue@behavior.livevqa-benchmark.sft.visual_calls.mean\endcsname{1.45}
\expandafter\def\csname resultvalue@behavior.livevqa-benchmark.sft.visual_calls.coverage\endcsname{89.0}
\expandafter\def\csname resultvalue@behavior.livevqa-benchmark.sft.total_calls.mean\endcsname{7.01}
\expandafter\def\csname resultvalue@behavior.livevqa-benchmark.sft.total_calls.coverage\endcsname{99.8}
\expandafter\def\csname resultvalue@behavior.MMSearch.declared_n\endcsname{300}
\expandafter\def\csname resultvalue@behavior.MMSearch.n\endcsname{300}
\expandafter\def\csname resultvalue@behavior.MMSearch.base_acc\endcsname{79.3}
\expandafter\def\csname resultvalue@behavior.MMSearch.sft_acc\endcsname{78.0}
\expandafter\def\csname resultvalue@behavior.MMSearch.gained\endcsname{11}
\expandafter\def\csname resultvalue@behavior.MMSearch.lost\endcsname{15}
\expandafter\def\csname resultvalue@behavior.MMSearch.abs_delta\endcsname{1.3}
\expandafter\def\csname resultvalue@behavior.MMSearch.base_visible_n\endcsname{300}
\expandafter\def\csname resultvalue@behavior.MMSearch.base.image_crop_process.mean\endcsname{0.00}
\expandafter\def\csname resultvalue@behavior.MMSearch.base.image_crop_process.coverage\endcsname{0.0}
\expandafter\def\csname resultvalue@behavior.MMSearch.base.image_search_process.mean\endcsname{0.00}
\expandafter\def\csname resultvalue@behavior.MMSearch.base.image_search_process.coverage\endcsname{0.0}
\expandafter\def\csname resultvalue@behavior.MMSearch.base.text_image_search.mean\endcsname{0.05}
\expandafter\def\csname resultvalue@behavior.MMSearch.base.text_image_search.coverage\endcsname{4.0}
\expandafter\def\csname resultvalue@behavior.MMSearch.base.turns.mean\endcsname{6.10}
\expandafter\def\csname resultvalue@behavior.MMSearch.base.turns.coverage\endcsname{100.0}
\expandafter\def\csname resultvalue@behavior.MMSearch.base.visual_calls.mean\endcsname{0.35}
\expandafter\def\csname resultvalue@behavior.MMSearch.base.visual_calls.coverage\endcsname{32.7}
\expandafter\def\csname resultvalue@behavior.MMSearch.base.total_calls.mean\endcsname{5.11}
\expandafter\def\csname resultvalue@behavior.MMSearch.base.total_calls.coverage\endcsname{99.7}
\expandafter\def\csname resultvalue@behavior.MMSearch.sft_visible_n\endcsname{300}
\expandafter\def\csname resultvalue@behavior.MMSearch.sft.image_crop_process.mean\endcsname{0.06}
\expandafter\def\csname resultvalue@behavior.MMSearch.sft.image_crop_process.coverage\endcsname{0.7}
\expandafter\def\csname resultvalue@behavior.MMSearch.sft.image_search_process.mean\endcsname{0.01}
\expandafter\def\csname resultvalue@behavior.MMSearch.sft.image_search_process.coverage\endcsname{0.3}
\expandafter\def\csname resultvalue@behavior.MMSearch.sft.text_image_search.mean\endcsname{0.05}
\expandafter\def\csname resultvalue@behavior.MMSearch.sft.text_image_search.coverage\endcsname{4.7}
\expandafter\def\csname resultvalue@behavior.MMSearch.sft.turns.mean\endcsname{5.40}
\expandafter\def\csname resultvalue@behavior.MMSearch.sft.turns.coverage\endcsname{100.0}
\expandafter\def\csname resultvalue@behavior.MMSearch.sft.visual_calls.mean\endcsname{0.55}
\expandafter\def\csname resultvalue@behavior.MMSearch.sft.visual_calls.coverage\endcsname{43.0}
\expandafter\def\csname resultvalue@behavior.MMSearch.sft.total_calls.mean\endcsname{4.96}
\expandafter\def\csname resultvalue@behavior.MMSearch.sft.total_calls.coverage\endcsname{100.0}
\expandafter\def\csname resultvalue@main.base.bcvl_l1\endcsname{44.7}
\expandafter\def\csname resultvalue@main.base.bcvl_l2\endcsname{51.0}
\expandafter\def\csname resultvalue@main.sft.bcvl_l1\endcsname{49.3}
\expandafter\def\csname resultvalue@main.sft.bcvl_l2\endcsname{59.5}
\expandafter\def\csname resultvalue@teacher_tools.input_n\endcsname{5,775}
\expandafter\def\csname resultvalue@teacher_tools.input_image_percent\endcsname{34.29}
\expandafter\def\csname resultvalue@teacher_tools.input_reverse_conditional\endcsname{64.87}
\expandafter\def\csname resultvalue@teacher_tools.input_reverse_coverage\endcsname{64.87}
\expandafter\def\csname resultvalue@teacher_tools.input_reverse_share\endcsname{1.68}
\expandafter\def\csname resultvalue@teacher_tools.public_max_input_reverse\endcsname{94.68}
\expandafter\def\csname resultvalue@teacher_tools.input_crop_coverage\endcsname{20.05}
\expandafter\def\csname resultvalue@teacher_tools.input_crop_share\endcsname{1.64}
\expandafter\def\csname resultvalue@teacher_tools.public_max_input_crop\endcsname{22.29}
\expandafter\def\csname resultvalue@protocol.direct_samples\endcsname{4}
\expandafter\def\csname resultvalue@protocol.react_samples\endcsname{8}
\expandafter\def\csname resultvalue@training.candidate_n\endcsname{19,303}
\expandafter\def\csname resultvalue@training.train_n\endcsname{17,372}
\expandafter\def\csname resultvalue@training.validation_n\endcsname{1,931}
\expandafter\def\csname resultvalue@training.global_batch\endcsname{128}
\expandafter\def\csname resultvalue@training.epochs\endcsname{3}
\expandafter\def\csname resultvalue@training.updates\endcsname{405}
\expandafter\def\csname resultvalue@training.workers\endcsname{64}
\expandafter\def\csname resultvalue@training.sequence_parallel\endcsname{8}
\expandafter\def\csname resultvalue@training.data_parallel\endcsname{8}
\expandafter\def\csname resultvalue@training.micro_batch\endcsname{1}
\expandafter\def\csname resultvalue@training.gradient_accumulation\endcsname{16}
\expandafter\def\csname resultvalue@training.updates_per_epoch\endcsname{135}
\expandafter\def\csname resultvalue@training.validation_batches\endcsname{241}
\expandafter\def\csname resultvalue@training.candidate_k\endcsname{19}
\expandafter\def\csname resultvalue@quality.direct.ours.no_correct_percent\endcsname{95.27}
\expandafter\def\csname resultvalue@quality.direct.ours.any_correct_percent\endcsname{4.7}
\expandafter\def\csname resultvalue@quality.direct.ours.mean_correct_count\endcsname{0.07}
\expandafter\def\csname resultvalue@quality.direct.red.no_correct_percent\endcsname{91.87}
\expandafter\def\csname resultvalue@quality.direct.red.any_correct_percent\endcsname{8.13}
\expandafter\def\csname resultvalue@quality.direct.red.mean_correct_count\endcsname{0.15}
\expandafter\def\csname resultvalue@quality.direct.opensearch.no_correct_percent\endcsname{87.85}
\expandafter\def\csname resultvalue@quality.direct.opensearch.any_correct_percent\endcsname{12.15}
\expandafter\def\csname resultvalue@quality.direct.opensearch.mean_correct_count\endcsname{0.21}
\expandafter\def\csname resultvalue@quality.react.ours.no_correct_percent\endcsname{54.71}
\expandafter\def\csname resultvalue@quality.react.ours.any_correct_percent\endcsname{45.29}
\expandafter\def\csname resultvalue@quality.react.ours.mean_correct_count\endcsname{2.27}
\expandafter\def\csname resultvalue@quality.react.red.no_correct_percent\endcsname{2.01}
\expandafter\def\csname resultvalue@quality.react.red.any_correct_percent\endcsname{97.99}
\expandafter\def\csname resultvalue@quality.react.red.mean_correct_count\endcsname{5.93}
\expandafter\def\csname resultvalue@quality.react.opensearch.no_correct_percent\endcsname{55.09}
\expandafter\def\csname resultvalue@quality.react.opensearch.any_correct_percent\endcsname{44.91}
\expandafter\def\csname resultvalue@quality.react.opensearch.mean_correct_count\endcsname{2.39}
\expandafter\def\csname resultvalue@query_inputs.ours.n\endcsname{11,271}
\expandafter\def\csname resultvalue@query_inputs.ours.input_n\endcsname{4,595}
\expandafter\def\csname resultvalue@query_inputs.ours.percent\endcsname{40.77}
\expandafter\def\csname resultvalue@query_inputs.opensearch_vl_rl.n\endcsname{2,218}
\expandafter\def\csname resultvalue@query_inputs.opensearch_vl_rl.input_n\endcsname{2,218}
\expandafter\def\csname resultvalue@query_inputs.opensearch_vl_rl.percent\endcsname{100.00}
\expandafter\def\csname resultvalue@query_inputs.vdr_demo.n\endcsname{512}
\expandafter\def\csname resultvalue@query_inputs.vdr_demo.input_n\endcsname{512}
\expandafter\def\csname resultvalue@query_inputs.vdr_demo.percent\endcsname{100.00}
\expandafter\def\csname resultvalue@query_inputs.redsearcher_mm.n\endcsname{5,326}
\expandafter\def\csname resultvalue@query_inputs.redsearcher_mm.input_n\endcsname{5,326}
\expandafter\def\csname resultvalue@query_inputs.redsearcher_mm.percent\endcsname{100.00}
\expandafter\def\csname resultvalue@query_inputs.opensearch_vl_sft.n\endcsname{17,608}
\expandafter\def\csname resultvalue@query_inputs.opensearch_vl_sft.input_n\endcsname{17,608}
\expandafter\def\csname resultvalue@query_inputs.opensearch_vl_sft.percent\endcsname{100.00}
\expandafter\def\csname resultvalue@query_inputs.ours.without_input_percent\endcsname{59.2}
\expandafter\def\csname resultvalue@query_inputs.opensearch_vl_rl.without_input_percent\endcsname{0.00}
\expandafter\def\csname resultvalue@query_inputs.vdr_demo.without_input_percent\endcsname{0.00}
\expandafter\def\csname resultvalue@query_inputs.redsearcher_mm.without_input_percent\endcsname{0.00}
\expandafter\def\csname resultvalue@query_inputs.opensearch_vl_sft.without_input_percent\endcsname{0.00}
\expandafter\def\csname resultvalue@main.base.bcvl\endcsname{47.9}
\expandafter\def\csname resultvalue@main.sft.bcvl\endcsname{54.4}
\expandafter\def\csname resultvalue@protocol.evaluation_samples\endcsname{4}
\expandafter\def\csname resultvalue@story.teacher.correct_percent\endcsname{77.7}
\expandafter\def\csname resultvalue@story.teacher.visual_given_correct_percent\endcsname{96.1}
\expandafter\def\csname resultvalue@story.teacher.correct_text_image_search\endcsname{85.3}
\expandafter\def\csname resultvalue@story.teacher.correct_image_crop_process\endcsname{54.1}
\expandafter\def\csname resultvalue@story.teacher.correct_image_search_process\endcsname{9.2}
\expandafter\def\csname resultvalue@story.core_paired_n\endcsname{941}
\expandafter\def\csname resultvalue@story.reuse.mmbc.base\endcsname{9.6}
\expandafter\def\csname resultvalue@story.reuse.mmbc.sft\endcsname{33.3}
\expandafter\def\csname resultvalue@story.reuse.mmsearch_plus.base\endcsname{0.0}
\expandafter\def\csname resultvalue@story.reuse.mmsearch_plus.sft\endcsname{0.3}
\expandafter\def\csname resultvalue@story.reuse.browsecomp_v3.base\endcsname{8.2}
\expandafter\def\csname resultvalue@story.reuse.browsecomp_v3.sft\endcsname{20.1}
\expandafter\def\csname resultvalue@story.reuse.VisBrowse.base\endcsname{3.6}
\expandafter\def\csname resultvalue@story.reuse.VisBrowse.sft\endcsname{30.1}
\expandafter\def\csname resultvalue@story.pattern.base.tool_turns\endcsname{14.8}
\expandafter\def\csname resultvalue@story.pattern.base.calls_per_tool_turn\endcsname{1.01}
\expandafter\def\csname resultvalue@story.pattern.base.multi_call_turn_percent\endcsname{1.0}
\expandafter\def\csname resultvalue@story.pattern.base.multi_tool_turn_percent\endcsname{0.6}
\expandafter\def\csname resultvalue@story.pattern.base.mixed_turn_percent\endcsname{0.2}
\expandafter\def\csname resultvalue@story.pattern.base.mixed_turn_coverage\endcsname{2.3}
\expandafter\def\csname resultvalue@story.pattern.base.visual_coverage\endcsname{63.4}
\expandafter\def\csname resultvalue@story.pattern.base.early_visual_coverage\endcsname{38.0}
\expandafter\def\csname resultvalue@story.pattern.base.one_tool_turn_percent\endcsname{99.4}
\expandafter\def\csname resultvalue@story.pattern.base.same_family_multi_turn_percent\endcsname{0.4}
\expandafter\def\csname resultvalue@story.pattern.base.text_crop\endcsname{4.7}
\expandafter\def\csname resultvalue@story.pattern.base.text_crop_search\endcsname{3.6}
\expandafter\def\csname resultvalue@story.pattern.base.reverse_crop\endcsname{0.0}
\expandafter\def\csname resultvalue@story.pattern.base.crop_reverse\endcsname{0.8}
\expandafter\def\csname resultvalue@story.pattern.base.process_reverse\endcsname{0.9}
\expandafter\def\csname resultvalue@story.pattern.base.crop_refine\endcsname{0.0}
\expandafter\def\csname resultvalue@story.pattern.base.image_fetch\endcsname{20.3}
\expandafter\def\csname resultvalue@story.pattern.base.web_read\endcsname{88.5}
\expandafter\def\csname resultvalue@story.pattern.sft.tool_turns\endcsname{15.8}
\expandafter\def\csname resultvalue@story.pattern.sft.calls_per_tool_turn\endcsname{1.46}
\expandafter\def\csname resultvalue@story.pattern.sft.multi_call_turn_percent\endcsname{45.2}
\expandafter\def\csname resultvalue@story.pattern.sft.multi_tool_turn_percent\endcsname{40.6}
\expandafter\def\csname resultvalue@story.pattern.sft.mixed_turn_percent\endcsname{17.8}
\expandafter\def\csname resultvalue@story.pattern.sft.mixed_turn_coverage\endcsname{63.0}
\expandafter\def\csname resultvalue@story.pattern.sft.visual_coverage\endcsname{92.2}
\expandafter\def\csname resultvalue@story.pattern.sft.early_visual_coverage\endcsname{82.1}
\expandafter\def\csname resultvalue@story.pattern.sft.one_tool_turn_percent\endcsname{59.4}
\expandafter\def\csname resultvalue@story.pattern.sft.same_family_multi_turn_percent\endcsname{22.9}
\expandafter\def\csname resultvalue@story.pattern.sft.text_crop\endcsname{19.8}
\expandafter\def\csname resultvalue@story.pattern.sft.text_crop_search\endcsname{13.8}
\expandafter\def\csname resultvalue@story.pattern.sft.reverse_crop\endcsname{0.3}
\expandafter\def\csname resultvalue@story.pattern.sft.crop_reverse\endcsname{3.3}
\expandafter\def\csname resultvalue@story.pattern.sft.process_reverse\endcsname{4.1}
\expandafter\def\csname resultvalue@story.pattern.sft.crop_refine\endcsname{1.9}
\expandafter\def\csname resultvalue@story.pattern.sft.image_fetch\endcsname{42.8}
\expandafter\def\csname resultvalue@story.pattern.sft.web_read\endcsname{95.3}
\expandafter\def\csname resultvalue@story.pattern.mmbc.base.tool_turns\endcsname{28.4}
\expandafter\def\csname resultvalue@story.pattern.mmbc.base.calls_per_tool_turn\endcsname{1.01}
\expandafter\def\csname resultvalue@story.pattern.mmbc.base.multi_call_turn_percent\endcsname{0.7}
\expandafter\def\csname resultvalue@story.pattern.mmbc.base.multi_tool_turn_percent\endcsname{0.5}
\expandafter\def\csname resultvalue@story.pattern.mmbc.base.mixed_turn_percent\endcsname{0.1}
\expandafter\def\csname resultvalue@story.pattern.mmbc.base.mixed_turn_coverage\endcsname{2.0}
\expandafter\def\csname resultvalue@story.pattern.mmbc.base.visual_coverage\endcsname{57.6}
\expandafter\def\csname resultvalue@story.pattern.mmbc.base.early_visual_coverage\endcsname{25.3}
\expandafter\def\csname resultvalue@story.pattern.mmbc.base.one_tool_turn_percent\endcsname{99.5}
\expandafter\def\csname resultvalue@story.pattern.mmbc.base.same_family_multi_turn_percent\endcsname{0.4}
\expandafter\def\csname resultvalue@story.pattern.mmbc.base.text_crop\endcsname{8.6}
\expandafter\def\csname resultvalue@story.pattern.mmbc.base.text_crop_search\endcsname{7.6}
\expandafter\def\csname resultvalue@story.pattern.mmbc.base.reverse_crop\endcsname{0.0}
\expandafter\def\csname resultvalue@story.pattern.mmbc.base.crop_reverse\endcsname{0.0}
\expandafter\def\csname resultvalue@story.pattern.mmbc.base.process_reverse\endcsname{2.0}
\expandafter\def\csname resultvalue@story.pattern.mmbc.base.crop_refine\endcsname{0.0}
\expandafter\def\csname resultvalue@story.pattern.mmbc.base.image_fetch\endcsname{24.2}
\expandafter\def\csname resultvalue@story.pattern.mmbc.base.web_read\endcsname{98.0}
\expandafter\def\csname resultvalue@story.pattern.mmbc.sft.tool_turns\endcsname{32.9}
\expandafter\def\csname resultvalue@story.pattern.mmbc.sft.calls_per_tool_turn\endcsname{1.41}
\expandafter\def\csname resultvalue@story.pattern.mmbc.sft.multi_call_turn_percent\endcsname{40.4}
\expandafter\def\csname resultvalue@story.pattern.mmbc.sft.multi_tool_turn_percent\endcsname{35.9}
\expandafter\def\csname resultvalue@story.pattern.mmbc.sft.mixed_turn_percent\endcsname{14.9}
\expandafter\def\csname resultvalue@story.pattern.mmbc.sft.mixed_turn_coverage\endcsname{55.1}
\expandafter\def\csname resultvalue@story.pattern.mmbc.sft.visual_coverage\endcsname{82.8}
\expandafter\def\csname resultvalue@story.pattern.mmbc.sft.early_visual_coverage\endcsname{57.6}
\expandafter\def\csname resultvalue@story.pattern.mmbc.sft.one_tool_turn_percent\endcsname{64.1}
\expandafter\def\csname resultvalue@story.pattern.mmbc.sft.same_family_multi_turn_percent\endcsname{21.0}
\expandafter\def\csname resultvalue@story.pattern.mmbc.sft.text_crop\endcsname{31.3}
\expandafter\def\csname resultvalue@story.pattern.mmbc.sft.text_crop_search\endcsname{25.8}
\expandafter\def\csname resultvalue@story.pattern.mmbc.sft.reverse_crop\endcsname{0.5}
\expandafter\def\csname resultvalue@story.pattern.mmbc.sft.crop_reverse\endcsname{1.5}
\expandafter\def\csname resultvalue@story.pattern.mmbc.sft.process_reverse\endcsname{8.6}
\expandafter\def\csname resultvalue@story.pattern.mmbc.sft.crop_refine\endcsname{4.0}
\expandafter\def\csname resultvalue@story.pattern.mmbc.sft.image_fetch\endcsname{48.0}
\expandafter\def\csname resultvalue@story.pattern.mmbc.sft.web_read\endcsname{99.5}
\expandafter\def\csname resultvalue@story.pattern.mmsearch_plus.base.tool_turns\endcsname{8.5}
\expandafter\def\csname resultvalue@story.pattern.mmsearch_plus.base.calls_per_tool_turn\endcsname{1.01}
\expandafter\def\csname resultvalue@story.pattern.mmsearch_plus.base.multi_call_turn_percent\endcsname{0.6}
\expandafter\def\csname resultvalue@story.pattern.mmsearch_plus.base.multi_tool_turn_percent\endcsname{0.2}
\expandafter\def\csname resultvalue@story.pattern.mmsearch_plus.base.mixed_turn_percent\endcsname{0.1}
\expandafter\def\csname resultvalue@story.pattern.mmsearch_plus.base.mixed_turn_coverage\endcsname{0.6}
\expandafter\def\csname resultvalue@story.pattern.mmsearch_plus.base.visual_coverage\endcsname{55.5}
\expandafter\def\csname resultvalue@story.pattern.mmsearch_plus.base.early_visual_coverage\endcsname{48.1}
\expandafter\def\csname resultvalue@story.pattern.mmsearch_plus.base.one_tool_turn_percent\endcsname{99.8}
\expandafter\def\csname resultvalue@story.pattern.mmsearch_plus.base.same_family_multi_turn_percent\endcsname{0.1}
\expandafter\def\csname resultvalue@story.pattern.mmsearch_plus.base.text_crop\endcsname{0.0}
\expandafter\def\csname resultvalue@story.pattern.mmsearch_plus.base.text_crop_search\endcsname{0.0}
\expandafter\def\csname resultvalue@story.pattern.mmsearch_plus.base.reverse_crop\endcsname{0.0}
\expandafter\def\csname resultvalue@story.pattern.mmsearch_plus.base.crop_reverse\endcsname{0.0}
\expandafter\def\csname resultvalue@story.pattern.mmsearch_plus.base.process_reverse\endcsname{0.0}
\expandafter\def\csname resultvalue@story.pattern.mmsearch_plus.base.crop_refine\endcsname{0.0}
\expandafter\def\csname resultvalue@story.pattern.mmsearch_plus.base.image_fetch\endcsname{14.6}
\expandafter\def\csname resultvalue@story.pattern.mmsearch_plus.base.web_read\endcsname{83.1}
\expandafter\def\csname resultvalue@story.pattern.mmsearch_plus.sft.tool_turns\endcsname{8.8}
\expandafter\def\csname resultvalue@story.pattern.mmsearch_plus.sft.calls_per_tool_turn\endcsname{1.52}
\expandafter\def\csname resultvalue@story.pattern.mmsearch_plus.sft.multi_call_turn_percent\endcsname{52.4}
\expandafter\def\csname resultvalue@story.pattern.mmsearch_plus.sft.multi_tool_turn_percent\endcsname{49.3}
\expandafter\def\csname resultvalue@story.pattern.mmsearch_plus.sft.mixed_turn_percent\endcsname{18.6}
\expandafter\def\csname resultvalue@story.pattern.mmsearch_plus.sft.mixed_turn_coverage\endcsname{69.2}
\expandafter\def\csname resultvalue@story.pattern.mmsearch_plus.sft.visual_coverage\endcsname{93.2}
\expandafter\def\csname resultvalue@story.pattern.mmsearch_plus.sft.early_visual_coverage\endcsname{92.9}
\expandafter\def\csname resultvalue@story.pattern.mmsearch_plus.sft.one_tool_turn_percent\endcsname{50.7}
\expandafter\def\csname resultvalue@story.pattern.mmsearch_plus.sft.same_family_multi_turn_percent\endcsname{30.7}
\expandafter\def\csname resultvalue@story.pattern.mmsearch_plus.sft.text_crop\endcsname{0.0}
\expandafter\def\csname resultvalue@story.pattern.mmsearch_plus.sft.text_crop_search\endcsname{0.0}
\expandafter\def\csname resultvalue@story.pattern.mmsearch_plus.sft.reverse_crop\endcsname{0.0}
\expandafter\def\csname resultvalue@story.pattern.mmsearch_plus.sft.crop_reverse\endcsname{2.3}
\expandafter\def\csname resultvalue@story.pattern.mmsearch_plus.sft.process_reverse\endcsname{0.3}
\expandafter\def\csname resultvalue@story.pattern.mmsearch_plus.sft.crop_refine\endcsname{0.0}
\expandafter\def\csname resultvalue@story.pattern.mmsearch_plus.sft.image_fetch\endcsname{36.0}
\expandafter\def\csname resultvalue@story.pattern.mmsearch_plus.sft.web_read\endcsname{91.6}
\expandafter\def\csname resultvalue@story.pattern.browsecomp_v3.base.tool_turns\endcsname{12.9}
\expandafter\def\csname resultvalue@story.pattern.browsecomp_v3.base.calls_per_tool_turn\endcsname{1.03}
\expandafter\def\csname resultvalue@story.pattern.browsecomp_v3.base.multi_call_turn_percent\endcsname{2.3}
\expandafter\def\csname resultvalue@story.pattern.browsecomp_v3.base.multi_tool_turn_percent\endcsname{1.6}
\expandafter\def\csname resultvalue@story.pattern.browsecomp_v3.base.mixed_turn_percent\endcsname{0.5}
\expandafter\def\csname resultvalue@story.pattern.browsecomp_v3.base.mixed_turn_coverage\endcsname{5.2}
\expandafter\def\csname resultvalue@story.pattern.browsecomp_v3.base.visual_coverage\endcsname{69.9}
\expandafter\def\csname resultvalue@story.pattern.browsecomp_v3.base.early_visual_coverage\endcsname{45.0}
\expandafter\def\csname resultvalue@story.pattern.browsecomp_v3.base.one_tool_turn_percent\endcsname{98.4}
\expandafter\def\csname resultvalue@story.pattern.browsecomp_v3.base.same_family_multi_turn_percent\endcsname{1.1}
\expandafter\def\csname resultvalue@story.pattern.browsecomp_v3.base.text_crop\endcsname{6.7}
\expandafter\def\csname resultvalue@story.pattern.browsecomp_v3.base.text_crop_search\endcsname{3.7}
\expandafter\def\csname resultvalue@story.pattern.browsecomp_v3.base.reverse_crop\endcsname{0.0}
\expandafter\def\csname resultvalue@story.pattern.browsecomp_v3.base.crop_reverse\endcsname{1.9}
\expandafter\def\csname resultvalue@story.pattern.browsecomp_v3.base.process_reverse\endcsname{1.5}
\expandafter\def\csname resultvalue@story.pattern.browsecomp_v3.base.crop_refine\endcsname{0.0}
\expandafter\def\csname resultvalue@story.pattern.browsecomp_v3.base.image_fetch\endcsname{23.0}
\expandafter\def\csname resultvalue@story.pattern.browsecomp_v3.base.web_read\endcsname{92.2}
\expandafter\def\csname resultvalue@story.pattern.browsecomp_v3.sft.tool_turns\endcsname{12.2}
\expandafter\def\csname resultvalue@story.pattern.browsecomp_v3.sft.calls_per_tool_turn\endcsname{1.43}
\expandafter\def\csname resultvalue@story.pattern.browsecomp_v3.sft.multi_call_turn_percent\endcsname{41.5}
\expandafter\def\csname resultvalue@story.pattern.browsecomp_v3.sft.multi_tool_turn_percent\endcsname{37.1}
\expandafter\def\csname resultvalue@story.pattern.browsecomp_v3.sft.mixed_turn_percent\endcsname{15.7}
\expandafter\def\csname resultvalue@story.pattern.browsecomp_v3.sft.mixed_turn_coverage\endcsname{60.2}
\expandafter\def\csname resultvalue@story.pattern.browsecomp_v3.sft.visual_coverage\endcsname{95.9}
\expandafter\def\csname resultvalue@story.pattern.browsecomp_v3.sft.early_visual_coverage\endcsname{92.9}
\expandafter\def\csname resultvalue@story.pattern.browsecomp_v3.sft.one_tool_turn_percent\endcsname{62.9}
\expandafter\def\csname resultvalue@story.pattern.browsecomp_v3.sft.same_family_multi_turn_percent\endcsname{21.4}
\expandafter\def\csname resultvalue@story.pattern.browsecomp_v3.sft.text_crop\endcsname{17.8}
\expandafter\def\csname resultvalue@story.pattern.browsecomp_v3.sft.text_crop_search\endcsname{8.9}
\expandafter\def\csname resultvalue@story.pattern.browsecomp_v3.sft.reverse_crop\endcsname{0.0}
\expandafter\def\csname resultvalue@story.pattern.browsecomp_v3.sft.crop_reverse\endcsname{5.9}
\expandafter\def\csname resultvalue@story.pattern.browsecomp_v3.sft.process_reverse\endcsname{4.5}
\expandafter\def\csname resultvalue@story.pattern.browsecomp_v3.sft.crop_refine\endcsname{1.9}
\expandafter\def\csname resultvalue@story.pattern.browsecomp_v3.sft.image_fetch\endcsname{39.8}
\expandafter\def\csname resultvalue@story.pattern.browsecomp_v3.sft.web_read\endcsname{95.5}
\expandafter\def\csname resultvalue@story.pattern.VisBrowse.base.tool_turns\endcsname{9.6}
\expandafter\def\csname resultvalue@story.pattern.VisBrowse.base.calls_per_tool_turn\endcsname{1.00}
\expandafter\def\csname resultvalue@story.pattern.VisBrowse.base.multi_call_turn_percent\endcsname{0.3}
\expandafter\def\csname resultvalue@story.pattern.VisBrowse.base.multi_tool_turn_percent\endcsname{0.2}
\expandafter\def\csname resultvalue@story.pattern.VisBrowse.base.mixed_turn_percent\endcsname{0.1}
\expandafter\def\csname resultvalue@story.pattern.VisBrowse.base.mixed_turn_coverage\endcsname{1.2}
\expandafter\def\csname resultvalue@story.pattern.VisBrowse.base.visual_coverage\endcsname{70.5}
\expandafter\def\csname resultvalue@story.pattern.VisBrowse.base.early_visual_coverage\endcsname{33.7}
\expandafter\def\csname resultvalue@story.pattern.VisBrowse.base.one_tool_turn_percent\endcsname{99.8}
\expandafter\def\csname resultvalue@story.pattern.VisBrowse.base.same_family_multi_turn_percent\endcsname{0.1}
\expandafter\def\csname resultvalue@story.pattern.VisBrowse.base.text_crop\endcsname{3.6}
\expandafter\def\csname resultvalue@story.pattern.VisBrowse.base.text_crop_search\endcsname{3.0}
\expandafter\def\csname resultvalue@story.pattern.VisBrowse.base.reverse_crop\endcsname{0.0}
\expandafter\def\csname resultvalue@story.pattern.VisBrowse.base.crop_reverse\endcsname{1.2}
\expandafter\def\csname resultvalue@story.pattern.VisBrowse.base.process_reverse\endcsname{0.0}
\expandafter\def\csname resultvalue@story.pattern.VisBrowse.base.crop_refine\endcsname{0.0}
\expandafter\def\csname resultvalue@story.pattern.VisBrowse.base.image_fetch\endcsname{19.3}
\expandafter\def\csname resultvalue@story.pattern.VisBrowse.base.web_read\endcsname{80.7}
\expandafter\def\csname resultvalue@story.pattern.VisBrowse.sft.tool_turns\endcsname{9.2}
\expandafter\def\csname resultvalue@story.pattern.VisBrowse.sft.calls_per_tool_turn\endcsname{1.47}
\expandafter\def\csname resultvalue@story.pattern.VisBrowse.sft.multi_call_turn_percent\endcsname{46.3}
\expandafter\def\csname resultvalue@story.pattern.VisBrowse.sft.multi_tool_turn_percent\endcsname{40.3}
\expandafter\def\csname resultvalue@story.pattern.VisBrowse.sft.mixed_turn_percent\endcsname{22.0}
\expandafter\def\csname resultvalue@story.pattern.VisBrowse.sft.mixed_turn_coverage\endcsname{67.5}
\expandafter\def\csname resultvalue@story.pattern.VisBrowse.sft.visual_coverage\endcsname{97.0}
\expandafter\def\csname resultvalue@story.pattern.VisBrowse.sft.early_visual_coverage\endcsname{84.9}
\expandafter\def\csname resultvalue@story.pattern.VisBrowse.sft.one_tool_turn_percent\endcsname{59.7}
\expandafter\def\csname resultvalue@story.pattern.VisBrowse.sft.same_family_multi_turn_percent\endcsname{18.3}
\expandafter\def\csname resultvalue@story.pattern.VisBrowse.sft.text_crop\endcsname{30.1}
\expandafter\def\csname resultvalue@story.pattern.VisBrowse.sft.text_crop_search\endcsname{20.5}
\expandafter\def\csname resultvalue@story.pattern.VisBrowse.sft.reverse_crop\endcsname{0.6}
\expandafter\def\csname resultvalue@story.pattern.VisBrowse.sft.crop_reverse\endcsname{3.6}
\expandafter\def\csname resultvalue@story.pattern.VisBrowse.sft.process_reverse\endcsname{3.0}
\expandafter\def\csname resultvalue@story.pattern.VisBrowse.sft.crop_refine\endcsname{1.8}
\expandafter\def\csname resultvalue@story.pattern.VisBrowse.sft.image_fetch\endcsname{47.6}
\expandafter\def\csname resultvalue@story.pattern.VisBrowse.sft.web_read\endcsname{94.6}
\expandafter\def\csname resultvalue@story.breadth.base.multi_percent\endcsname{17.3}
\expandafter\def\csname resultvalue@story.breadth.sft.multi_percent\endcsname{48.8}
\expandafter\def\csname resultvalue@story.breadth.transition.more_percent\endcsname{59.7}
\expandafter\def\csname resultvalue@story.breadth.transition.same_percent\endcsname{36.4}
\expandafter\def\csname resultvalue@story.breadth.transition.fewer_percent\endcsname{3.9}
\expandafter\def\csname resultvalue@story.pattern.mmbc.base.total_calls\endcsname{28.46}
\expandafter\def\csname resultvalue@story.pattern.mmbc.sft.total_calls\endcsname{45.37}
\expandafter\def\csname resultvalue@story.pattern.mmsearch_plus.base.total_calls\endcsname{8.51}
\expandafter\def\csname resultvalue@story.pattern.mmsearch_plus.sft.total_calls\endcsname{13.86}
\expandafter\def\csname resultvalue@story.pattern.browsecomp_v3.base.total_calls\endcsname{13.14}
\expandafter\def\csname resultvalue@story.pattern.browsecomp_v3.sft.total_calls\endcsname{17.80}
\expandafter\def\csname resultvalue@story.pattern.VisBrowse.base.total_calls\endcsname{9.59}
\expandafter\def\csname resultvalue@story.pattern.VisBrowse.sft.total_calls\endcsname{13.71}
\expandafter\def\csname resultvalue@story.calls.mmbc.base.web_search\endcsname{21.88}
\expandafter\def\csname resultvalue@story.calls.mmbc.sft.web_search\endcsname{23.06}
\expandafter\def\csname resultvalue@story.calls.mmbc.base.web_fetch_and_summary\endcsname{4.99}
\expandafter\def\csname resultvalue@story.calls.mmbc.sft.web_fetch_and_summary\endcsname{13.97}
\expandafter\def\csname resultvalue@story.calls.mmbc.base.image_search\endcsname{0.28}
\expandafter\def\csname resultvalue@story.calls.mmbc.sft.image_search\endcsname{1.40}
\expandafter\def\csname resultvalue@story.calls.mmbc.base.text_image_search\endcsname{1.04}
\expandafter\def\csname resultvalue@story.calls.mmbc.sft.text_image_search\endcsname{2.20}
\expandafter\def\csname resultvalue@story.calls.mmbc.base.image_crop\endcsname{0.26}
\expandafter\def\csname resultvalue@story.calls.mmbc.sft.image_crop\endcsname{4.74}
\expandafter\def\csname resultvalue@story.calls.mmsearch_plus.base.web_search\endcsname{5.70}
\expandafter\def\csname resultvalue@story.calls.mmsearch_plus.sft.web_search\endcsname{7.06}
\expandafter\def\csname resultvalue@story.calls.mmsearch_plus.base.web_fetch_and_summary\endcsname{2.09}
\expandafter\def\csname resultvalue@story.calls.mmsearch_plus.sft.web_fetch_and_summary\endcsname{4.56}
\expandafter\def\csname resultvalue@story.calls.mmsearch_plus.base.image_search\endcsname{0.54}
\expandafter\def\csname resultvalue@story.calls.mmsearch_plus.sft.image_search\endcsname{1.39}
\expandafter\def\csname resultvalue@story.calls.mmsearch_plus.base.text_image_search\endcsname{0.12}
\expandafter\def\csname resultvalue@story.calls.mmsearch_plus.sft.text_image_search\endcsname{0.19}
\expandafter\def\csname resultvalue@story.calls.mmsearch_plus.base.image_crop\endcsname{0.04}
\expandafter\def\csname resultvalue@story.calls.mmsearch_plus.sft.image_crop\endcsname{0.66}
\expandafter\def\csname resultvalue@story.calls.browsecomp_v3.base.web_search\endcsname{8.85}
\expandafter\def\csname resultvalue@story.calls.browsecomp_v3.sft.web_search\endcsname{8.25}
\expandafter\def\csname resultvalue@story.calls.browsecomp_v3.base.web_fetch_and_summary\endcsname{2.94}
\expandafter\def\csname resultvalue@story.calls.browsecomp_v3.sft.web_fetch_and_summary\endcsname{5.19}
\expandafter\def\csname resultvalue@story.calls.browsecomp_v3.base.image_search\endcsname{0.57}
\expandafter\def\csname resultvalue@story.calls.browsecomp_v3.sft.image_search\endcsname{1.62}
\expandafter\def\csname resultvalue@story.calls.browsecomp_v3.base.text_image_search\endcsname{0.49}
\expandafter\def\csname resultvalue@story.calls.browsecomp_v3.sft.text_image_search\endcsname{0.88}
\expandafter\def\csname resultvalue@story.calls.browsecomp_v3.base.image_crop\endcsname{0.29}
\expandafter\def\csname resultvalue@story.calls.browsecomp_v3.sft.image_crop\endcsname{1.86}
\expandafter\def\csname resultvalue@story.calls.VisBrowse.base.web_search\endcsname{6.57}
\expandafter\def\csname resultvalue@story.calls.VisBrowse.sft.web_search\endcsname{5.68}
\expandafter\def\csname resultvalue@story.calls.VisBrowse.base.web_fetch_and_summary\endcsname{1.98}
\expandafter\def\csname resultvalue@story.calls.VisBrowse.sft.web_fetch_and_summary\endcsname{3.64}
\expandafter\def\csname resultvalue@story.calls.VisBrowse.base.image_search\endcsname{0.28}
\expandafter\def\csname resultvalue@story.calls.VisBrowse.sft.image_search\endcsname{0.92}
\expandafter\def\csname resultvalue@story.calls.VisBrowse.base.text_image_search\endcsname{0.60}
\expandafter\def\csname resultvalue@story.calls.VisBrowse.sft.text_image_search\endcsname{1.10}
\expandafter\def\csname resultvalue@story.calls.VisBrowse.base.image_crop\endcsname{0.15}
\expandafter\def\csname resultvalue@story.calls.VisBrowse.sft.image_crop\endcsname{2.37}
\expandafter\def\csname resultvalue@story.breadth.mmbc.base.multi_percent\endcsname{24.7}
\expandafter\def\csname resultvalue@story.breadth.mmbc.sft.multi_percent\endcsname{47.0}
\expandafter\def\csname resultvalue@story.breadth.mmbc.base.median_visual_calls\endcsname{1.0}
\expandafter\def\csname resultvalue@story.breadth.mmbc.sft.median_visual_calls\endcsname{3.0}
\expandafter\def\csname resultvalue@story.breadth.mmbc.base.p90_visual_calls\endcsname{4.0}
\expandafter\def\csname resultvalue@story.breadth.mmbc.sft.p90_visual_calls\endcsname{22.0}
\expandafter\def\csname resultvalue@story.breadth.mmbc.base.top_decile_call_share\endcsname{46.5}
\expandafter\def\csname resultvalue@story.breadth.mmbc.sft.top_decile_call_share\endcsname{55.9}
\expandafter\def\csname resultvalue@story.breadth.mmsearch_plus.base.multi_percent\endcsname{6.5}
\expandafter\def\csname resultvalue@story.breadth.mmsearch_plus.sft.multi_percent\endcsname{25.0}
\expandafter\def\csname resultvalue@story.breadth.mmsearch_plus.base.median_visual_calls\endcsname{1.0}
\expandafter\def\csname resultvalue@story.breadth.mmsearch_plus.sft.median_visual_calls\endcsname{1.0}
\expandafter\def\csname resultvalue@story.breadth.mmsearch_plus.base.p90_visual_calls\endcsname{2.0}
\expandafter\def\csname resultvalue@story.breadth.mmsearch_plus.sft.p90_visual_calls\endcsname{5.0}
\expandafter\def\csname resultvalue@story.breadth.mmsearch_plus.base.top_decile_call_share\endcsname{33.9}
\expandafter\def\csname resultvalue@story.breadth.mmsearch_plus.sft.top_decile_call_share\endcsname{42.0}
\expandafter\def\csname resultvalue@story.breadth.browsecomp_v3.base.multi_percent\endcsname{19.3}
\expandafter\def\csname resultvalue@story.breadth.browsecomp_v3.sft.multi_percent\endcsname{51.7}
\expandafter\def\csname resultvalue@story.breadth.browsecomp_v3.base.median_visual_calls\endcsname{1.0}
\expandafter\def\csname resultvalue@story.breadth.browsecomp_v3.sft.median_visual_calls\endcsname{2.0}
\expandafter\def\csname resultvalue@story.breadth.browsecomp_v3.base.p90_visual_calls\endcsname{3.0}
\expandafter\def\csname resultvalue@story.breadth.browsecomp_v3.sft.p90_visual_calls\endcsname{11.2}
\expandafter\def\csname resultvalue@story.breadth.browsecomp_v3.base.top_decile_call_share\endcsname{39.7}
\expandafter\def\csname resultvalue@story.breadth.browsecomp_v3.sft.top_decile_call_share\endcsname{44.8}
\expandafter\def\csname resultvalue@story.breadth.VisBrowse.base.multi_percent\endcsname{18.7}
\expandafter\def\csname resultvalue@story.breadth.VisBrowse.sft.multi_percent\endcsname{71.7}
\expandafter\def\csname resultvalue@story.breadth.VisBrowse.base.median_visual_calls\endcsname{1.0}
\expandafter\def\csname resultvalue@story.breadth.VisBrowse.sft.median_visual_calls\endcsname{2.0}
\expandafter\def\csname resultvalue@story.breadth.VisBrowse.base.p90_visual_calls\endcsname{2.0}
\expandafter\def\csname resultvalue@story.breadth.VisBrowse.sft.p90_visual_calls\endcsname{11.5}
\expandafter\def\csname resultvalue@story.breadth.VisBrowse.base.top_decile_call_share\endcsname{30.2}
\expandafter\def\csname resultvalue@story.breadth.VisBrowse.sft.top_decile_call_share\endcsname{36.2}

%% file: sections/01_introduction.tex
\section{Introduction}
\label{sec:introduction}

Multimodal deep search addresses complex information needs through iterative
retrieval and reasoning over visual and textual sources~\citep{geng2025webwatcher,huang2026visiondeepresearch,liu2026pointsseeker}.
Answering such queries requires agents to connect visual observations with
facts dispersed across sources and reason about their relationships, often
bringing together evidence for interdependent subquestions to support a final
answer~\citep{zhang2026vsearcher,zhang2026visualseeker,ning2026mcsearch}.

Existing work develops these capabilities through post-training on synthetic
search tasks, which provide scalable supervision with control over the evidence
and reasoning behind a solution~\citep{zhou2025selfchallenging,chen2026dive}.
Recent methods organize collected facts into linked entity paths, reasoning
graphs, or exploration chains~\citep{chu2026redsearcher,yao2026mmdeepresearch,jiao2026searcheyes}.
Within these structures, constraints govern reasoning depth and how facts are
combined across sources and modalities, while visual grounding, leakage controls, and
solver-based filtering promote answerability and substantive tool use~\citep{chen2026opensearchvl,deng2026fort}.

\begin{figure*}[t]
  \centering
  \includegraphics[width=\linewidth]{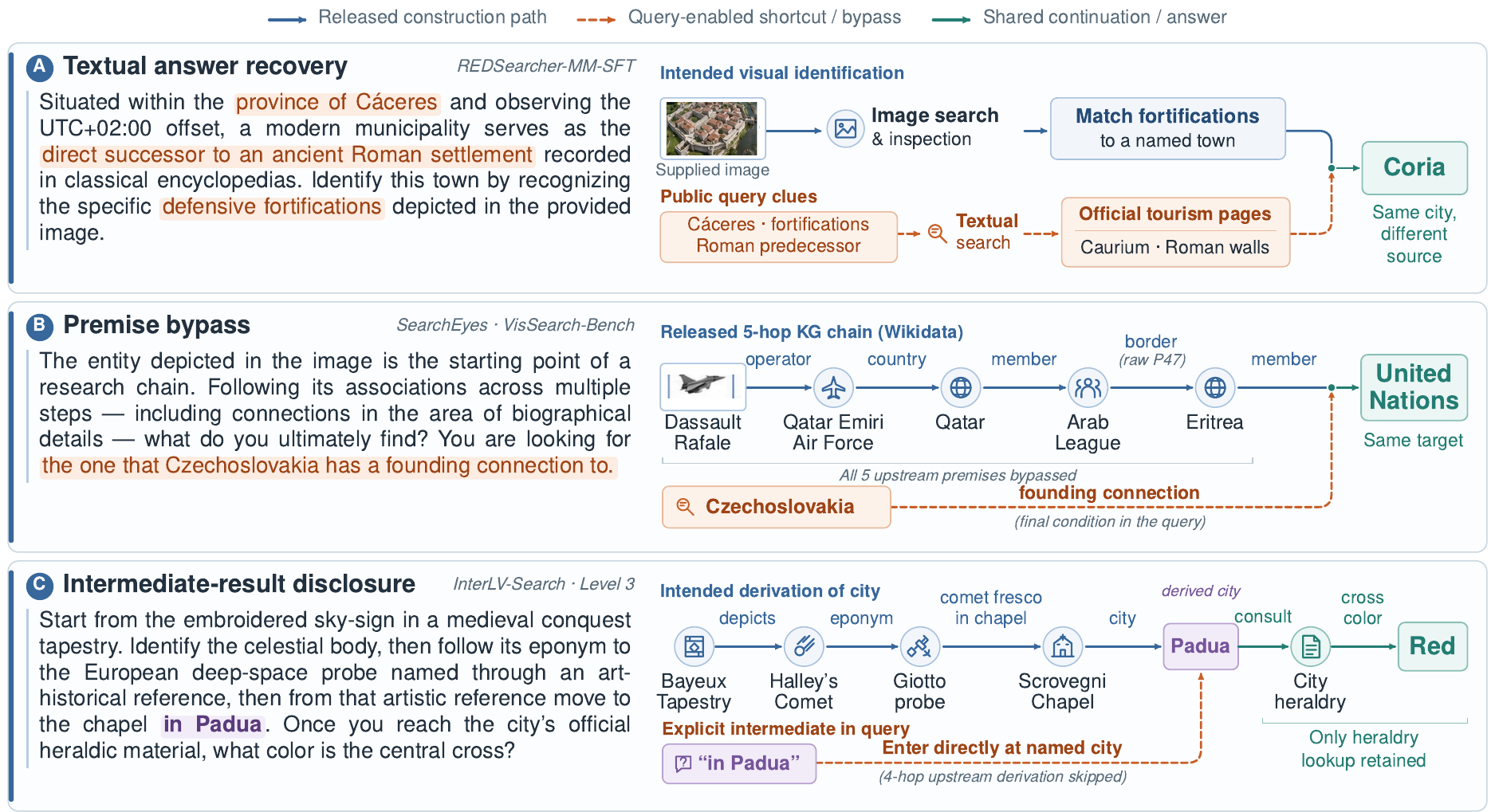}
  \caption{Three manifestations of the sufficiency-necessity gap in released tasks.
  (A) Textual clues recover a visually grounded answer in REDSearcher-MM-SFT~\citep{chu2026redsearcher}.
  (B) An independent clue bypasses upstream premises in SearchEyes VisSearch-Bench~\citep{jiao2026searcheyes}.
  (C) An explicitly named intermediate answer shortcuts the derivation in InterLV-Search~\citep{hou2026interlv}.}
  \label{fig:failure-cases}
\end{figure*}

However, even with these safeguards, evidence sufficient to construct an
answerable query may not be necessary to solve it. Alternative sources and clues in the query can
bypass the intended derivation, as illustrated in Figure~\ref{fig:failure-cases}:
a visually grounded fact may also be available in text, redundant descriptions
can make an upstream premise unnecessary, and a disclosed intermediate answer
can remove the need to derive it. We call this mismatch between constructive
sufficiency and solution-side necessity the \emph{sufficiency-necessity gap}.
Such valid alternatives can enter training through correct teacher trajectories,
yielding supervision that misses the intended capabilities.

To address this gap, we introduce \textbf{EvidenceWeave}, a task synthesis
framework that builds queries from qualified evidence relations by grounding
evidence qualification, dependency composition, and query formulation directly
in assessed conditional information requirements across stages. Rather than assuming that collected evidence remains required, atomic QAs begin with sufficient, nonredundant
conditions and are assessed for source support, premise dependence, and
alternative access before their answers become premises for further questions.
This composition allows a visual finding to determine what evidence to retrieve
or interpret next. Because revealing that finding in the query would bypass its
derivation, formulation replaces intermediate values with their defining
relations, preserving the dependencies that connect evidence acquisition to the
final information need.

Extensive experiments show that EvidenceWeave queries are less readily answered
without search than the public queries evaluated, depend on online visual
access rather than textual retrieval alone, and remain challenging for the
base model even with tools. A stronger teacher nevertheless produces correct
solutions involving visual evidence acquisition and use, so the retained queries
offer successful demonstrations of the capabilities they target. Post-training
Qwen3.5-27B on these trajectories improves performance across five core
benchmarks, outperforms public-query alternatives under the same backbone and
teacher using fewer training tokens, and leads the model to more often use
acquired images in subsequent inspection and search. These gains in both
accuracy and evidence use support our approach to narrowing the
sufficiency-necessity gap, linking task construction to the capabilities
exercised in solving.

We make three contributions:
\begin{itemize}
  \item We formulate the sufficiency-necessity gap in multimodal search task
  synthesis and identify three mechanisms through which tasks can lose intended
  requirements: alternative access, premise bypass, and intermediate-result
  disclosure.
  \item We introduce EvidenceWeave, a task synthesis framework that qualifies atomic
  relations under their premises and carries the resulting access and dependency
  requirements into composed queries without exposing intermediate answers.
  \item We demonstrate the value of the resulting supervision through online
  visual-access dependence, visual evidence use in teacher solutions, and
  same-backbone gains in search accuracy and solving behavior after post-training.
\end{itemize}

%% file: sections/02_related_work.tex
\section{Related Work}
\label{sec:related-work}

\paragraph{Multimodal information seeking.}
A central question in multimodal information seeking is how visual evidence
contributes to successful search. Knowledge-intensive visual question
answering connects visual content to external facts from structured resources
or the web~\citep{wang2018fvqa,jiang2024mmsearch}.
Learned search policies extend this setting to iterative retrieval, developing
selective tool use and sustained interaction through supervised trajectories
and reinforcement learning~\citep{wu2025mmsearchr1,huang2026visiondeepresearch,zhang2026vsearcher}.
Yet interaction length describes search effort without identifying the
contribution of each modality. Benchmarks centered on visual webpage content
and interleaved retrieval assess how agents interpret acquired evidence
and use those observations to guide subsequent search~\citep{zhang2026visbrowse,hou2026interlv}.
Together, these directions make the role of visual evidence central to
multimodal search evaluation: a correct answer alone does not establish
whether visual interpretation was needed to obtain it.

\paragraph{Synthetic data for agent learning.}
Synthetic tasks for agents provide supervision for evidence acquisition and
tool use in interactive environments. Tasks derived from tool
executions ground answers in observed outcomes and support executable
verification~\citep{zhou2025selfchallenging,chen2026dive}. For deep search,
graph-based methods organize linked facts, visual--textual relations, and
dispersed evidence to control reasoning depth and task
structure~\citep{chu2026redsearcher,yao2026mmdeepresearch,jiao2026searcheyes}.
Verification and shortcut controls complement these structural designs.
MTA-Agent~\citep{peng2026mtaagent} checks bridge-entity dependence and direct-search
leakage when extending multi-hop questions. FORT-Searcher~\citep{deng2026fort}
analyzes identifying routes that reduce search cost and uses shortcut-resistant
task construction to sustain long-horizon acquisition. OpenSearch-VL~\citep{chen2026opensearchvl}
combines visual grounding, intermediate-entity concealment with unique reference,
and solver-based filtering. These approaches regulate the factual support,
identifying clues, and search difficulty of synthetic supervision.

\paragraph{Bias and robustness in visual question answering.}
The distinction between answer accuracy and visual reasoning is a longstanding
concern in studies of shortcut learning~\citep{geirhos2020shortcut}.
Diagnostic datasets vary answer priors between training and evaluation to
expose reliance on question--answer correlations~\citep{agrawal2018vqacp}.
Question-only debiasing addresses this reliance during learning by reducing
the influence of language-biased examples~\citep{cadene2019rubi}.
These approaches target predictive regularities in the training distribution.
External retrieval also allows a solver to obtain the relevant fact directly
from text. Access comparisons in multimodal search show that textual clues
and retrieval can resolve questions designed for visual search~\citep{zeng2026vdrbench}.
A solution obtained through textual retrieval can thus be factually grounded
even when it bypasses online visual inspection. Evaluating visual dependence requires examining the
information recoverable through alternative sources as well as the
correlations learned from training data.

%% file: sections/03_problem_formulation.tex
\section{Problem Formulation}
\label{sec:problem}

A multimodal search task $T=(q,a,\Omega)$ consists of a public query $q$
together with any supplied media, a reference answer $a$, and a tool environment $\Omega$.
We distinguish three nested access levels $\lambda_0\prec\lambda_t\prec\lambda_m$:
$\lambda_0$ permits only public input and parametric knowledge, $\lambda_t$ adds
textual search and webpage browsing, and $\lambda_m$ adds online visual retrieval
and inspection, with supplied media remaining available throughout. Direct QAs
are resolved at $\lambda_0$ without external retrieval.

Construction evidence forms a finite graph $\mathcal G=(V,E)$. Object vertices
$V_{\mathrm o}$ represent entities, contextual values, and visual records
pairing visual items with their source context. Fact vertices $V_{\mathrm r}=V\setminus V_{\mathrm o}$
record predicates and source support, with role-labelled edges $\{u,r\}\in E$
linking facts to objects. Each fact yields atomic question--answer pairs
$(q_i,a_i)$ by choosing given
and target objects. For $i$ in the finite QA index set $\mathcal J$, inputs
$U_i\subseteq V_{\mathrm o}$ and target $v_i\in V_{\mathrm o}\setminus U_i$
are linked to the supporting fact $r_i$. The answer $a_i=\operatorname{val}(v_i)$ is a
contextual name, value, or visual content. Composition follows object identity,
not matching answer values, so identical names do not merge distinct entities.

Identifying conditions $C_i$, supplied or determined by the inputs, specify
the target relation and answer scope. Together with supporting source evidence
$\varepsilon_i$, the premises $I_i=C_i\cup\{(u,\operatorname{val}(u)):u\in U_i\}$
must satisfy $I_i\cup\{q_i,\varepsilon_i\}\vdash_{\lambda_i}a_i$, where
$\vdash_\lambda$ denotes answer resolution at access level $\lambda$ and
$\lambda_i$ is the level assigned to QA $i$. This relation establishes
answerability given the stipulated premises and source evidence, but does not
by itself guarantee that $\lambda_i$ or every premise in $I_i$ is necessary.

A selection $L\subseteq\mathcal J$ induces the dependency graph $D_L=(L,E_L)$,
where $(j,i)\in E_L$ exactly when $v_j\in U_i$: one answer supplies another QA's
input. An acyclic selection with supplied or derived inputs and one terminal
$i^\star$ yields $a=a_{i^\star}$. Query formulation $q=\rho(L,C)$ expresses
this information need under public conditions $C$, including supplied media.
Preserving the selected relations gives \emph{constructive sufficiency}:
a supported route from $C$ to the answer.

Within a composed task, access requirements govern how supporting facts must be
retrieved, while dependency requirements govern which upstream answers are
needed to locate or interpret later evidence. Alternative textual sources,
redundant clues, or disclosed intermediate answers can make either requirement
avoidable, producing the \emph{sufficiency-necessity gap}. Distinct valid
sources and tool trajectories remain admissible whenever they still exercise
these underlying requirements.

%% file: sections/04_method.tex
\section{EvidenceWeave}
\label{sec:method}

\begin{figure}[t]
  \centering
  \includegraphics[width=\textwidth]{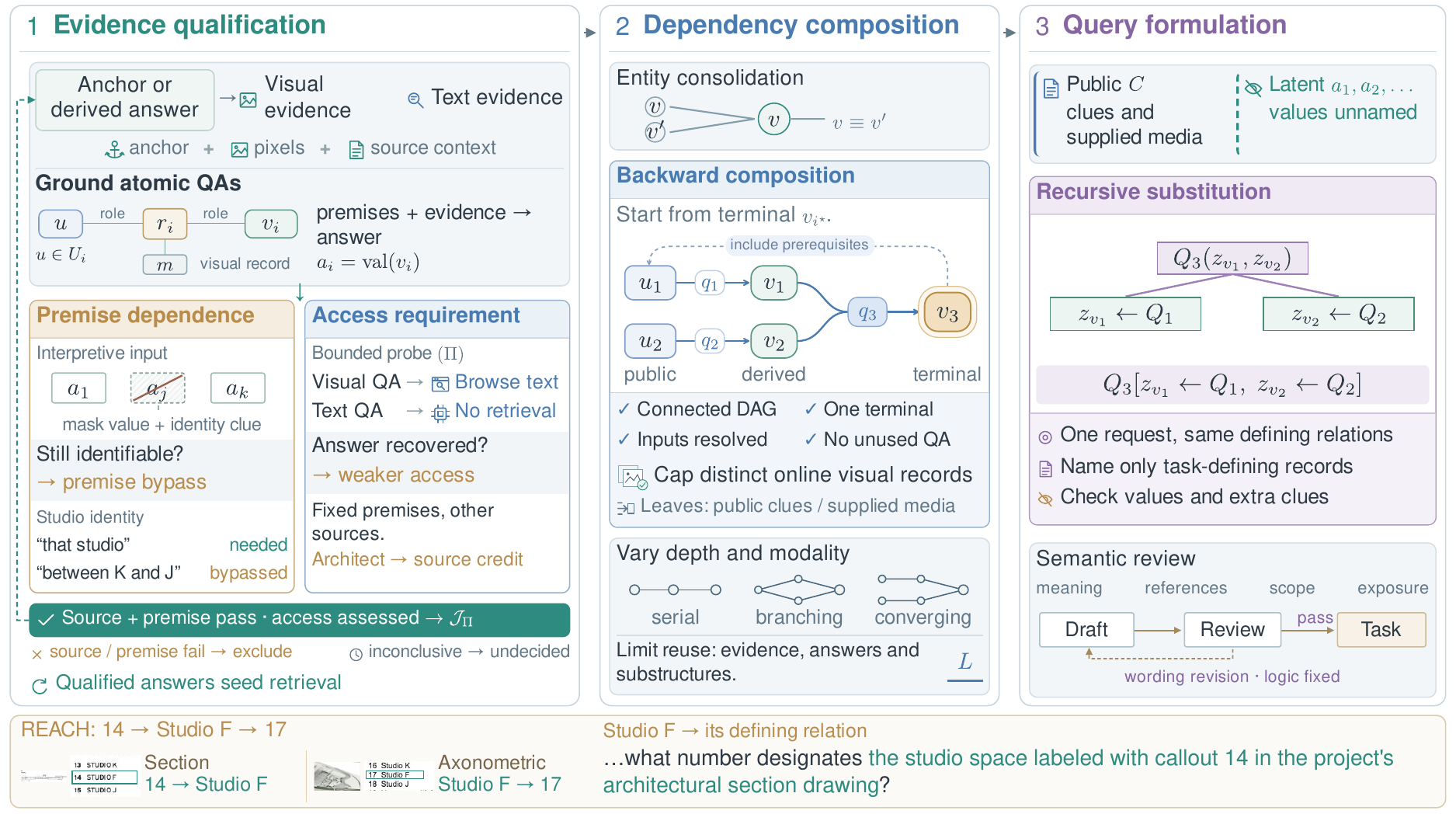}
  \caption{EvidenceWeave qualifies atomic relations and composes dependencies into
  queries with implicit intermediate values. The example links two
  drawings through an unnamed studio.}
  \label{fig:method}
\end{figure}

EvidenceWeave models task construction around the information requirements of
solving a query. While evidence checking, multi-hop composition, and
intermediate-answer concealment are shared concerns in synthetic QA construction,
EvidenceWeave derives criteria for all three from assessed conditional
answerability: qualification evaluates source support, premise dependence, and
evidence access separately; composition uses these assessments to determine
admissible dependencies and online versus supplied media availability; and query
formulation replaces intermediate answers with their qualified defining relations
(Figure~\ref{fig:method}).

\subsection{Evidence qualification}
\label{sec:evidence-construction}

\paragraph{Anchored evidence relations.}
Retrieval is guided by an \emph{anchor}, which is either an initial entity or a previously qualified answer.
A multimodal model interprets each visual record using the anchor and source
context to identify objects, while pixels must support the decisive relation.
Extracted objects and facts enter the evidence graph. Construction seeks sufficient,
nonredundant conditions to locate evidence and uniquely determine an answer at
the intended granularity, excluding irrelevant inputs and descriptions that
independently reveal an input or answer.

\paragraph{Conditional answerability.}
Premise checks vary supplied information, whereas access checks vary how evidence can
be obtained. For an input $u\in U_i$ used to interpret a source, $I_i^{-u}$
removes its value binding and $q_i^{-u}$ its identifying phrase. With the target,
source, and other descriptions fixed, the intended dependence is
\begin{equation}
  I_i^{-u}\cup\{q_i^{-u},\varepsilon_i\}
  \not\vdash_{\lambda_i} a_i.
  \label{eq:premise-irredundancy}
\end{equation}
Model-assisted review checks source support and whether remaining or equivalent
clues bypass the removed premise. Inputs used to locate evidence instead receive
contextual review: supplying the source cannot test their necessity for retrieval,
since the locating step has already been completed.

The review and access checks follow a common protocol $\Pi$ specifying the models,
access conditions, budgets, and answer adjudication. Unlike bridge-entity checks
that treat predecessor dependence and final-answer searchability together~\citep{peng2026mtaagent},
access probes isolate the need for the target source by retaining premise values
while withholding the nonpublic source itself: visual QAs permit textual search
and browsing beyond the original page ($\lambda_t$), whereas textual QAs permit
only public input and model knowledge ($\lambda_0$).

Because an equivalent answer under a weaker-access probe can reflect either
source-supported recovery or an unsupported guess, probes record supporting
evidence alongside answer matches. After affirmative source and premise reviews,
a completed non-match retains the proposed access level $\lambda_i$, whereas a
supported match reassigns the QA to the weaker level for composition, and
inconclusive judgments are not promoted to stronger requirements. Finite probes
bound detectable shortcuts under $\Pi$ rather than certifying universal necessity.

\paragraph{Conditional evidence availability.}
Unlike reading-comprehension composition with supporting passages supplied~\citep{trivedi2022musique},
$\mathcal J_\Pi$ governs both exploration and how visual evidence enters a task:
only answers from qualified QAs seed further retrieval, and a visual record becomes
eligible for online acquisition once its identifying premises are public or derivable
through $\mathcal J_\Pi$; otherwise, it can enter a task only as supplied media.
Its role can update as further relations
qualify, provided access never depends on an answer obtainable only from that record.

\subsection{Dependency composition}
\label{sec:incremental-composition}

Using predecessor answers as premises is an established principle of multi-hop
QA construction~\citep{trivedi2022musique}.
Composition works backward from a terminal QA, consolidating coreferent objects
and sharing one producer across branches until all inputs reach public conditions
or supplied media, so a visual finding can identify the subject of a later
text-retrieval question.

Let $F\subseteq V_{\mathrm o}$ contain objects explicitly supplied under $C$,
including input visual records whose depicted facts still require interpretation.
A selection $L\subseteq\mathcal J_\Pi$ forms an acyclic $D_L$ with one terminal
QA; each nonpublic input has one selected producer, other inputs belong to $F$,
and derived objects lack public value bindings, placing every QA on a supported
path to the answer from $C$ or preceding QAs. Within fixed search budgets,
selection caps distinct online visual records, limits evidence and answer reuse,
and ranks feasible completions by depth, visual-record count, modality transitions,
and branching topology
(Algorithm~\ref{alg:dependency-completion}; Appendix~\ref{app:composition-properties}).

\subsection{Query formulation}
\label{sec:public-projection}

Query formulation replaces intermediate values with defining relations.
For $i\in L$, $Q_i$ describes the answer sought by $q_i$, using public inputs
from $C$ and variables $z_u$ for other inputs $u\in U_i\setminus F$.
Substituting descriptions from predecessors $p_L(i)=\{j\in L:(j,i)\in E_L\}$
gives the expanded description $R_L(i)$ and terminal description $Z_L$:
\begin{equation}
  R_L(i)=Q_i\bigl[z_{v_j}\leftarrow R_L(j)\bigr]_{j\in p_L(i)},
  \qquad Z_L=R_L(i^\star),
  \label{eq:recursive-realization}
\end{equation}
with $R_L(i)=Q_i$ when $p_L(i)$ is empty. Unique producers and acyclicity
make substitution well-defined and terminating, including for branching
dependencies. The writer renders this structure as $q=\rho(L,C)$, preserving
defining relations while masking intermediate values.

In the example, ``What number denotes
Studio~F in the axonometric?'' becomes ``In the axonometric, what number
denotes the studio identified by callout 14 in the section drawing?'' The defining
relation replaces the studio identity without changing the requested number.

To preserve these dependencies in the final wording, source descriptions must
identify the intended record without revealing intermediate answers or providing
side clues that bypass their defining relations, unlike entity-concealment rules
that require only name-free unique reference~\citep{chen2026opensearchvl}. A final semantic review checks this
balance alongside reference clarity and answer scope, revising the wording while
holding evidence and task logic fixed and rejecting unresolved record ambiguity.
Because atomic probes receive premise values that the complete task leaves
implicit, direct-answer and text-search probes are also applied to the completed
query to check whether composition or wording makes those premises avoidable
(Appendix~\ref{app:method-details}).

\subsection{Analysis of task construction}
\label{sec:construction-analysis}

\begin{figure}[t]
  \centering
  \begin{subfigure}[t]{.333\linewidth}
    \includegraphics[width=\linewidth]{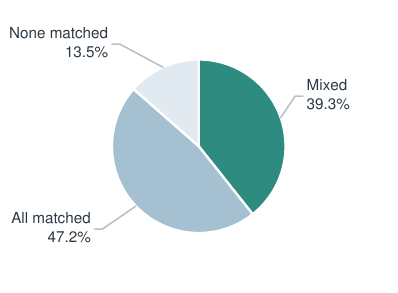}
    \caption{Recovery within QA groups.}\label{fig:atomic-access}
  \end{subfigure}\hfill
  \begin{subfigure}[t]{.352\linewidth}
    \includegraphics[width=\linewidth]{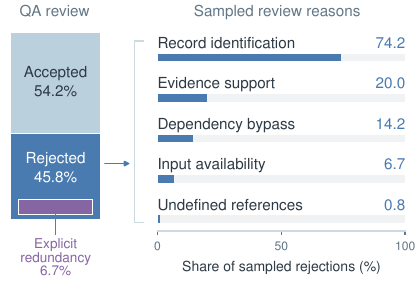}
    \caption{Review decisions and concerns.}\label{fig:review-findings}
  \end{subfigure}\hfill
  \begin{subfigure}[t]{.302\linewidth}
    \includegraphics[width=\linewidth]{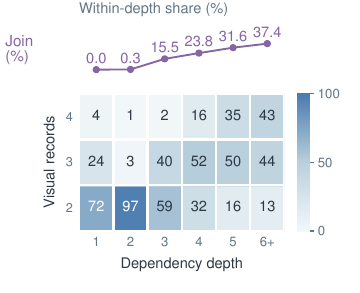}
    \caption{Composed task structure.}\label{fig:dependency-structure}
  \end{subfigure}
  \caption{Task construction diagnostics. (a) Textual recovery in QA groups with shared
  context and premises, retaining supplied media. (b) Source-and-premise reviews
  and overlapping rejection concerns. (c) Visual-record distributions and
  multi-premise join rates within each dependency depth.}
  \label{fig:construction-records}
\end{figure}

We apply EvidenceWeave to construct approximately 10,000 queries and analyze
the evidence qualification and dependency composition recorded during synthesis.
Figure~\ref{fig:construction-records} summarizes how these stages address the gap
between source support and solving requirements. Even within one visual context,
facts differ in their accessibility: in Figure~\ref{fig:atomic-access},
\ResultValue{construction.mixed}\% of groups sharing visual context and premises
contain both matched and non-matched answers under textual access. This variation
supports checking access per conditional QA rather than assigning one level to
the record.

Those checks also depend on premises that identify the intended evidence.
As Figure~\ref{fig:review-findings} shows, sampled model-review concerns
involve record identification more often than evidence support, at
\ResultValue{construction.identification}\% versus
\ResultValue{construction.support}\%. Photographs of the same event can yield
different answers, so a well-defined task needs premises that distinguish
records without revealing upstream results.

Composition then connects qualified visual findings to further information
needs. Figure~\ref{fig:dependency-structure} shows that deeper tasks combine
serial and converging dependencies. Across tasks, visual QA outputs supply downstream premises in
\ResultValue{construction.visual_outputs_used}\% of occurrences, and
\ResultValue{construction.visual_to_other}\% of edges leaving visual QAs lead
to textual-retrieval or direct QAs. Visual findings thus support later retrieval
and inference as well as final answers. Together, these observations support
our response to the sufficiency-necessity gap: qualifying access and premise
requirements, then carrying them into task dependencies.

%% file: sections/06_experiments.tex
\section{Experiments}
\label{sec:experiments}

We evaluate whether the capabilities targeted during construction appear in
completed queries, teacher supervision, and post-training. The experiments
examine shortcut resistance, evidence use in teacher solutions, and subsequent
changes in model performance and behavior.

\subsection{Experimental setup}
\label{sec:experimental-setup}

\paragraph{Query assessment.}
Using our training backbone Qwen3.5-27B~\citep{qwen2026qwen35}, we screen out
queries answerable without search and assess the remainder's difficulty. We make
\ResultValue{protocol.direct_samples} no-tool attempts retaining supplied media,
discarding any query answered correctly at least once, and run
\ResultValue{protocol.react_samples} full-tool ReAct attempts on the rest, where
fewer successes indicate higher difficulty.

\paragraph{Teacher trajectory synthesis.}
We sample trajectories on retained queries with Qwen3.7-Plus, keeping correct
solutions that invoke visual tools, and apply the same procedure to
REDSearcher-MM~\citep{chu2026redsearcher}, OpenSearch-VL~\citep{chen2026opensearchvl},
and Vision-DeepResearch~\citep{huang2026visiondeepresearch} to compare teacher
evidence use across query sources.

\paragraph{Model training.}
Using approximately \ResultValue{training.candidate_k}K filtered trajectories
generated exclusively from our synthesis pipeline, we perform supervised
fine-tuning (SFT) of Qwen3.5-27B to obtain EvidenceWeave-27B; full training
configurations appear in Appendix~\ref{app:model-training}.

\paragraph{Evaluation.}
We evaluate long-horizon multimodal search on
MM-BrowseComp~\citep{li2025mmbrowsecomp}, MMSearch-Plus~\citep{tao2025mmsearchplus},
BrowseComp-$V^3$~\citep{zhang2026browsecompv3}, VisBrowse~\citep{zhang2026visbrowse},
and BrowseComp-VL~\citep{geng2025webwatcher}, alongside factual search on
MMSearch~\citep{jiang2024mmsearch}, SimpleVQA~\citep{cheng2025simplevqa},
LiveVQA~\citep{fu2025livevqa}, and FVQA~\citep{wang2018fvqa}. Models use
\ResultValue{protocol.evaluation_samples} samples per task under identical tools,
step ceilings, and DeepSeek answer adjudication; realized steps reflect
model stopping and tool decisions rather than a larger budget.

\paragraph{Data preparation cost.}
Construction through teacher synthesis cost approximately US\$34,000 for slightly
over 10,000 queries and 19,000 trajectories, or US\$3.2 per query and US\$1.8 per
trajectory from the same expenditure before training and evaluation.
Table~\ref{tab:cost-breakdown} in Appendix~\ref{app:construction-cost} breaks down
this budget, led by media screening and textual-access probes ahead of QA
extraction, verification, and teacher rollouts. Because full US\$34,000 rebuilds per
component are prohibitive, we assess components via query-level controls and a
reduced-scale training ablation while comparing public query sources at full scale.

\subsection{Query quality and teacher supervision}
\label{sec:task-solvability}
\label{sec:teacher-supervision}
\label{sec:query-quality}

\begin{figure}[t]
  \centering
  \begin{subfigure}[t]{.49\linewidth}
    \includegraphics[width=\linewidth]{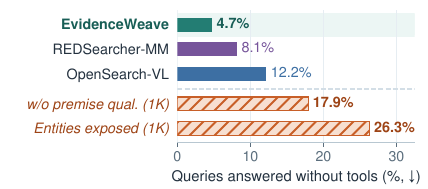}
    \caption{Direct-answer recovery.}\label{fig:query-direct-recovery}
  \end{subfigure}\hfill
  \begin{subfigure}[t]{.49\linewidth}
    \includegraphics[width=\linewidth]{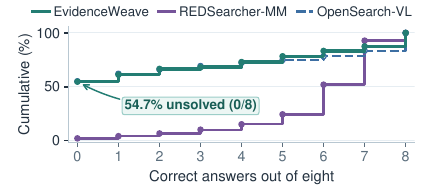}
    \caption{ReAct success after filtering.}\label{fig:query-react-difficulty}
  \end{subfigure}
  \caption{Assessment with Qwen3.5-27B. (a) Queries solved within four direct attempts,
  with 1K-query controls below the dashed line. (b) Cumulative ReAct score
  distribution after filtering.}
  \label{fig:query-quality}
\end{figure}

\paragraph{Direct-answer resistance and post-screening difficulty.}
A query offers limited search supervision if solvable without acquiring further
evidence. In four no-tool attempts with Qwen3.5-27B using only public input and
model knowledge, only \ResultValue{quality.direct.ours.any_correct_percent}\% of
EvidenceWeave queries are solved directly, below both public sources assessed
(Figure~\ref{fig:query-direct-recovery}). Over half of retained queries then
resist all eight ReAct attempts (Figure~\ref{fig:query-react-difficulty}),
matching OpenSearch-VL in difficulty and exceeding REDSearcher-MM while leaving
substantial room for teacher demonstrations.

\paragraph{Online visual access and construction controls.}
To test whether retained tasks depend on online visual evidence beyond merely
invoking visual tools, we compare eight-attempt solving across the full retained
set with supplied media fixed: textual search and browsing solve 6.2\% at least
once versus 45.3\% with full multimodal tools, a 39.1-point gap confirming
dependence on online visual access. Four-attempt no-tool controls on approximately
1,000-query subsets likewise raise direct-answer bypass to 17.9\% without premise
qualification and 26.3\% with exposed intermediate entities, compared with 4.7\%
on the full dataset. Although measured on unmatched subsets rather
than paired full-scale training runs, these higher rejection rates show that
qualification and masking curb avoidable pre-synthesis query loss
(Appendix~\ref{app:query-assessment}).

\begin{figure}[t]
  \centering
  \includegraphics[width=\linewidth]{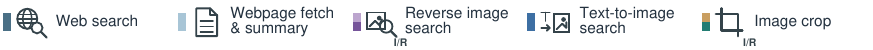}\par
  \begin{subfigure}[t]{.425\linewidth}
    \includegraphics[width=\linewidth]{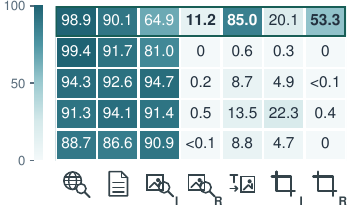}
    \caption{Trajectory coverage (\%).}
    \label{fig:teacher-tool-coverage}
  \end{subfigure}\hfill
  \begin{minipage}[t]{.21\linewidth}
    \includegraphics[width=\linewidth]{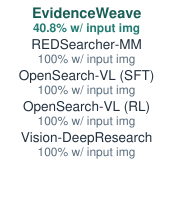}
  \end{minipage}\hfill
  \begin{subfigure}[t]{.35\linewidth}
    \includegraphics[width=\linewidth]{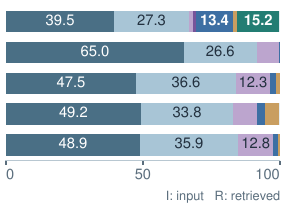}
    \caption{Call composition (\%).}
    \label{fig:teacher-tool-composition}
  \end{subfigure}
  \caption{Teacher tool use on input images I and retrieved images R, with
  supplied-image shares under corpus labels. (a) Trajectory coverage, given
  supplied media for I. (b) Shares of all calls.}
  \label{fig:teacher-tool-use}
\end{figure}

\paragraph{Visual evidence acquisition in teacher solutions.}
On retained queries, Qwen3.7-Plus answers correctly in
\ResultValue{story.teacher.correct_percent}\% of analyzed attempts, and
\ResultValue{story.teacher.visual_given_correct_percent}\% of correct solutions
use visual tools. Whereas virtually all analyzed public queries supply an input
image, \ResultValue{query_inputs.ours.without_input_percent}\% of EvidenceWeave
queries start without supplied media so visual needs arise during search,
explaining the smaller input-image call share in
Figure~\ref{fig:teacher-tool-composition}. Conversely, text-to-image search,
retrieved-image cropping, and reverse search on retrieved images reach much wider
trajectory coverage than on public queries (Figure~\ref{fig:teacher-tool-coverage}),
eliciting online visual acquisition and local inspection.

\subsection{Post-training performance}
\label{sec:main-results}

\begin{table}[t]
  \centering
  \caption{Performance on multimodal deep search and factual search benchmarks
  (\%). Bold marks each group's best score; $^\dagger$ cites published native
  results, and unmarked rows are evaluated here.}
  \label{tab:main-results}
  \scriptsize
  \renewcommand{\arraystretch}{0.96}
  \definecolor{tableMuted}{HTML}{5B6E7D}
  \definecolor{tableHeader}{HTML}{EDF2F5}
  \definecolor{deepWash}{HTML}{EEF4F8}
  \definecolor{factualWash}{HTML}{F4EFF9}
  \definecolor{tableOurs}{HTML}{76549A}
  \sbox0{\scriptsize\setlength{\tabcolsep}{0pt}%
    \begin{tabular}{l*{11}{r}}
      \textbf{Model} & MMBC & MMS+ & BC-$V^3$ & VisB & BC-VL & \textbf{Avg.} & MMS & \shortstack{Simple\\VQA} & \shortstack{Live\\VQA} & FVQA & \textbf{Avg.} \\
      REDSearcher-MM-SFT-30B-A3B$^\dagger$ & \textbf{53.2} & \textbf{59.1} & \textbf{56.3} & \textbf{66.9} & \textbf{57.2} & \textbf{48.2} & \textbf{84.0} & \textbf{83.8} & \textbf{88.8} & \textbf{85.6} & \textbf{85.6} \\
      \textbf{EvidenceWeave-27B} & \textbf{38.4} & \textbf{42.8} & \textbf{41.0} & \textbf{55.6} & 54.4 & \textbf{46.4} & 78.0 & \textbf{75.6} & \textbf{85.7} & \textbf{77.2} & \textbf{79.1} \\
    \end{tabular}}%
  \setlength{\tabcolsep}{\dimexpr(\linewidth-\wd0-0.4pt)/24\relax}%
  \begin{tabular}{l*{5}{r}>{\columncolor{deepWash}}r*{4}{r}>{\columncolor{factualWash}}r}
    \toprule
    \multirow{2}{*}{\textbf{Model}} & \multicolumn{6}{c}{\textbf{Multimodal deep search}} & \multicolumn{5}{c}{\textbf{Factual search}} \\
    \cmidrule(lr){2-7}\cmidrule(lr){8-12}
    & MMBC & MMS+ & BC-$V^3$ & VisB & BC-VL & \textbf{Avg.} & MMS & \shortstack{Simple\\VQA} & \shortstack{Live\\VQA} & FVQA & \textbf{Avg.} \\
    \midrule
    \rowcolor{tableHeader}
    \multicolumn{12}{l}{\textcolor{tableMuted}{\textsc{Larger models and API references}}} \\
    Qwen3.5-397B-A17B & 46.0 & 42.1 & 31.0 & 52.7 & 49.4 & 44.2 & 78.3 & 76.4 & 85.2 & 77.1 & 79.3 \\
    Qwen3.7-Plus & 37.1 & 46.3 & 42.3 & 59.8 & \textbf{55.6} & \textbf{48.2} & 80.7 & 77.7 & 84.6 & 79.7 & 80.7 \\
    Qwen3.8-Max & \textbf{53.2} & \textbf{59.1} & \textbf{56.3} & \textbf{66.9} & \textcolor{tableMuted}{--} & \textcolor{tableMuted}{--} & \textbf{84.0} & \textbf{83.8} & \textbf{88.8} & \textbf{85.6} & \textbf{85.6} \\
    \midrule
    \rowcolor{tableHeader}
    \multicolumn{12}{l}{\textcolor{tableMuted}{\textsc{Post-trained search agents and base reference (27--32B)}}} \\
    WebWatcher-32B$^\dagger$ & \textcolor{tableMuted}{--} & \textcolor{tableMuted}{--} & \textcolor{tableMuted}{--} & \textcolor{tableMuted}{--} & 27.0 & \textcolor{tableMuted}{--} & 55.3 & 59.0 & 58.7 & \textcolor{tableMuted}{--} & \textcolor{tableMuted}{--} \\
    SenseNova-MARS-32B$^\dagger$ & \textcolor{tableMuted}{--} & \textcolor{tableMuted}{--} & \textcolor{tableMuted}{--} & \textcolor{tableMuted}{--} & \textcolor{tableMuted}{--} & \textcolor{tableMuted}{--} & 74.3 & 74.1 & 60.8 & 72.6 & 70.5 \\
    Vision-DeepResearch-30B-A3B$^\dagger$ & \textcolor{tableMuted}{--} & 28.5 & \textcolor{tableMuted}{--} & \textcolor{tableMuted}{--} & 53.7 & \textcolor{tableMuted}{--} & 69.6 & \textcolor{tableMuted}{--} & 77.6 & 74.2 & \textcolor{tableMuted}{--} \\
    OpenSearch-VL-30B-A3B$^\dagger$ & \textcolor{tableMuted}{--} & \textcolor{tableMuted}{--} & \textcolor{tableMuted}{--} & \textcolor{tableMuted}{--} & 41.1 & \textcolor{tableMuted}{--} & 68.7 & 74.9 & 67.4 & 73.2 & 71.1 \\
    REDSearcher-MM-SFT-30B-A3B$^\dagger$ & 25.3 & 20.2 & \textcolor{tableMuted}{--} & \textcolor{tableMuted}{--} & 55.3 & \textcolor{tableMuted}{--} & 70.3 & \textcolor{tableMuted}{--} & 78.5 & \textcolor{tableMuted}{--} & \textcolor{tableMuted}{--} \\
    REDSearcher-MM-RL-30B-A3B$^\dagger$ & 23.5 & 26.6 & \textcolor{tableMuted}{--} & \textcolor{tableMuted}{--} & \textbf{57.2} & \textcolor{tableMuted}{--} & 72.9 & \textcolor{tableMuted}{--} & 79.3 & \textcolor{tableMuted}{--} & \textcolor{tableMuted}{--} \\
    MM-DeepResearch-32B$^\dagger$ & \textcolor{tableMuted}{--} & \textcolor{tableMuted}{--} & \textcolor{tableMuted}{--} & \textcolor{tableMuted}{--} & 43.0 & \textcolor{tableMuted}{--} & 69.0 & 67.6 & 68.0 & 70.1 & 68.7 \\
    MTA-DeepSearch-32B$^\dagger$ & \textcolor{tableMuted}{--} & 31.9 & \textcolor{tableMuted}{--} & \textcolor{tableMuted}{--} & 53.8 & \textcolor{tableMuted}{--} & \textbf{82.4} & \textcolor{tableMuted}{--} & \textcolor{tableMuted}{--} & 76.0 & \textcolor{tableMuted}{--} \\
    LMM-Searcher-30B-A3B$^\dagger$ & 30.1 & 34.8 & \textcolor{tableMuted}{--} & 48.3 & \textcolor{tableMuted}{--} & \textcolor{tableMuted}{--} & 72.3 & \textcolor{tableMuted}{--} & \textcolor{tableMuted}{--} & \textcolor{tableMuted}{--} & \textcolor{tableMuted}{--} \\
    \cmidrule(lr){1-12}
    Qwen3.5-27B & \ResultValue{main.base.mmbc} & \ResultValue{main.base.mmsplus} & \ResultValue{main.base.bcv3} & \ResultValue{main.base.visbrowse} & \ResultValue{main.base.bcvl} & 39.4 & \ResultValue{main.base.mms} & \ResultValue{main.base.simplevqa} & \ResultValue{main.base.livevqa} & \ResultValue{main.base.fvqa} & 78.5 \\
    \rowcolor{tableOurs!12}
    \textbf{EvidenceWeave-27B} & \textbf{\ResultValue{main.sft.mmbc}} & \textbf{\ResultValue{main.sft.mmsplus}} & \textbf{\ResultValue{main.sft.bcv3}} & \textbf{\ResultValue{main.sft.visbrowse}} & \ResultValue{main.sft.bcvl} & \cellcolor{tableOurs!18}\textbf{46.4} & \ResultValue{main.sft.mms} & \textbf{\ResultValue{main.sft.simplevqa}} & \textbf{\ResultValue{main.sft.livevqa}} & \textbf{\ResultValue{main.sft.fvqa}} & \cellcolor{tableOurs!18}\textbf{79.1} \\
    \bottomrule
  \end{tabular}
\end{table}

Across the five core deep-search benchmarks, Table~\ref{tab:main-results} shows
\ResultValue{main.sft.gain_min}--\ResultValue{main.sft.gain_max}-point gains
over Qwen3.5-27B, raising mean accuracy from 39.4\% to 46.4\%, surpassing
Qwen3.5-397B-A17B on four benchmarks and Qwen3.7-Plus on MM-BrowseComp while
keeping factual search stable at 79.1\% versus 78.5\%.

\begin{figure}[t]
\centering
\includegraphics[width=\linewidth]{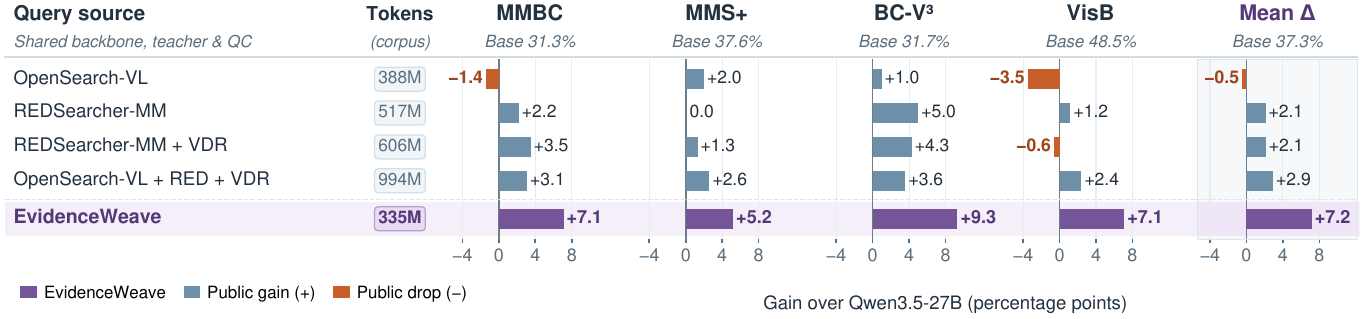}
\caption{Query-source comparison on Qwen3.5-27B showing percentage-point
gains and equal-weight means under shared screening, Qwen3.7-Plus synthesis,
SFT, and evaluation.}
\label{fig:controlled-training}
\end{figure}

\paragraph{Query-source comparison under a shared backbone.}
To isolate query quality from backbone, teacher, and scale confounders, we hold
Qwen3.5-27B screening, Qwen3.7-Plus synthesis, SFT, and evaluation fixed
while varying only the query source across four of the core benchmarks
(Figure~\ref{fig:controlled-training}). EvidenceWeave improves on every suite
with a 7.2-point mean gain from 335M tokens, whereas individual and pooled
public corpora of 388M--994M tokens yield \textminus 0.5 to +2.9 mean points and
OpenSearch-VL declines on MM-BrowseComp and VisBrowse. Corpus volume or teacher
strength alone thus does not explain the gains.

\paragraph{Training evidence for premise qualification.}
Premise qualification targets relations that remain answerable without their
intended predecessor, which otherwise add nominal hops that valid solutions can
skip. To test whether preserving premise dependence strengthens downstream
supervision without incurring a full US\$34,000 pipeline rebuild, we run a
reduced-scale SFT ablation omitting premise qualification while
holding the remaining pipeline fixed (Appendix~\ref{app:training-comparisons}).
Even at this reduced scale, the unqualified variant raises mean accuracy across
the same four core benchmarks by 3.9 points from 37.3\% to 41.2\%, yet still trails
full EvidenceWeave at 44.5\% mean by 1.3--6.3 points across individual suites. Paired with the higher pre-synthesis bypass rate in
Section~\ref{sec:query-quality}, this gap indicates that unfiltered redundant cues
weaken downstream training signal even among retained trajectories.

\subsection{Evidence acquisition and use after training}
\label{sec:behavior-analysis}

\begin{figure}[t]
  \centering
  \includegraphics[width=\linewidth]{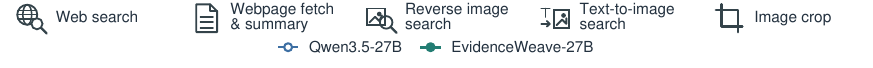}\par
  \begin{subfigure}[t]{.49\linewidth}
    \includegraphics[width=\linewidth]{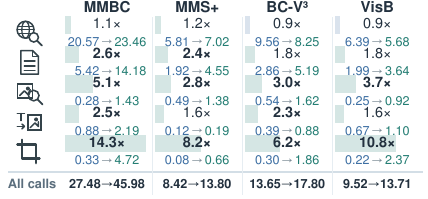}
    \caption{Tool-call means and ratios.}\label{fig:student-allocation}
  \end{subfigure}\hfill
  \begin{subfigure}[t]{.49\linewidth}
    \includegraphics[width=\linewidth]{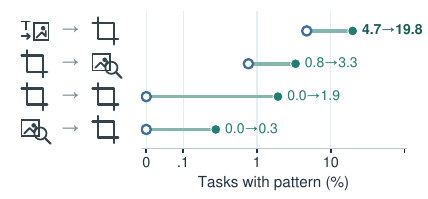}
    \caption{Image reuse across operations.}\label{fig:student-patterns}
  \end{subfigure}

  \begin{subfigure}[t]{.49\linewidth}
    \includegraphics[width=\linewidth]{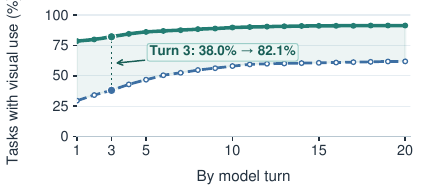}
    \caption{Cumulative visual-tool use.}\label{fig:student-onset}
  \end{subfigure}\hfill
  \begin{subfigure}[t]{.49\linewidth}
    \includegraphics[width=\linewidth]{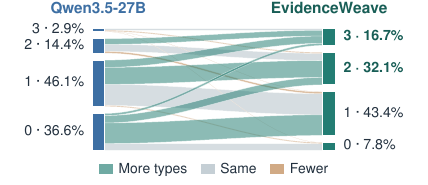}
    \caption{Visual-tool repertoire per task.}\label{fig:student-breadth}
  \end{subfigure}
  \caption{Post-training tool-use shifts across four core benchmarks. (a) Call ratios, base-to-SFT
  means, and \emph{All calls} totals. (b) Image-reuse coverage. (c) Visual-tool
  onset. (d) Visual-tool diversity.}
  \label{fig:two-sft-comparison}
\end{figure}

To examine how post-training shapes evidence acquisition and connection beyond
answer accuracy, we compare search behavior on MM-BrowseComp, MMSearch-Plus,
BrowseComp-$V^3$, and VisBrowse (Figure~\ref{fig:two-sft-comparison}) across tool
allocation, image reuse, visual-tool onset, and tool diversity.

\paragraph{Selective allocation and inference tool-call cost.}
Under the shared tools and step allowances of Section~\ref{sec:experimental-setup},
we first examine how post-training redistributes tool calls and affects per-task
inference cost across single-attempt evaluation rollouts (Figure~\ref{fig:student-allocation}).
Post-training increases total calls on complex deep-search benchmarks while leaving
simpler factual-search budgets nearly unchanged, yet this added expenditure is
highly selective: web text search stays near parity with Qwen3.5-27B, whereas
growth concentrates in image cropping at up to 14.3\texttimes, reverse and
text-to-image retrieval, and webpage inspection. Notably, fine-tuning the same
backbone on public-query corpora incurs comparable total call growth on deep-search
suites yet leaves image cropping below 0.75 calls per task on every benchmark
(Figure~\ref{fig:baseline-tool-use}). Higher inference tool-call cost thus reflects
active visual verification and local inspection rather than indiscriminate search
repetition, and extra calls without qualified visual dependencies do not yield
comparable accuracy gains.

\paragraph{Images connect acquisition, inspection, and further retrieval.}
Acquired images also feed subsequent steps (Figure~\ref{fig:student-patterns}):
text-to-image search followed by cropping its output rises from
\ResultValue{story.pattern.base.text_crop}\% to
\ResultValue{story.pattern.sft.text_crop}\% of tasks, reverse search on a crop
rises from \ResultValue{story.pattern.base.crop_reverse}\% to
\ResultValue{story.pattern.sft.crop_reverse}\%, and successive crops also
increase. Visual operations thus form connected chains in which retrieved images
enable local inspection and inspected regions seed follow-up search.

\paragraph{Visual operations enter the search earlier.}
Figure~\ref{fig:student-onset} tracks the share of tasks with a visual-tool call
by each output turn, equally averaging the four benchmarks over all tasks.
Coverage within the first three turns rises from 38.0\% to 82.1\% after training,
with separation appearing on every benchmark and persisting across later turns,
showing that visual acquisition enters initial search planning before late-stage
calls accumulate.

\paragraph{The repertoire broadens across tasks.}
To test whether visual expansion reflects repeated calls to a single operation or
coordinated multi-tool use, Figure~\ref{fig:student-breadth} tracks distinct visual
tool types per task. Tasks combining at least two visual tool types nearly triple
from 17.3\% to 48.8\% across all four benchmarks, while
tasks invoking no visual tools drop sharply. Repeating one tool cannot expand type diversity, so
higher call volume alone cannot explain this shift; paired with
Figure~\ref{fig:student-patterns}, acquisition, local inspection, and follow-up
visual retrieval become jointly active across more tasks.

Together, these analyses show that accuracy gains accompany earlier, broader, and
more connected visual evidence use, linking the requirements targeted during task
construction to solving behavior without attributing the gains to higher call
counts alone.

%% file: sections/07_conclusion.tex
\section{Conclusion}
\label{sec:conclusion}

Evidence sufficient to construct a multimodal search task need not be necessary
to solve it, allowing valid solutions to bypass the capabilities intended for
training. EvidenceWeave addresses this gap by deriving access, premise, and
query-formulation criteria from assessed conditional answerability while keeping
intermediate answers implicit. The resulting queries depend strongly on online
visual access, elicit multimodal acquisition and inspection in correct teacher
solutions, and outperform public-query alternatives under the same backbone and
teacher using fewer training tokens. Although active visual verification raises
per-task inference tool calls on complex deep-search benchmarks, the accompanying
gains in accuracy and connected evidence reuse show how construction evidence can
be turned into targeted post-training supervision.

%% file: sections/08_statements.tex
\subsection*{AI use statement}

In this work, we used generative AI tools to generate synthetic datasets,
clean and reformat data, implement methods, refine the conceptual framework
and research hypotheses, provide feedback on research methodology and
experimental design, support qualitative analysis of task examples and
agent behavior, and interpret experimental results. We have not used
generative AI tools to formulate mathematical claims, provide critical
ingredients for proving mathematical claims, write proofs, or assist with
translation. None of the required-disclosure categories are designated as
not applicable. Additionally, we used generative AI tools for writing and
editing code, drafting and revising manuscript text, refining the visual
presentation of figures, and checking references. The authors directed the
research and reviewed and revised AI-assisted manuscript and figure content.
We take responsibility for the final content of this work,
including text, claims or artifacts produced with the aid of generative AI.

\subsection*{Ethics statement}

This work studies task synthesis for post-training multimodal search agents.
Task construction and agent execution use publicly available visual and
textual web information, and evaluation uses existing benchmarks. The
resulting tasks may inherit biases from web sources and the models used
for synthesis and assessment. Released artifacts will respect the licenses
and redistribution terms of their sources, with access credentials and
private configuration information excluded from public materials.

\subsection*{Reproducibility statement}

Section~\ref{sec:method} describes the task synthesis framework, with
algorithms and implementation details in Appendix~\ref{app:method-details}.
Section~\ref{sec:experimental-setup} and
Appendix~\ref{app:experiment-details} describe query assessment, teacher
trajectory synthesis, model training, and evaluation. Supplementary evidence
and illustrative cases are provided in
Appendices~\ref{app:construction-records} and~\ref{app:case-studies},
and Appendix~\ref{app:composition-properties} provides the formal analysis.
Our code and data will be publicly released, together with
configuration records and scripts for reproducing the reported tables
and figures.

\subsubsection*{Acknowledgments}

This work was supported by the National Key Research and Development Program of China (No. 2024YFF0908200), the National Natural Science Foundation of China (No. 62572056, 62302040), the Beijing Institute of Technology Research Fund Program for Young Scholars, and the Young Elite Scientists Sponsorship Program of the Beijing High Innovation Plan (No. 20250798).

%% file: sections/a_notation.tex
\section{Notation}
\label{app:notation}

Table~\ref{tab:notation} summarizes the notation used in the main text and
the supplementary method analysis. Object identities and their answer values
are distinguished throughout.

\begin{table}[htbp]
  \centering
  \caption{Notation for tasks, evidence relations, and query composition.}
  \label{tab:notation}
  \footnotesize
  \renewcommand{\arraystretch}{1.12}
  \setlength{\tabcolsep}{5.5pt}
  \begin{tabular}{@{}>{\hspace{4pt}}p{0.27\linewidth}>{\raggedright\arraybackslash}p{0.69\linewidth}@{}}
    \toprule
    \textbf{Symbol} & \textbf{Meaning} \\
    \midrule
    \rowcolor{appHeader}
    \multicolumn{2}{@{}>{\hspace{4pt}}l}{\textcolor{appMuted}{\textsc{Tasks and information requirements}}} \\
    $T=(q,a,\Omega)$ & Public query with any supplied media, reference answer, and tool environment. \\
    $\lambda_0\prec\lambda_t\prec\lambda_m$ & Public input and model knowledge; additional textual retrieval; additional online visual access. \\
    $\vdash_\lambda$ & Resolution of a question under access level $\lambda$. \\
    $\Pi$ & Assessment protocol: models, access conditions, budgets, and answer adjudication. \\
    $\ell_{\mathrm{src}}$, $\ell_{\mathrm{dep}}$, $\ell_{\mathrm{disc}}$ & Indicators of alternative access, premise bypass, and intermediate-result disclosure. \\
    \midrule
    \rowcolor{appHeader}
    \multicolumn{2}{@{}>{\hspace{4pt}}l}{\textcolor{appMuted}{\textsc{Evidence and atomic QAs}}} \\
    $\mathcal G=(V,E)$ & Evidence graph with vertices $V$ and role-labelled edges $E$. \\
    $V_{\mathrm o}$, $V_{\mathrm r}$ & Object vertices and supported fact vertices, respectively. \\
    $i\in\mathcal J$, $(q_i,a_i)$ & Atomic QA index and question--answer pair supported by fact vertex $r_i$. \\
    $U_i$, $v_i$, $\operatorname{val}$ & Input objects, target object, and contextual value/content function; $a_i=\operatorname{val}(v_i)$. \\
    $C_i$, $I_i$ & Identifying conditions and their union with input object--value bindings. \\
    $I_i^{-u}$, $q_i^{-u}$ & Premises and question after withholding input $u$'s value binding and corresponding identifying phrase. \\
    $\varepsilon_i$, $\lambda_i$ & Supporting evidence and assigned access level after assessment. \\
    $w_\Pi(i)$ & Weaker-access probe outcome: match, judged non-match, or inconclusive. \\
    $\mathcal J_\Pi$ & Indices of QAs satisfying grounding, premise, and access assessments. \\
    $K$, $\operatorname{cl}_\Pi(K)$ & Objects with available values and their least closure under qualified QAs whose inputs are all available. \\
    $\mathcal J^v_\Pi(m)$ & Qualified QAs supported by visual record $m$ and assigned access level $\lambda_m$. \\
    $M_{\mathrm{online}}(K)$ & Visual records outside $K$ eligible for online acquisition from its available bindings. \\
    \midrule
    \rowcolor{appHeader}
    \multicolumn{2}{@{}>{\hspace{4pt}}l}{\textcolor{appMuted}{\textsc{Composition and query formulation}}} \\
    $L$, $D_L=(L,E_L)$ & Selected QA indices and their dependency graph; $(j,i)\in E_L$ iff $v_j\in U_i$. \\
    $C$, $F$ & Public conditions, including supplied media, and objects with explicitly supplied values. \\
    $O_L$, $\partial L$ & Derived objects and inputs not produced by the selected QAs. \\
    $M_v(L)$, $v_{\min}$, $v_{\max}$ & Records supporting selected online visual-access QAs, excluding supplied media, and count bounds. \\
    $i^\star$, $a=a_{i^\star}$ & Terminal QA index and complete-task answer. \\
    $Q_i$, $z_u$, $p_L(i)$ & Answer description, unresolved input variable, and immediate predecessor QAs. \\
    $R_L(i)$, $Z_L$ & Recursively expanded description and the terminal description. \\
    $\mathfrak L_\Pi(\mathcal G,F)$ & Structurally feasible QA selections, with $C$ and visual-record bounds held fixed. \\
    $q=\rho(L,C)$ & Query formulation under public conditions $C$, including supplied media. \\
    \bottomrule
  \end{tabular}
\end{table}

%% file: sections/f_limitations.tex
\section{Limitations}
\label{app:limitations}

\paragraph{Scope of finite qualification probes.}
Evidence qualification relies on finite solver probes and model-assisted
review. A failed probe does not prove that alternative access is impossible,
and an answer match can reflect a guess rather than a source-supported
solution. Premise review can miss an identifying clue, while composition and
wording can introduce bypasses that were absent from individual atomic QAs.
EvidenceWeave therefore narrows the sufficiency-necessity gap under the
assessed conditions rather than certifying universal necessity.

\paragraph{Attribution scope and inference cost.}
The empirical attribution of individual construction mechanisms also has bounded
scope. While query-source comparisons hold the Qwen3.5-27B backbone,
Qwen3.7-Plus teacher, and full training pipeline fixed, repeating US\$34,000
data preparation and training for every mechanism is prohibitive: accordingly,
the premise-qualification training ablation uses a reduced training
scale, and the no-tool bypass controls without premise qualification and with
exposed intermediate entities, which reach 17.9\% and 26.3\% bypass rates, are
evaluated on unmatched approximately 1,000-query subsets against the 4.7\%
full-dataset reference.
At inference time, post-training increases mean multimodal tool calls per task
on deep-search benchmarks under shared step ceilings, trading higher tool-call
expenditure for active visual acquisition and inspection. Finally, the behavior
analysis uses one evaluation attempt per model and task, characterizing observed
strategies rather than variance across repeated runs, and does not establish that
increased visual-tool volume alone caused the accuracy gains under changing live
web conditions.

%% file: sections/a_synthesis_details.tex
\section{Task Synthesis Details}
\label{app:method-details}

\subsection{Evidence extraction and object identity}
\label{app:exploration-details}

Records are interpreted with their anchors and source context to extract
atomic QAs. Inputs that do not affect the target and descriptions that bypass
an input are removed during extraction, and equivalent object references are
consolidated only when identity is supported across sources so that a shared
entity can connect facts reliably without spurious merges.

\subsection{Evidence qualification}
\label{app:validation-schedule}

\begin{figure}[htbp]
  \centering
  \includegraphics[width=\linewidth]{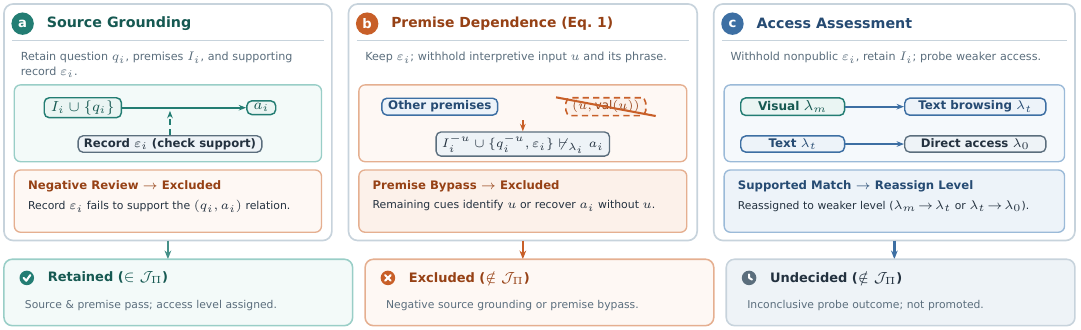}
  \caption{Information interventions used to qualify atomic QAs.
  (a) Source review checks the answer against the supporting record and premises.
  (b) Withholding an interpretive input and its identifying phrase tests premise
  dependence (Equation~\ref{eq:premise-irredundancy}). (c) Weaker-access probes
  test answer recovery while retaining supplied media and model knowledge;
  textual retrieval may use alternative web sources. Locating premises receive
  contextual review rather than input-removal tests.}
  \label{fig:atomic-qualification}
\end{figure}

Figure~\ref{fig:atomic-qualification} summarizes the qualification interventions.
Premise assessment removes an interpretive input and its identifying phrase
while retaining the source and other descriptions
(Equation~\ref{eq:premise-irredundancy}). Locating premises instead receive
contextual review. Access probes retain premise values and supplied media but
withhold the nonpublic source, permitting alternative sources under the tested
access level.

Source and premise reviews yield affirmative, negative, or inconclusive
judgments. Access outcomes are recorded as $w_\Pi(i)\in\{0,1,\bot\}$:
an equivalent answer, a completed non-match, or an unavailable judgment.
Visual QAs are probed under textual retrieval ($\lambda_t$), and textual QAs
under public input and model knowledge ($\lambda_0$).

Negative reviews exclude a relation. After affirmative reviews, a non-match
retains the proposed access level and a supported match assigns the weaker level.
Unavailable or inconclusive outcomes remain undecided without justifying
stronger requirements or entering match/non-match statistics.
Retained QAs form $\mathcal J_\Pi$, and online visual eligibility updates under
the closure in Equations~\ref{eq:qa-closure}--\ref{eq:conditional-evidence}.

\subsection{Dependency composition}
\label{app:dependency-completion}

Algorithm~\ref{alg:dependency-completion} formalizes the backward completion
summarized in Section~\ref{sec:incremental-composition}, expanding a terminal QA
until every input has a selected producer or public binding.

\begin{algorithm}[htbp]
  \caption{Backward completion of a terminal QA}
  \label{alg:dependency-completion}
  \small
  \begin{algorithmic}[1]
    \Require Evidence graph $\mathcal G$, qualified QAs $\mathcal J_\Pi$, public conditions $C$ and bindings $F$
    \Require Terminal index $i^\star$; online visual-record bounds $v_{\min},v_{\max}$
    \Ensure A feasible selection ending at $i^\star$, or \textsc{Failure}
    \Function{Complete}{$L$}
      \State Form $D_L$, $O_L$, and $\partial L$ from the selected QAs
      \If{$D_L\notin\mathsf{DAG}$ \textbf{or} $|O_L|\ne|L|$ \textbf{or} $O_L\cap F\ne\varnothing$}
        \State \Return \textsc{Failure}
      \EndIf
      \If{$\partial L\subseteq F$}
        \If{$L\in\mathfrak L_\Pi(\mathcal G,F)$}
          \State \Return $L$
        \EndIf
        \State \Return \textsc{Failure}
      \EndIf
      \State Choose an unresolved input $u\in\partial L\setminus F$
      \For{each $j\in\mathcal J_\Pi$ with $v_j=u$}
        \State $L'\gets\Call{Complete}{L\cup\{j\}}$
        \If{$L'\ne\textsc{Failure}$}
          \State \Return $L'$
        \EndIf
      \EndFor
      \State \Return \textsc{Failure}
    \EndFunction
    \State \Return $\Call{Complete}{\{i^\star\}}$
  \end{algorithmic}
\end{algorithm}

Each recursive call adds a producer from the finite QA set $\mathcal J_\Pi$.
Cycles and duplicate producers for the same object are rejected, ensuring that
all added branches lead to $i^\star$ and satisfy the feasibility constraints in
Equation~\ref{eq:route-feasibility} (Appendix~\ref{app:composition-properties}).

\subsection{Query formulation}
\label{app:query-validation}

Algorithm~\ref{alg:latent-realization} substitutes defining relations for
intermediate values in topological order. Shared predecessors retain the same
object identity even when their descriptions appear in multiple branches.

\begin{algorithm}[htbp]
  \caption{Query formulation of a feasible selection}
  \label{alg:latent-realization}
  \small
  \begin{algorithmic}[1]
    \Require Evidence graph $\mathcal G$ and qualified QAs $\mathcal J_\Pi$
    \Require Feasible selection $L$, public conditions $C$, and explicit bindings $F$
    \Ensure Candidate query $q$ and answer $a=a_{i^\star}$ for semantic review
    \State Let $i^\star$ be the unique sink of $D_L$
    \For{each $i\in L$ in a topological order of $D_L$}
      \State Form $Q_i$, instantiating public inputs and using $z_u$ for each $u\in U_i\setminus F$
      \State $R_L(i)\gets Q_i$
      \For{each $j\in p_L(i)$}
        \State $R_L(i)\gets R_L(i)[z_{v_j}\leftarrow R_L(j)]$
      \EndFor
    \EndFor
    \State $Z_L\gets R_L(i^\star)$
    \State Express $Z_L$ under $C$ as a coherent information need $q$ with one terminal request
    \State \Return $(q,a_{i^\star})$
  \end{algorithmic}
\end{algorithm}

The writer may combine clauses while preserving their antecedents and keeping
intermediate values implicit. Source attributes are included only as public
conditions or through retained defining relations. Semantic review checks
grounding, answer scope, reference resolution, and intermediate-value disclosure.

Complete queries receive direct-answer probes followed, when unsuccessful, by
textual search without online visual acquisition. At most one wording revision
is allowed before renewed checks, with evidence, relations, and the terminal
answer fixed. These construction-time checks precede the separate four-attempt
direct and eight-attempt ReAct assessment of the training backbone.

%% file: sections/e_formal_details.tex
\section{Structural Properties and Information Requirements}
\label{app:formal-details}

\subsection{Evidence representation}
\label{app:graph-semantics}

The evidence graph records a supported relation before choosing which of its
objects to ask about. Its incidence representation connects each fact vertex
$r\in V_{\mathrm r}$ to the participating objects in $V_{\mathrm o}$, with
edge annotations retaining multiple roles when an object participates more
than once. A conditional QA specifies
$U_i\cup\{v_i\}\subseteq N_{\mathcal G}(r_i)$ and $v_i\notin U_i$, where
$N_{\mathcal G}(r_i)$ denotes the adjacent vertices. Different choices of
inputs and target can thus yield different questions about the same fact.

These questions induce dependencies through object identity, rather than
through equality of answer strings. The evidence graph may contain cycles
or alternative readings of a fact, while a feasible QA selection induces an acyclic dependency graph. A fact's presence in the graph establishes source support during construction. Whether its value is explicitly provided to the solver depends on $C$.
Supplying a visual record provides content to inspect, not explicit value
bindings for every fact depicted within it.
A supporting record also need not be an input object of every QA it supports.

\subsection{Structural properties of dependency composition}
\label{app:composition-properties}

For a fixed evidence graph, let $K\subseteq V_{\mathrm o}$ contain the objects
whose values are available to the solver. With identifying conditions supplied
or determined by inputs, the QA closure $\operatorname{cl}_\Pi(K)$ is the
least superset of $K$ closed under the qualified QAs. Its iterative construction,
which determines the reachable premise values, is
\begin{equation}
  K_0=K,\qquad
  K_{t+1}=K_t\cup\{v_i:i\in\mathcal J_\Pi,\ U_i\subseteq K_t\},
  \qquad \operatorname{cl}_\Pi(K)=\bigcup_{t\ge0}K_t.
  \label{eq:qa-closure}
\end{equation}
Each strict update adds an object from the finite set $V_{\mathrm o}$, so the
sequence stabilizes after at most $|V_{\mathrm o}\setminus K|$ strict updates.
Its limit is closed under every qualified QA. Conversely, induction on $t$
shows that any closed superset of $K$ contains every $K_t$, establishing that
the limit is the least such set. Requiring all inputs rules out unsupported
circular derivations.

For a visual record $m$, let $\mathcal J^v_\Pi(m)$ index qualified QAs
supported by $m$ and assigned online visual access $\lambda_m$, with source
identification assessed during review. Its eligibility for online acquisition is
\begin{equation}
  m\in M_{\mathrm{online}}(K)
  \quad\Longleftrightarrow\quad
  m\notin K\ \land\ \exists i\in\mathcal J^v_\Pi(m):
  U_i\subseteq\operatorname{cl}_\Pi(K).
  \label{eq:conditional-evidence}
\end{equation}
A record without such a QA remains a candidate for supplied media.

For public conditions $C$ and their explicit bindings $F$, a selection $L$
derives $O_L=\{v_i:i\in L\}$ and has unresolved boundary
$\partial L=(\bigcup_{i\in L}U_i)\setminus O_L$.
Let $M_v(L)$ collect distinct records supporting its online visual-access QAs,
excluding records supplied in $C$. With lower and upper bounds $v_{\min}$ and
$v_{\max}$, the feasible family is
\begin{equation}
  \mathfrak L_\Pi(\mathcal G,F)=
  \left\{L\subseteq\mathcal J_\Pi\;\middle|\;
  \begin{gathered}
  D_L\in\mathsf{DAG},\quad |\operatorname{sink}(D_L)|=1,\\
  |O_L|=|L|,\quad O_L\cap F=\varnothing,\\
  \partial L\subseteq F,\quad v_{\min}\le|M_v(L)|\le v_{\max}
  \end{gathered}\right\},
  \label{eq:route-feasibility}
\end{equation}
where $\mathsf{DAG}$ is the class of directed acyclic graphs and
$\operatorname{sink}(D_L)$ contains QAs with no downstream dependent.

For a feasible selection $L$, the same argument has a directed interpretation.
Consider any topological order of $D_L$. Every input of its first QA belongs
to $F$. Thereafter, each input is either public or produced earlier in that
order. The condition $|O_L|=|L|$ supplies a unique producer for every derived
object, while $O_L\cap F=\varnothing$ prevents a public value from being
introduced again as an unknown. Finally, every vertex in a finite DAG reaches
a sink. Since $D_L$ has only one sink, every selected QA contributes to a
path ending at the terminal question.

These properties make recursive substitution in
Equation~\ref{eq:recursive-realization} well-defined. Each nonpublic input
variable has one producer, and expansion terminates without leaving free
input variables. Shared predecessors may contribute to several branches
without being treated as distinct facts. This is a structural guarantee
about the selected derivation. It does not establish that alternative sources
cannot answer the task, or that its eventual wording preserves every dependency.
Information interventions and semantic review assess those additional requirements.

\subsection{Information requirements and alternative solutions}
\label{app:formal-witnesses}

A shortcut witness identifies a particular way to avoid an intended
requirement. Its scope depends on the information supplied during assessment:
an atomic probe receives premise values that can remain latent in the
complete query, whereas a task-level probe must begin with the public query
alone and obtain any premises withheld from it.

For access requirements, let $\mathbf 1[\cdot]$ denote the indicator function.
With the nonpublic supporting source withheld, an equivalent answer obtainable below
$\lambda_i$ yields the witness
\begin{equation}
  \ell_{\mathrm{src}}(i)
  =\mathbf 1\!\left[
    \exists\lambda\prec\lambda_i:\ I_i\cup\{q_i\}\vdash_\lambda a_i
  \right].
  \label{eq:access-loss}
\end{equation}
This includes a visually grounded fact recovered through textual browsing,
as well as a textual fact already available from model knowledge. For a premise used to determine the answer within a source, a bypass
assessment instead holds that source available and removes the input binding
and its identifying phrase. Using $I_i^{-u}$ and $q_i^{-u}$ from
Equation~\ref{eq:premise-irredundancy}, answer recovery gives
\begin{equation}
  \ell_{\mathrm{dep}}(u,i)
  =\mathbf 1\!\left[
    I_i^{-u}\cup\{q_i^{-u},\varepsilon_i\}
    \ \vdash_{\lambda_i}\ a_i
  \right].
  \label{eq:dependency-loss}
\end{equation}
A remaining description that identifies the withheld input is likewise
evidence against this source-conditioned dependence. The same intervention
does not establish whether the input was needed to locate the source. At the level of the realized query,
$\ell_{\mathrm{disc}}(j;q)=1$ when the public input directly states or
independently identifies the answer $a_j$ of a nonterminal QA $j\in L$
without requiring its defining relation, and is zero otherwise. Together,
these witnesses concern loss of access, a required premise, or a latent
intermediate result. Finite protocols can detect such violations, but an
unsuccessful probe does not certify that none exists.

%% file: sections/b_data_setup.tex
\section{Experimental Details}
\label{app:experiment-details}

\subsection{Query assessment}
\label{app:query-assessment}

\begin{figure}[!htb]
  \centering
  \begin{subfigure}[t]{.485\linewidth}
    \includegraphics[width=\linewidth]{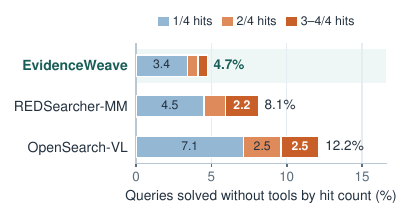}
    \caption{No-tool bypass severity across four attempts.}\label{fig:app-bypass-hits}
  \end{subfigure}\hfill
  \begin{subfigure}[t]{.485\linewidth}
    \includegraphics[width=\linewidth]{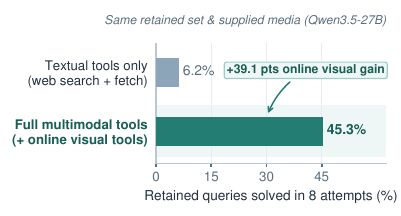}
    \caption{Online visual-access ablation on retained queries.}\label{fig:app-visual-access}
  \end{subfigure}
  \caption{Supplementary query-screening diagnostics on Qwen3.5-27B with supplied
  media retained. (a) Direct-answer bypass rates partitioned by correct hit count
  across four no-tool attempts. (b) Eight-attempt ReAct solve rates on the full
  retained EvidenceWeave set under textual tools only versus full multimodal tools.}
  \label{fig:app-query-diagnostics}
\end{figure}

Qwen3.5-27B makes \ResultValue{protocol.direct_samples} direct-answer attempts
with supplied media retained. Queries answered correctly at least once are
removed before \ResultValue{protocol.react_samples} full-tool ReAct
attempts~\citep{yao2023react}. Query wording, reference answers, and supplied
media remain fixed. The reported success count is the number of correct
answers among these attempts. OpenSearch-VL uses its SFT queries in both stages.
Figure~\ref{fig:app-query-diagnostics} details the direct-answer hit-count
breakdown across sources and the online visual-access ablation on the retained
EvidenceWeave set.

\paragraph{Construction variants.}
We assess the construction variants using Qwen3.5-27B with supplied media retained, counting a query as answered if any of four attempts is correct. The 4.7\% standard result covers the full dataset, with repeated solves across two to four attempts accounting for only 1.3\% of queries compared with 3.6\% on REDSearcher-MM and 5.0\% on OpenSearch-VL in Figure~\ref{fig:app-bypass-hits}. The variants without premise qualification and with exposed intermediate entities were assessed on approximately 1,000-query subsets, yielding 17.9\% and 26.3\%, respectively. Queries answered correctly are rejected before teacher synthesis, so higher no-tool correctness implies greater query rejection; premise checks and intermediate-value masking reduce avoidable rejection and lower the effective cost per retained query.

\paragraph{Online visual access.}
The textual-tool and full-tool access comparison uses the same full set retained after no-tool screening under otherwise identical settings, with eight attempts per query and supplied media fixed. Textual retrieval and browsing yield 6.2\% correctness at least once versus 45.3\% with full tools, a 39.1-point gap shown in Figure~\ref{fig:app-visual-access}. Because supplied images remain available in both runs, this gap reflects dependence on online visual acquisition and inspection. Considering the low textual solve rate and the expense of repeated retrieval rollouts, textual-tool screening was not added as a third mandatory filter in final backbone query assessment, whereas construction-time textual-access probes remain part of qualification and formulation, and teacher selection excludes trajectories without visual-tool calls.

\subsection{Teacher synthesis and data selection}
\label{app:training-evaluation}

Qwen3.7-Plus~\citep{qwen2026qwen37plus} generates teacher trajectories on
retained queries. The teacher tool-use comparison analyzes unfiltered rollout
attempts across EvidenceWeave, REDSearcher-MM, OpenSearch-VL SFT and RL queries,
and Vision-DeepResearch queries, whereas the SFT training corpus retains
verified correct-answer EvidenceWeave trajectories that invoke visual tools on
valid visual records.

Image origin is inherited through cropping: descendants of supplied images
remain input images, and descendants of search results remain retrieved images.
Mixed-target reverse searches are assigned to input images. Input-image search
and crop coverage condition on trajectories with supplied images, while call
shares are normalized over all tool calls. Input-image availability is counted
per query, independently of repeated attempts.

\subsection{Data preparation cost}
\label{app:construction-cost}

Data preparation through teacher-trajectory synthesis cost approximately US\$34,000 and produced slightly over 10,000 queries and approximately 19,000 trajectories. US\$3.2 per query and US\$1.8 per trajectory are two averages of this same total expenditure, not additive costs for successive stages. These figures exclude model training and evaluation. Table~\ref{tab:cost-breakdown} reports the approximate expense categories. A complete training ablation repeats query construction, quality control, teacher synthesis, SFT, and evaluation for each variant, making data preparation a substantial part of its cost.

\begin{table}[!htb]
  \centering
  \caption{Approximate shares of data-preparation expenditure across construction and teacher synthesis.}
  \label{tab:cost-breakdown}
  \footnotesize
  \renewcommand{\arraystretch}{1.12}
  \setlength{\tabcolsep}{6pt}
  \begin{tabular}{@{}>{\hspace{4pt}}l>{\raggedright\arraybackslash}p{0.52\linewidth}r<{\hspace{4pt}}@{}}
    \toprule
    \textbf{Cost category} & \textbf{Primary operations} & \textbf{Share} \\
    \midrule
    Media screening & Candidate visual-record retrieval, deduplication, and quality filtering & 27\% \\
    Textual-retrieval access probes & Source-withheld web search and browsing probes ($\lambda_t$) & 19\% \\
    Atomic QA extraction & Anchor-conditioned visual and textual relation extraction & 15\% \\
    Atomic QA verification & Source-support checks and interpretive premise-removal probes & 13\% \\
    Other construction \& teacher calls & Composition, query review, backbone screening, and teacher rollouts & 26\% \\
    \midrule
    \rowcolor{appHeader}
    \textbf{Total expenditure} & Slightly over 10,000 queries and 19,000 teacher trajectories totaling US\$34,000 & \textbf{100\%} \\
    \bottomrule
  \end{tabular}
\end{table}

\input{sections/b_model_training}

\subsection{Training comparisons}
\label{app:training-comparisons}

Public-query comparisons in Figure~\ref{fig:controlled-training} use the same Qwen3.5-27B backbone, quality control, Qwen3.7-Plus teacher synthesis, SFT configuration, and evaluation procedure, isolating query-source training value under fixed downstream settings. EvidenceWeave achieves the strongest results with 335M training-data tokens, compared with 388M--994M for the public-query alternatives in Table~\ref{tab:controlled-training}. Separately, the training variant omitting premise qualification was conducted at reduced scale to avoid a full US\$34,000 pipeline rebuild; as recorded in the bottom row of Table~\ref{tab:controlled-training}, it reaches 41.2\% equal-weight mean, gaining 3.9 points over Qwen3.5-27B compared with 7.2 points for full EvidenceWeave and providing directional downstream supervision evidence complementing Appendix~\ref{app:query-assessment}.

\begin{table}[!htb]
  \centering
  \caption{Post-training accuracy on Qwen3.5-27B (\%) and training-corpus token counts across query sources under shared screening, Qwen3.7-Plus teacher synthesis, SFT, and evaluation, alongside the reduced-scale ablation without premise qualification.}
  \label{tab:controlled-training}
  \footnotesize
  \renewcommand{\arraystretch}{1.12}
  \setlength{\tabcolsep}{3.3pt}
  \begin{tabular}{@{}>{\hspace{3pt}}lrcccc>{\columncolor{appColHi}}c>{\columncolor{appColHi}}r<{\hspace{3pt}}@{}}
    \toprule
    \textbf{Query source / Training setting} & \textbf{Tokens} & \textbf{MMBC} & \textbf{MMS+} & \textbf{BC-$V^3$} & \textbf{VisB} & \textbf{Avg.} & \textbf{Mean $\Delta$} \\
    \midrule
    \rowcolor{appHeader}
    \multicolumn{8}{@{}>{\hspace{4pt}}l}{\textcolor{appMuted}{\textsc{Untrained post-training backbone}}} \\
    Qwen3.5-27B & \textcolor{appMuted}{--} & 31.3 & 37.6 & 31.7 & 48.5 & 37.3 & \textcolor{appMuted}{--} \\
    \midrule
    \rowcolor{appHeader}
    \multicolumn{8}{@{}>{\hspace{4pt}}l}{\textcolor{appMuted}{\textsc{Full-scale shared-backbone SFT corpora}}} \\
    OpenSearch-VL & 388M & 29.9 & 39.6 & 32.7 & 45.0 & 36.8 & \textminus 0.5 \\
    REDSearcher-MM & 517M & 33.5 & 37.6 & 36.7 & 49.7 & 39.4 & +2.1 \\
    REDSearcher-MM + VDR & 606M & 34.8 & 38.9 & 36.0 & 47.9 & 39.4 & +2.1 \\
    OpenSearch-VL + REDSearcher-MM + VDR & 994M & 34.4 & 40.2 & 35.3 & 50.9 & 40.2 & +2.9 \\
    \rowcolor{appOurs!12}
    \textbf{EvidenceWeave} & \textbf{335M} & \textbf{38.4} & \textbf{42.8} & \textbf{41.0} & \textbf{55.6} & \textbf{44.5} & \textbf{+7.2} \\
    \midrule
    \rowcolor{appHeader}
    \multicolumn{8}{@{}>{\hspace{4pt}}l}{\textcolor{appMuted}{\textsc{Reduced-scale component ablation}}} \\
    EvidenceWeave w/o premise qualification & \textcolor{appMuted}{--} & 32.1 & 40.8 & 39.7 & 52.1 & 41.2 & +3.9 \\
    \bottomrule
  \end{tabular}
\end{table}

\subsection{Published evaluation settings}
\label{app:reported-landscape}

Published scores follow the original reports of
WebWatcher~\citep{geng2025webwatcher}, SenseNova-MARS~\citep{chng2025sensenovamars},
Vision-DeepResearch~\citep{huang2026visiondeepresearch},
REDSearcher-MM~\citep{chu2026redsearcher}, OpenSearch-VL~\citep{chen2026opensearchvl},
MM-DeepResearch~\citep{yao2026mmdeepresearch}, MTA-DeepSearch~\citep{peng2026mtaagent},
and LMM-Searcher~\citep{du2026longhorizonagenticmultimodalsearch}.
REDSearcher-MM reports separate SFT and RL checkpoints. Under our unified
evaluation harness, we evaluate Qwen3.5-397B-A17B~\citep{qwen2026qwen35},
Qwen3.7-Plus~\citep{qwen2026qwen37plus}, and Qwen3.8-Max~\citep{qwen2026qwen38}
with DeepSeek answer adjudication across four samples per task for accuracy,
and include GPT-5.6-Sol~\citep{openai2026gpt56} in single-attempt tool-use
profiling.

Vision-DeepResearch uses FVQA and LiveVQA subsets and single-image MMSearch-Plus.
LMM-Searcher also uses single-image MMSearch-Plus, with a 100-turn budget and
context management. MM-DeepResearch evaluates an English SimpleVQA subset.
WebWatcher averages repeated evaluations and uses a BrowseComp-VL subset.

%% file: sections/b_model_training.tex
\subsection{Model training configuration}
\label{app:model-training}

Retained trajectories are formatted as multi-turn multimodal tool interactions
and split by query into 90\% training and 10\% validation.
Training runs for \ResultValue{training.epochs} epochs and
\ResultValue{training.updates} updates, with validation and checkpoint saving
once per epoch. Evaluation uses the final checkpoint.

The global batch size is \ResultValue{training.global_batch}, using
\ResultValue{training.workers} workers with sequence parallelism of
\ResultValue{training.sequence_parallel} and
\ResultValue{training.data_parallel} data-parallel replicas.
Each replica uses microbatches of \ResultValue{training.micro_batch} and
\ResultValue{training.gradient_accumulation} gradient-accumulation steps,
with final partial batches dropped. Table~\ref{tab:sft-hyperparameters}
collects the remaining training settings; all other options follow framework defaults.

\begin{table}[!htb]
  \centering
  \caption{Hyperparameters for supervised fine-tuning of Qwen3.5-27B.}
  \label{tab:sft-hyperparameters}
  \footnotesize
  \renewcommand{\arraystretch}{1.12}
  \setlength{\tabcolsep}{6pt}
  \begin{tabular}{@{}>{\hspace{4pt}}p{.44\linewidth}p{.44\linewidth}<{\hspace{4pt}}@{}}
    \toprule
    \textbf{Parameter} & \textbf{Value} \\
    \midrule
    \rowcolor{appHeader}
    \multicolumn{2}{@{}>{\hspace{4pt}}l}{\textcolor{appMuted}{\textsc{Architecture and optimization}}} \\
    Trainable parameters & All 27B parameters \\
    Visual encoder & Trainable \\
    Optimizer & AdamW \\
    Learning rate & 1\texttimes 10\textsuperscript{\textminus 6} \\
    Weight decay & 0 \\
    Gradient clipping & 1.0 \\
    \midrule
    \rowcolor{appHeader}
    \multicolumn{2}{@{}>{\hspace{4pt}}l}{\textcolor{appMuted}{\textsc{Schedule, context, and precision}}} \\
    Learning-rate schedule & Cosine decay with 0.1 warmup ratio \\
    Maximum sequence length & 256k tokens \\
    Numerical precision & BF16 mixed precision \\
    Random seed & 42 \\
    \bottomrule
  \end{tabular}
\end{table}

%% file: sections/c_additional_analyses.tex
\section{Additional Analyses}
\label{app:construction-records}

\subsection{Access transitions in constructed dependencies}

\begin{figure}[!htb]
  \centering
  \includegraphics[width=.62\linewidth]{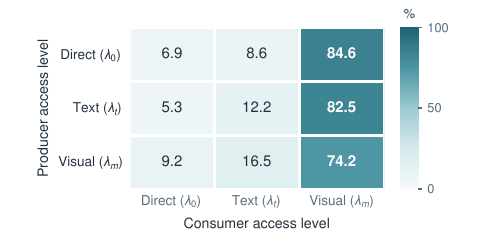}
  \caption{Access requirements along constructed QA dependencies. Rows identify the
  producer QA's assigned access level and columns the consumer's. Values are
  percentages of outgoing edges within each row. Direct access ($\lambda_0$) retains
  supplied media and model knowledge without additional retrieval.}
  \label{fig:access-transitions}
\end{figure}

Figure~\ref{fig:access-transitions} gives the access-level composition of
producer--consumer QA pairs across constructed tasks. Across all three producer
levels, 74.2\%--84.6\% of outgoing dependency edges feed into online visual
consumers ($\lambda_m$), while 16.5\% of edges leaving visual producers feed
textual retrieval ($\lambda_t$) and 9.2\% feed direct inference ($\lambda_0$),
totaling 25.8\% across non-visual consumers before rounding and
confirming that visual findings actively supply premises to both subsequent
visual hops and downstream text retrieval.

\subsection{Tool organization across core benchmarks}

\begin{figure}[!htb]
  \centering
  \includegraphics[width=\linewidth]{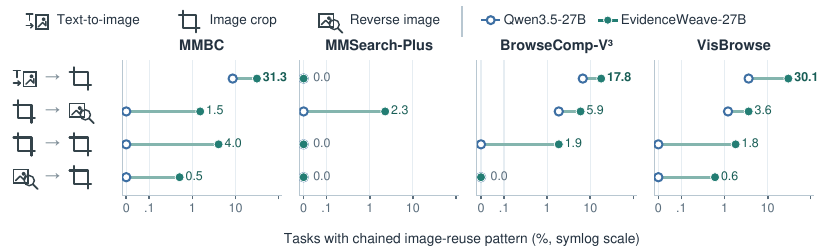}
  \caption{Image-linked tool use before and after post-training on each core benchmark.
  Points give the percentage of tasks exhibiting each chained image-reuse pattern
  for Qwen3.5-27B as open circles and EvidenceWeave-27B as filled markers. The horizontal
  scale is linear up to 0.1\% and logarithmic above it, preserving zero coverage.}
  \label{fig:student-patterns-by-benchmark}
\end{figure}

\begin{figure}[!htb]
  \centering
  \includegraphics[width=\linewidth]{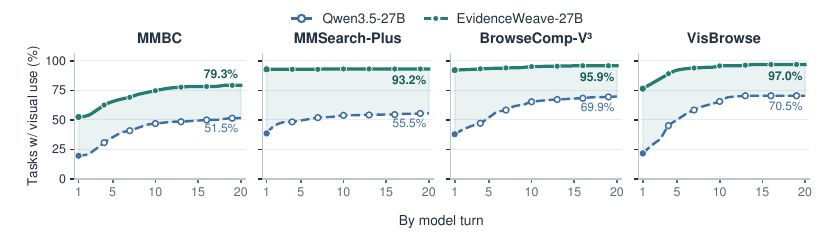}
  \caption{Onset of visual-tool use before and after post-training on each core
  benchmark. Curves give the percentage of all tasks invoking a visual tool by the
  indicated model-output turn, with endpoint shares annotated at turn 20.}
  \label{fig:student-onset-by-benchmark}
\end{figure}

Figures~\ref{fig:student-patterns-by-benchmark}
and~\ref{fig:student-onset-by-benchmark} break down the pooled behavioral trends
from Section~\ref{sec:behavior-analysis} across four of the core deep-search
benchmarks. Chained visual reuse---most prominently text-to-image retrieval
followed by local cropping, as well as reverse search on cropped regions and
iterative multi-crop inspection---expands consistently across suites rather than
stemming from a single benchmark (Figure~\ref{fig:student-patterns-by-benchmark}).
Likewise, visual-tool onset shifts into the opening turns on all four benchmarks
and maintains a wide cumulative gap through turn 20
(Figure~\ref{fig:student-onset-by-benchmark}).

\subsection{Same-backbone baseline and reference-model tool use}
\label{app:baseline-tool-use}

\begin{figure}[p]
  \centering
  \includegraphics[width=\linewidth]{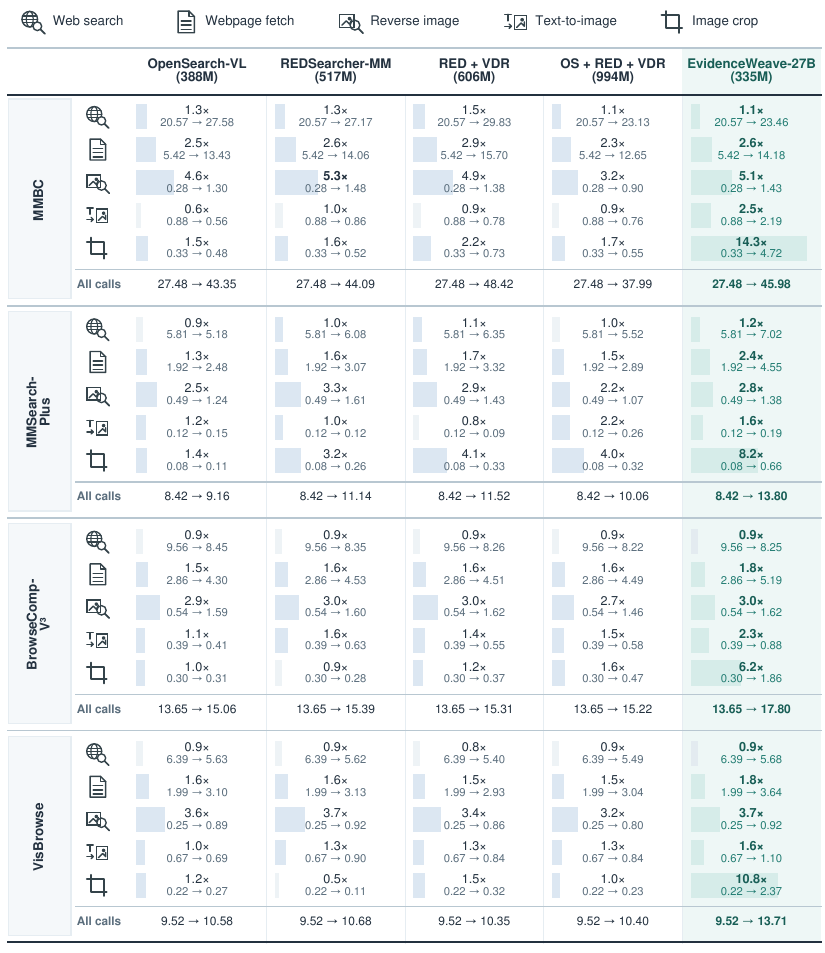}
  \caption{Tool-use allocation across four of the core deep-search benchmarks
  for shared-backbone public-query SFT corpora of 388M--994M tokens and
  EvidenceWeave-27B at 335M tokens, relative to untrained Qwen3.5-27B. Cells show
  call-count ratios, base $\to$ fine-tuned means, and horizontal ratio bars on a
  shared linear scale; \emph{All calls} sums the five tool means.}
  \label{fig:baseline-tool-use}
\end{figure}

\begin{figure}[p]
  \centering
  \includegraphics[width=\linewidth]{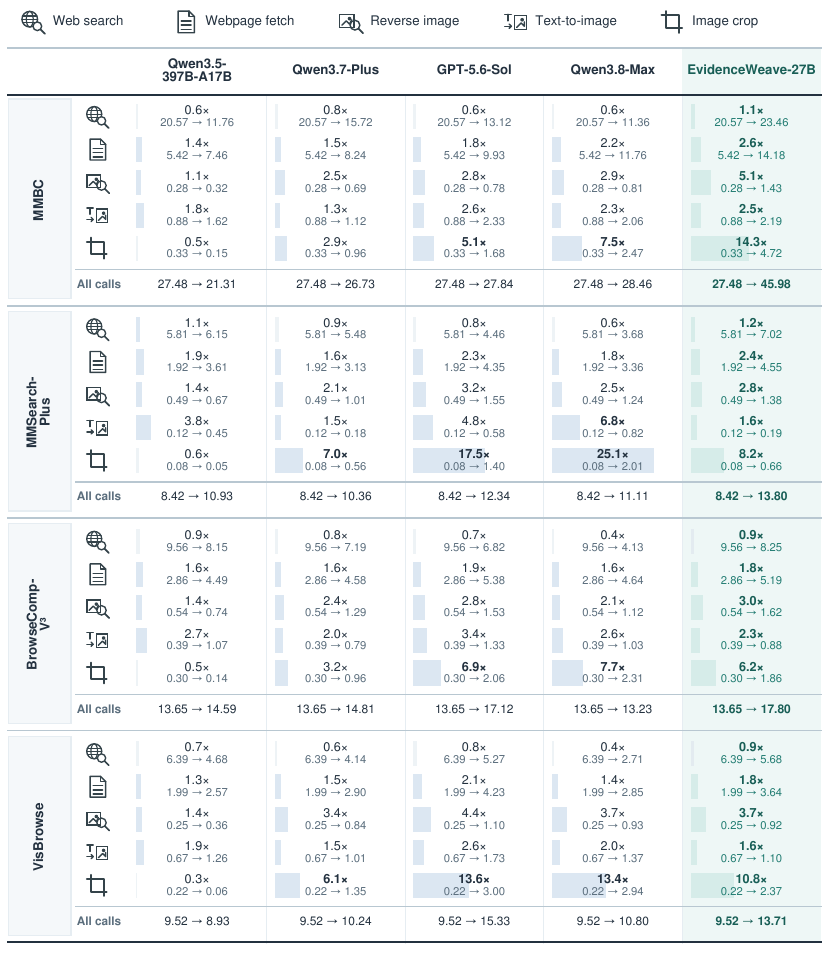}
  \caption{Tool-use allocation across four of the core deep-search benchmarks
  for larger open-weight and proprietary reference models alongside
  EvidenceWeave-27B, relative to Qwen3.5-27B under identical encoding and ratio
  scaling.}
  \label{fig:reference-full-allocation}
\end{figure}

Figure~\ref{fig:baseline-tool-use} reports per-tool call ratios and mean
counts relative to Qwen3.5-27B across four of the core deep-search benchmarks for the
shared-backbone public-query SFT runs from Section~\ref{sec:main-results} alongside
EvidenceWeave-27B. Fine-tuning on individual or pooled public corpora raises reverse
image search and webpage fetching to total call volumes of 37.99--48.42 calls per
task on MM-BrowseComp and 9.16--15.39 on the remaining suites, yet leaves image
cropping below 0.75 calls per task on every benchmark. EvidenceWeave-27B instead
elevates image cropping by 6.2\texttimes--14.3\texttimes\ to 0.66--4.72 calls per
task and expands text-to-image retrieval alongside reverse search while keeping web
text search near parity at 0.9\texttimes--1.2\texttimes, mirroring the active visual
acquisition and inspection patterns in its teacher trajectories in
Figure~\ref{fig:teacher-tool-use}. Figure~\ref{fig:reference-full-allocation}
provides the corresponding comparison against larger open-weight and
proprietary reference models, including Qwen3.5-397B-A17B~\citep{qwen2026qwen35},
Qwen3.7-Plus~\citep{qwen2026qwen37plus}, GPT-5.6-Sol~\citep{openai2026gpt56},
and Qwen3.8-Max~\citep{qwen2026qwen38}.

%% file: sections/d_released_examples.tex
\clearpage
\section{Case Studies}
\label{app:case-studies}

This section provides qualitative comparisons between public multimodal search
synthesis pipelines and EvidenceWeave, followed by construction-record tasks and
the released shortcut examples from Figure~\ref{fig:failure-cases}. Quoted
queries retain their original wording alongside their information-requirement
assessments.

\subsection{Cross-source qualitative comparisons}

\begin{figure}[p]
  \centering
  \includegraphics[width=\linewidth]{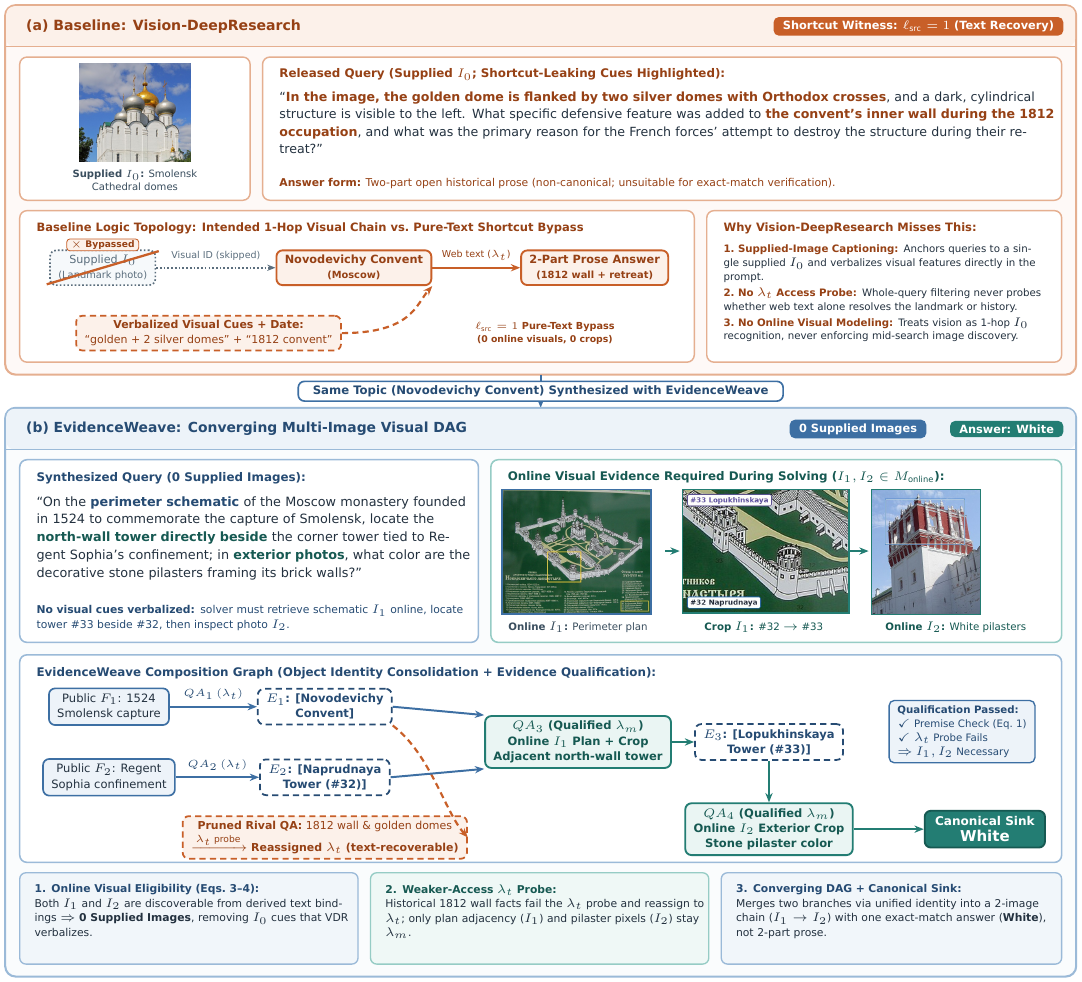}
  \caption{Case comparison 1 (Novodevichy Convent): Vision-DeepResearch verbalizes
  supplied-image features and permits pure-text recovery ($\ell_{\mathrm{src}}=1$),
  whereas EvidenceWeave composes a zero-supplied-image converging dependency over
  two online visual records ($I_1 \to I_2$).}
  \label{fig:case-vdr}
\end{figure}

\begin{figure}[p]
  \centering
  \includegraphics[width=\linewidth]{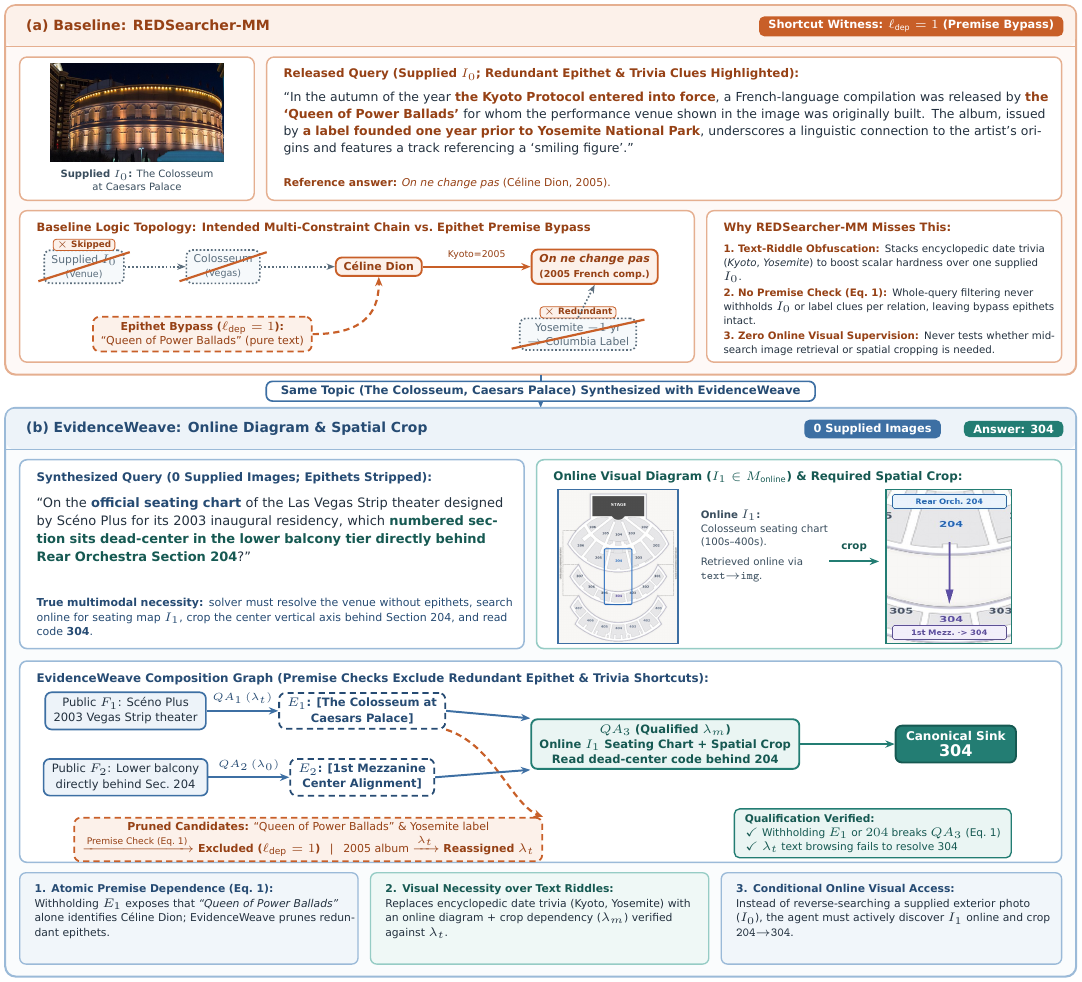}
  \caption{Case comparison 2 (The Colosseum at Caesars Palace): REDSearcher-MM's
  co-occurring epithet bypasses the supplied venue image ($\ell_{\mathrm{dep}}=1$),
  whereas EvidenceWeave excludes redundant clues via Equation~\ref{eq:premise-irredundancy}
  and requires online seating-chart retrieval and spatial cropping.}
  \label{fig:case-red}
\end{figure}

\begin{figure}[p]
  \centering
  \includegraphics[width=\linewidth]{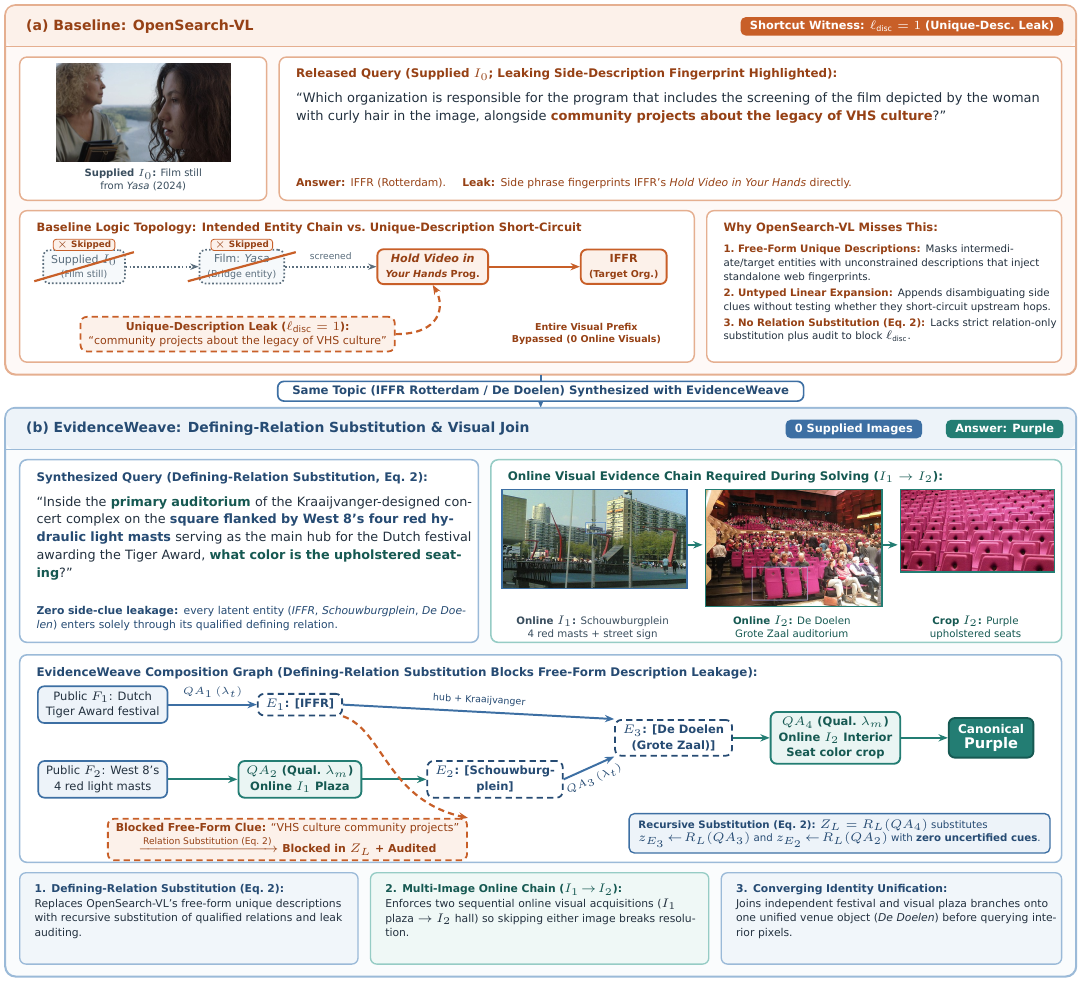}
  \caption{Case comparison 3 (IFFR Rotterdam / De Doelen): OpenSearch-VL's
  free-form side description fingerprints the target program directly in text
  ($\ell_{\mathrm{disc}}=1$), whereas EvidenceWeave substitutes only qualified
  defining relations (Equation~\ref{eq:recursive-realization}) across two online
  visual hops.}
  \label{fig:case-os}
\end{figure}

Table~\ref{tab:case-summary} summarizes four comparisons spanning supplied-image
query synthesis and EvidenceWeave. Figures~\ref{fig:case-vdr}--\ref{fig:case-os}
pair released queries from Vision-DeepResearch~\citep{huang2026visiondeepresearch},
REDSearcher-MM~\citep{chu2026redsearcher}, and
OpenSearch-VL~\citep{chen2026opensearchvl} with EvidenceWeave tasks on the same
topics, tracing how each baseline permits a shortcut and how evidence
qualification and defining-relation substitution prevent it.

\begin{table}[htbp]
  \centering
  \caption{Qualitative comparison across representative query synthesis pipelines.}
  \label{tab:case-summary}
  \footnotesize
  \renewcommand{\arraystretch}{1.14}
  \setlength{\tabcolsep}{4.2pt}
  \begin{tabular}{@{}>{\hspace{3pt}}l>{\raggedright\arraybackslash}p{0.18\linewidth}>{\raggedright\arraybackslash}p{0.26\linewidth}>{\raggedright\arraybackslash}p{0.26\linewidth}<{\hspace{3pt}}@{}}
    \toprule
    \textbf{Pipeline} & \textbf{Visual entry} & \textbf{Observed shortcut mode} & \textbf{EvidenceWeave safeguard} \\
    \midrule
    Vision-DeepResearch & Fixed supplied $I_0$ & Verbalized visual cues enable text recovery ($\ell_{\mathrm{src}}=1$; Fig.~\ref{fig:case-vdr}) & Online visual eligibility (Eqs.~\ref{eq:qa-closure}--\ref{eq:conditional-evidence}) + $\lambda_t$ access probe \\
    REDSearcher-MM & Fixed supplied $I_0$ & Co-occurring epithets bypass visual premises ($\ell_{\mathrm{dep}}=1$; Fig.~\ref{fig:case-red}) & Atomic premise-dependence check (Eq.~\ref{eq:premise-irredundancy}) \\
    OpenSearch-VL & Fixed supplied $I_0$ & Free-form side descriptions fingerprint target ($\ell_{\mathrm{disc}}=1$; Fig.~\ref{fig:case-os}) & Recursive defining-relation substitution (Eq.~\ref{eq:recursive-realization}) \\
    MTA-Agent & Supplied-anchor chain & Bridge deletion misses text-recoverable visual hop ($\ell_{\mathrm{src}}=1$; Fig.~\ref{fig:query-contrast}) & Separate premise (Eq.~\ref{eq:premise-irredundancy}) and $\lambda_t$ access checks \\
    \rowcolor{appOurs!12}
    \textbf{EvidenceWeave} & \textbf{Conditional ($0+$ supplied)} & \textbf{Screened at atomic and full-query levels} & \textbf{Joint access, premise, and exposure control} \\
    \bottomrule
  \end{tabular}
\end{table}

\paragraph{Alternative textual access vs.\ online visual chain (Vision-DeepResearch).}
In Figure~\ref{fig:case-vdr}, the released Vision-DeepResearch query supplies a
photograph of Smolensk Cathedral at Novodevichy Convent ($I_0$) but describes
its domes in text alongside the 1812 occupation, allowing textual retrieval
($\lambda_t$) to identify the convent and answer without inspecting $I_0$ or
acquiring any online image ($\ell_{\mathrm{src}}=1$). Synthesizing on the same
monastery, EvidenceWeave supplies zero images because both required records are
reachable from public anchors (Equations~\ref{eq:qa-closure}--\ref{eq:conditional-evidence}),
replaces text-recoverable 1812 trivia with a converging dependency requiring an
online perimeter plan $I_1$, cropped to locate tower \#33 beside \#32, followed
by exterior photography $I_2$ to read the \emph{White} pilaster color.

\paragraph{Premise bypass vs.\ atomic premise dependence (REDSearcher-MM).}
In Figure~\ref{fig:case-red}, REDSearcher-MM supplies an exterior photo of The
Colosseum at Caesars Palace ($I_0$) and layers Kyoto Protocol and
Yosemite National Park date clues, yet also includes the epithet \emph{``Queen of Power
Ballads,''} which identifies C\'eline Dion directly in text and renders both
$I_0$ and the label clue redundant ($\ell_{\mathrm{dep}}=1$). Under EvidenceWeave,
withholding the venue premise immediately flags such epithets via
Equation~\ref{eq:premise-irredundancy}; the constructed task instead resolves the
venue from architectural facts without epithets, retrieves the official seating
chart ($I_1$) online, and requires cropping the lower-balcony center axis behind
Section 204 to read section code \emph{304}.

\paragraph{Description leakage vs.\ defining-relation substitution (OpenSearch-VL).}
In Figure~\ref{fig:case-os}, OpenSearch-VL masks intermediate entities with
unconstrained unique descriptions, appending \emph{``community projects about the
legacy of VHS culture,''} which fingerprints IFFR's program on the web and
bypasses both the supplied still $I_0$ and the bridge film \emph{Yasa}, yielding
$\ell_{\mathrm{disc}}=1$. EvidenceWeave expands latent variables strictly
through qualified defining relations (Equation~\ref{eq:recursive-realization}),
joining festival and visual plaza branches ($I_1$) onto De Doelen before
requiring an interior auditorium photo and crop ($I_2$) to read the \emph{Purple}
seating.

\clearpage
\subsection{Worked construction contrast on shared architectural evidence}
\label{app:worked-method-example}

\begin{figure}[htbp]
  \centering
  \includegraphics[width=\linewidth]{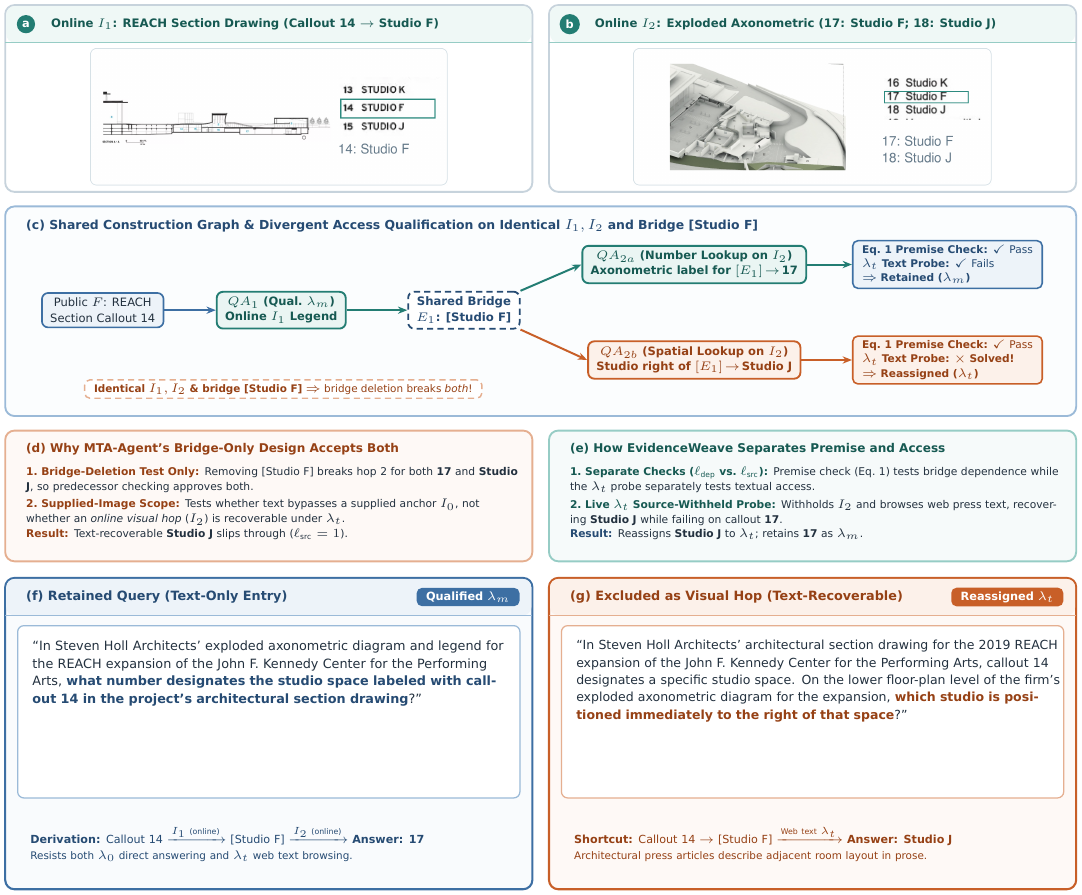}
  \caption{Worked construction contrast on shared architectural evidence (drawings:
  Steven Holl Architects / BNIM). Identical visual records ($I_1, I_2$) and bridge
  object (\emph{Studio~F}) yield two candidate queries that both depend on the
  bridge; EvidenceWeave's $\lambda_t$ access probe separates the retained visual
  callout lookup (\emph{17}) from the text-recoverable spatial lookup (\emph{Studio~J}).}
  \label{fig:query-contrast}
\end{figure}

Figure~\ref{fig:query-contrast} reproduces the REACH section drawing from
\emph{Architectural Record} and the exploded axonometric drawing
by Steven Holl Architects and BNIM from \emph{ArchDaily},
connecting section callout 14 to the latent bridge \emph{Studio~F} and branching
to two candidate second-hop lookups on the same axonometric ($I_2$). Removing
\emph{Studio~F} breaks both candidates, so bridge-deletion checks alone---as in
MTA-Agent~\citep{peng2026mtaagent}---accept both. Separating premise dependence
(Equation~\ref{eq:premise-irredundancy}) from the source-withheld textual probe
($\lambda_t$) distinguishes them: architectural press articles describe the
adjacent studio layout in prose, recovering \emph{Studio~J} under $\lambda_t$
and reassigning that relation away from $\lambda_m$, whereas axonometric callout
number \emph{17} resists both direct answering and web text browsing and is
retained. In both queries, naming the architect identifies the target drawings
without disclosing \emph{Studio~F}. Figure~\ref{fig:method} additionally uses two
illustrative micro-contrasts on this setting, an architect-credit lookup
and the phrase ``between K and J,'' solely to illustrate atomic review criteria.

\clearpage
\subsection{Multi-image technical tasks from construction records}

\begin{figure}[htbp]
  \centering
  \includegraphics[width=\linewidth]{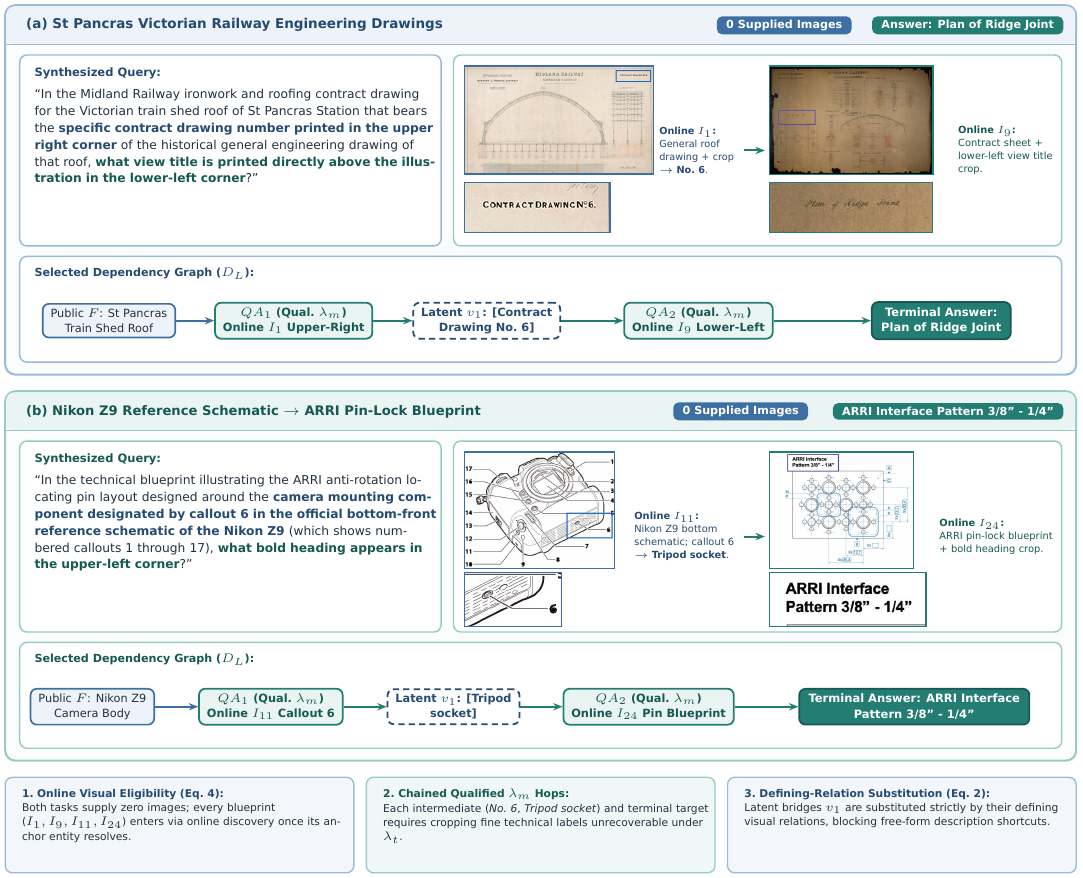}
  \caption{Multi-image EvidenceWeave tasks from construction records requiring
  chained online visual discovery and high-resolution local cropping across
  distinct technical drawings without supplied input images.}
  \label{fig:multi-image-ew}
\end{figure}

Figure~\ref{fig:multi-image-ew} presents two additional tasks from our
construction records requiring sequential online discovery and local cropping
across distinct engineering and hardware schematics without supplied media:
connecting a Victorian general roof drawing of St Pancras Station $I_1$, cropped
to read \emph{Contract Drawing No.~6}, to the corresponding contract detail sheet
$I_9$ for \emph{Plan of Ridge Joint}, and linking callout 6 for \emph{Tripod socket}
on the Nikon Z9 bottom reference schematic $I_{11}$ to an ARRI
anti-rotation locating-pin blueprint $I_{24}$.

\subsection{Released-query shortcut examples from Figure 1}
\label{app:failure-cases}
\label{app:released-witnesses}

For completeness, we document the three public-release examples cited in
Figure~\ref{fig:failure-cases}, corresponding to the three failure modes of
Section~\ref{sec:problem}.

\paragraph{Alternative textual access ($\ell_{\mathrm{src}}=1$: REDSearcher-MM-SFT, entry 1646).}
\begin{quote}
\small\itshape
``Situated within the province of C\'aceres and observing the UTC+02:00 offset, a modern municipality serves as the direct successor to an ancient Roman settlement recorded in classical encyclopedias. Identify this town by recognizing the specific defensive fortifications depicted in the provided image.''
\end{quote}
Although the reference trajectory identifies the municipality via image search on
the supplied photograph~\citep{chu2026redsearcher}, the prompt already specifies
C\'aceres, an ancient Roman predecessor, and defensive fortifications; textual
search over regional tourism pages directly identifies Caurium, modern Coria, and
its Roman walls without visual access.

\paragraph{Premise bypass ($\ell_{\mathrm{dep}}=1$: SearchEyes VisSearch-Bench, Q190973--Q1065).}
\begin{quote}
\small\itshape
``The entity depicted in the image is the starting point of a research chain. Following its associations across multiple steps --- including connections in the area of biographical details --- what do you ultimately find? You are looking for the one that Czechoslovakia has a founding connection to.''
\end{quote}
The released benchmark record~\citep{jiao2026searcheyes} follows a five-hop
Wikidata relation path terminating at the United Nations---including Wikidata's
raw \texttt{P47} (\emph{shares border with}) link from the Arab League to
Eritrea---yet the closing public clue regarding
Czechoslovakia's founding membership provides an independent textual route to the
target organization that bypasses the upstream visual chain.

\paragraph{Intermediate-answer disclosure ($\ell_{\mathrm{disc}}=1$: InterLV-Search Level 3, ID 6).}
\begin{quote}
\small\itshape
``Start from the embroidered sky-sign in a medieval conquest tapestry. Identify the celestial body, then follow its eponym to the European deep-space probe named through an art-historical reference, then from that artistic reference move to the chapel in Padua. Once you reach the city's official heraldic material, what color is the central cross?''
\end{quote}
The intended four-hop chain~\citep{hou2026interlv} traverses the Bayeux Tapestry,
Halley's Comet, the Giotto probe, and the Scrovegni Chapel to establish the city
of Padua before querying its coat of arms, but stating \emph{``the chapel in
Padua''} explicitly reveals the intermediate city in the prompt and collapses the
task to a final heraldry lookup.

%% file: sections/g_resource_licenses.tex
\clearpage
\section{Resources and Licenses}
\label{app:resource-licenses}

Table~\ref{tab:resource-licenses} lists the licenses and service terms of the
datasets, models, and external services used in this work.

\begin{table}[htbp]
  \centering
  \caption{Licenses and service terms for the datasets, models, and external services used in this work.}
  \label{tab:resource-licenses}
  \footnotesize
  \renewcommand{\arraystretch}{1.08}
  \setlength{\tabcolsep}{5pt}
  \begin{tabular}{@{}>{\hspace{4pt}}>{\raggedright\arraybackslash}p{.39\linewidth}>{\raggedright\arraybackslash}p{.27\linewidth}>{\raggedright\arraybackslash}p{.29\linewidth}<{\hspace{4pt}}@{}}
    \toprule
    \textbf{Resource} & \textbf{Role in this work} & \textbf{License or service terms} \\
    \midrule
    \rowcolor{appHeader}
    \multicolumn{3}{@{}>{\hspace{4pt}}l}{\textcolor{appMuted}{\textsc{Evaluation benchmarks}}} \\
    MM-BrowseComp~\citep{li2025mmbrowsecomp} & Core evaluation benchmark & MIT (dataset card) \\
    MMSearch-Plus~\citep{tao2025mmsearchplus} & Core evaluation benchmark & CC BY 4.0 (dataset card) \\
    BrowseComp-$V^3$~\citep{zhang2026browsecompv3} & Core evaluation benchmark & CC BY 4.0 (dataset) \\
    VisBrowse~\citep{zhang2026visbrowse} & Core evaluation benchmark & Apache-2.0 (repository) \\
    BrowseComp-VL~\citep{geng2025webwatcher} & Core evaluation benchmark & Apache-2.0 (repository) \\
    MMSearch~\citep{jiang2024mmsearch} & Extended evaluation benchmark & MIT (dataset card) \\
    SimpleVQA~\citep{cheng2025simplevqa} & Extended evaluation benchmark & Apache-2.0 (dataset card) \\
    LiveVQA~\citep{fu2025livevqa} & Extended evaluation benchmark & CC BY-NC 4.0 (collection) / Apache-2.0 (card) \\
    FVQA~\citep{wang2018fvqa} & Extended evaluation benchmark & Unspecified in release repository \\
    \midrule
    \rowcolor{appHeader}
    \multicolumn{3}{@{}>{\hspace{4pt}}l}{\textcolor{appMuted}{\textsc{Public query corpora}}} \\
    REDSearcher-MM SFT queries~\citep{chu2026redsearcher} & Query, teacher \& SFT comparison & Apache-2.0 (dataset card) \\
    OpenSearch-VL SFT and RL queries~\citep{chen2026opensearchvl} & Query, teacher \& SFT comparison & Apache-2.0 (project) \\
    Vision-DeepResearch public queries~\citep{huang2026visiondeepresearch} & Teacher \& SFT comparison & MIT (repository) / CC BY-NC-SA 4.0 (cards) \\
    \midrule
    \rowcolor{appHeader}
    \multicolumn{3}{@{}>{\hspace{4pt}}l}{\textcolor{appMuted}{\textsc{Models and evaluation services}}} \\
    Qwen3.5-27B~\citep{qwen2026qwen35} & Screening \& post-training backbone & Apache-2.0 (weights) \\
    Qwen3.5-397B-A17B~\citep{qwen2026qwen35} & Open-weight reference agent & Apache-2.0 (weights) \\
    Qwen3.7-Plus~\citep{qwen2026qwen37plus} & Teacher synthesis \& reference agent & Alibaba Cloud Model Studio terms \\
    Qwen3.8-Max~\citep{qwen2026qwen38} & Reference agent & Alibaba Cloud Model Studio terms \\
    GPT-5.6-Sol~\citep{openai2026gpt56} & Reference tool-use analysis & OpenAI Services Agreement \\
    DeepSeek API & Answer adjudication & DeepSeek Terms of Use \\
    \midrule
    \rowcolor{appHeader}
    \multicolumn{3}{@{}>{\hspace{4pt}}l}{\textcolor{appMuted}{\textsc{Retrieval and extraction APIs}}} \\
    Serper / Jina Reader & Web, image search \& page extraction & Serper / Jina Terms of Service \\
    \bottomrule
  \end{tabular}
\end{table}